\documentclass[11pt,a4paper]{article}

\usepackage[margin=1.0in]{geometry}
\usepackage[T1]{fontenc}
\usepackage[utf8]{inputenc}
\usepackage{lmodern}
\usepackage[expansion=false]{microtype}
\usepackage{amsmath,amssymb,amsthm}
\usepackage{booktabs}
\usepackage{tabularx}
\usepackage{array}
\usepackage{graphicx}
\usepackage{xcolor}
\usepackage{tikz}
\usetikzlibrary{arrows.meta,positioning,calc,shapes.geometric,fit,backgrounds}
\usepackage[numbers,sort&compress]{natbib}
\usepackage{url}
\expandafter\def\expandafter\UrlBreaks\expandafter{\UrlBreaks\do\_\do\-\do\.\do\/\do\#\do\a\do\b\do\c\do\d\do\e\do\f\do\g\do\h\do\i\do\j\do\k\do\l\do\m\do\n\do\o\do\p\do\q\do\r\do\s\do\t\do\u\do\v\do\w\do\x\do\y\do\z}
\usepackage[hypertexnames=false]{hyperref}

\definecolor{ink}{HTML}{1A1A1A}
\definecolor{muted}{HTML}{595959}
\definecolor{grid}{HTML}{D9D9D9}
\definecolor{blueA}{HTML}{0072B2}
\definecolor{orangeA}{HTML}{D55E00}
\definecolor{tealA}{HTML}{009E73}
\definecolor{purpleA}{HTML}{CC79A7}
\definecolor{amberA}{HTML}{E69F00}
\definecolor{tintBg}{HTML}{F4F6F8}

\hypersetup{
  colorlinks=true,
  linkcolor=blueA,
  citecolor=blueA,
  urlcolor=blueA,
  pdftitle={How Inference Changes LLMs from Black Box to White Box: Unified-Memory Prototyping, Zero-Patch vLLM and SGLang Plug-ins, and Cross-Engine Equivalence},
  pdfauthor={Jioh Jung}
}

\newtheorem{proposition}{Proposition}
\title{\textbf{How Inference Changes LLMs from Black Box to White Box:\\
Unified-Memory Prototyping, Zero-Patch vLLM and SGLang Plug-ins,\\and Cross-Engine Equivalence}}

\author{
  Jioh Jung \\
  Sungkyunkwan University \\
  \texttt{ziozzang@skku.edu}
}

\date{December 2026}

\begin{document}
\maketitle

\begin{abstract}
\noindent Why do open-weight language models that are transparent in offline notebooks become sealed black boxes on production inference servers? Four walls enforce this divide: separate research processes duplicate weights and force multi-second restarts; per-request steering pollutes shared prefix key--value (KV) caches; static CUDA graphs strip dynamic Python hooks from replay; and layer looping naively clones entire engine KV pools while taxing plain requests. We resolve these walls by decoupling white-box serving into two tiers around a two-exit residual-branch tap and content-addressed Salted-KV isolation: unified-memory prototyping and idle-slot micro-adaptation in \texttt{mlxcel} (Rust/MLX), paired with \texttt{livectl}, a zero-patch plug-in that compiles fixed-buffer operators into \texttt{vLLM} and \texttt{SGLang} CUDA graphs and runs graph-mode layer loops via post-graph sub-batching and an on-demand \texttt{LoopPool}.

Verified in \texttt{Lean~4} (\texttt{P2Verify}, $53$ theorems, zero \texttt{sorry}) across $21$ checkpoints (up to $510$\,GB SSD-streamed MoEs), \texttt{mlxcel} hot-mounts profiles in $3.32$\,ms ($71.5\times$ faster to first steered token than cold reloads), scans RAM-resident concepts in $0.89$--$4.39$\,s, monitors $80$ sites without slowdown, and bounds sparse N-gram autograd ($783.20$\,ms, $+0.481$\,GiB) to single idle ticks. Across \texttt{mlxcel}, \texttt{vLLM~0.35.0}, and \texttt{SGLang~1.0.1} on A100, \texttt{livectl~v0.4.0} reproduces concept geometry ($r = 0.9998$), steering, per-token probing ($r \ge 0.99994$), live blocking ($576/576$), exact-step closed-loop rules ($97/97$), and Salted-KV isolation ($14/14$) inside default CUDA graphs ($+3\%$--$5\%$ probe, $+14\%$--$15\%$ steer; $6.7\times$--$7.5\times$ faster than eager), while running \texttt{vLLM} graph-mode layer loops bit-identically ($80/80$) at $19.6$--$20.3$\,ms/tok ($3.8\times$--$4.0\times$ vs.\ eager) with zero compute or KV loss ($918{,}934$ tokens preserved) on plain traffic.
\end{abstract}

\section{Introduction}
\label{sec:intro}

\subsection{Why Serving Turns an Open-Weight Model Back into a Sealed Box}

In principle, an open-weight language model has no secrets. Every floating-point weight matrix sits on disk in a standard \texttt{.safetensors} archive, and every token representation travels along a shared vector highway of width $H$ known as the \emph{residual stream} \citep{elhage2021mathematical}. Inside an offline Python notebook, researchers routinely attach hooks to this stream to watch internal concepts light up token by token \citep{arxiv2310_01405,inan2023llamaguard}, extract contrastive steering directions \citep{arxiv2308_10248,arxiv2312_06681}, project out refusal or bias subspaces \citep{arxiv2406_11717,zou2024circuitbreakers}, re-execute middle decoder blocks to deepen multi-step reasoning, or patch localized factual associations \citep{arxiv2202_05262,arxiv2210_07229}.

Yet the moment that exact same checkpoint is loaded into a production inference server to handle real user traffic, the lid slams shut. To an application engineer calling \texttt{POST /v1/chat/completions}, an open-weight $35\mathrm{B}$ or $400\mathrm{B}$ model behaves almost identically to a proprietary cloud API: tokens go in at the bottom, vocabulary logits come out at the top, and everything in between is sealed behind fused C++/CUDA kernels and static execution graphs. When an operator wants to inspect why a live session is drifting toward an unsafe completion, mount a domain-specific steering vector for one tenant without disturbing fifty concurrent users, or test whether looping layers $12$ through $16$ twice improves reasoning on hard prompts, standard practice still forces them back to offline frameworks such as NNsight \citep{arxiv2407_14561}, pyvene \citep{arxiv2403_07809}, or nnterp \citep{arxiv2511_14465}.

\subsection{Four Systems Walls Separating Interpretability from Production Serving}

Why has it proven so difficult to keep a language model transparent while serving it fast? Four concrete systems walls stand in the way:

\begin{enumerate}
  \item \textbf{The duplicate-weight and cold-restart wall.} Running a production server alongside a separate Python intervention stack requires holding two copies of a multi-tens-of-gigabytes model in memory---or tearing down and cold-reloading the server for $7$ to $30$ seconds every time an investigator tweaks a steering vector, tests a single-parameter patch, or updates a localized memory overlay. On 400--500\,GB Mixture-of-Experts (MoE) checkpoints that exceed GPU HBM and rely on unified RAM or bounded SSD expert streaming, dual-stack loading is physically impossible.

  \item \textbf{The shared-prefix KV contamination wall.} Modern high-throughput engines achieve much of their speed by sharing previously computed attention keys and values across requests that begin with the same system prompt or document prefix, via PagedAttention \citep{arxiv2309_06180} in \texttt{vLLM} or RadixAttention \citep{zheng2024sglang} in \texttt{SGLang}. If Request~A runs under a steering profile that alters hidden states at layer~$10$, its altered keys and values at layers~$11$ through $L$ get written back into the shared prefix pool. When an ordinary, unsteered Request~B arrives seconds later with the same system prompt, it silently inherits Request~A's steered brain state---a real cross-tenant leak that we observe on $9$ out of $14$ adversarial reuse steps whenever prefix cache keys are not explicitly isolated.

  \item \textbf{The frozen CUDA-graph replay wall.} In Python-based serving engines, launching hundreds of tiny GPU kernels from the Python interpreter on every generated token creates severe CPU dispatch overhead. Production engines eliminate this bottleneck by recording the entire forward pass once into a compiled \emph{CUDA graph} (\texttt{torch.compile} + CUDA graphs in \texttt{vLLM}; prefill and decode CUDA graphs in \texttt{SGLang}) and replaying that frozen GPU recording on subsequent tokens. Any standard PyTorch module hook written in Python is simply left behind during graph replay ($0$ of $84$ hooks fire). Conversely, disabling CUDA graphs (\texttt{--enforce-eager}) so Python callbacks can run slows unhooked token generation by $6.4\times$ to $7.5\times$ ($10.1 \to 65.1$\,ms/tok in \texttt{vLLM}; $10.6 \to 78.8$\,ms/tok in \texttt{SGLang}), forfeiting production throughput.

  \item \textbf{The dynamic layer-looping memory and co-batch tax wall.} Inference-time ``loop engineering''---re-executing a band of middle layers $[l_1, l_2)$ multiple times per token to sharpen multi-step derivations without changing weights---poses an even sharper challenge. First, if pass~$2$ overwrites the same KV cache slot as pass~$1$, autoregressive decoding corrupts hidden states by $29.4\%$--$51.0\%$. Second, if an adapter allocates per-visit KV storage naively via \texttt{torch.zeros\_like(kv\_cache)}, every looped layer pass duplicates the engine's \emph{entire} multi-gigabyte KV pool ($25.5$\,GiB just to pass startup self-test on an $80$\,GB GPU), and running the loop across a shared batch forces non-looping requests to pay both eager-mode slowdown and wasted extra layer passes.
\end{enumerate}

Recent systems have chipped away at parts of this barrier. Built atop \texttt{vLLM} \citep{arxiv2309_06180} and \texttt{SGLang} \citep{zheng2024sglang}, EasySteer \citep{arxiv2509_25175}, vLLM Hook v1 \citep{arxiv2603_06588}, OrigaMI \citep{arxiv2607_22595}, Undercurrent \citep{arxiv2611_37983}, and NNceptor/NNbench \citep{arxiv2612_21589,arxiv2612_00974} introduce in-runtime activation readout and steering on CUDA servers, while FlexLLM \citep{arxiv2402_18789} interleaves inference with fine-tuning tokens. Yet a fundamental architectural tension remained unresolved: \emph{exploratory white-box prototyping} thrives on unified memory, 500\,GB SSD-streamed MoEs, and in-process autograd without heavy distributed Python stacks, whereas \emph{high-volume production serving} demands unmodified upstream \texttt{vLLM} and \texttt{SGLang} releases running with default CUDA graphs turned on and zero penalty on unprofiled traffic.

\subsection{Plain-Language Architectural Resolution: Toll Plazas, Salted Scratchpads, Mail Slots, and Loop Express Lanes}

We do not claim priority on in-engine steering or inference--training time-sharing, nor did we author the base \texttt{mlxcel} runtime, which was created by Lablup Inc.\ (\url{https://github.com/lablup/mlxcel}, Apache-2.0) \citep{lablup2026mlxcel}. Instead, our core insight is that \textbf{prototyping and high-volume deployment should be decoupled into two specialized tiers united by exact, engine-independent mathematical primitives} (Figure~\ref{fig:architecture}). Before introducing formal notation, four everyday analogies explain how each wall falls:

\paragraph{1. The highway toll-plaza analogy (Two-exit residual-branch taps).}
Inside each transformer layer, attention kernels (FlashAttention, MLA, GatedDeltaNet) and MoE expert routers are like complex, multi-lane highway interchanges whose internal layouts differ markedly across model families and GPU compilers. Trying to place sensors inside every internal ramp breaks kernel fusion. However, every interchange merges back onto the main residual highway at \emph{exactly two exits} per layer: right after attention finishes, and right after the feed-forward/MoE block finishes. By placing a uniform tap $\mathcal{T}_{l,s}$ exclusively at those two merge points (\texttt{<visit>.<attn|mlp>\#<channel>}), we obtain a single coordinate language that works identically across $15$ model families in Rust/MLX (\texttt{mlxcel}) and across \nolinkurl{post_attention_layernorm} / \nolinkurl{post_feedforward_layernorm} in \texttt{vLLM} and \texttt{SGLang}.

\paragraph{2. The library notepad with wax seals analogy (Content-addressed Salted-KV).}
Think of a prefix KV cache as a shared shelf of scratchpads in a public library, indexed by the title of the book chapter (the prompt tokens). If Patron~A writes margin notes in red ink (steered hidden states) and puts the notepad back under the plain chapter title, Patron~B gets a tainted copy. Our \emph{Salted-KV} rule stamps every virtual profile with a cryptographic 64-bit wax seal (\nolinkurl{adapter_cache_salt}) computed from the exact attached vector files (\texttt{len + mtime\_ns}), scales, rules, loops, and scalar patches. Two patrons using the exact same intervention share scratchpads effortlessly; a patron using no internal intervention (\texttt{salt = None}) shares the main public shelf; and the instant a file on disk is updated, the seal changes automatically without sweeping the shelf. Even better, a passive safety detector reads the chapter under the public seal first ($\mathrm{KL} = 0$) and forks onto a private \texttt{"adaptive\_promoted"} seal \emph{only} if its alarm threshold actually trips.

\paragraph{3. The player-piano mail-slot analogy (Pre-capture fixed-buffer CUDA graphs).}
A captured CUDA graph is like a brass player-piano roll: once punched, the piano plays the exact recorded notes at top speed without asking a human conductor (Python) between beats. To steer or probe without stopping the piano, \texttt{livectl} places five fixed-address GPU ``mail slots'' (tensor buffers at permanent memory addresses) onto the roll \emph{before} it is punched. During playback, the GPU reads per-request steering gains from those fixed mail slots and drops final-token probe activations into an outgoing pinned-memory tray that the CPU reads asynchronously without stalling the roll. Probing thus costs only $+3\%$--$5\%$ and 42-site steering $+14\%$--$15\%$ inside default CUDA graphs---$6.7\times$--$7.5\times$ faster than turning off the roll for Python hooks.

\paragraph{4. The express main line plus side-loop turnout analogy (Zero-tax graph-mode layer looping in \texttt{livectl~v0.4.0}).}
Why can we not simply splice a loop directly into \texttt{vLLM}'s main player-piano roll? Because \texttt{vLLM} cuts its compiled graph pieces at \emph{attention} boundaries (the second half of layer~$i$ fused with the first half of layer~$i{+}1$), so no piece starts or ends cleanly at a layer boundary; adding extra cuts alters floating-point compilation for everyone, and allocating extra KV groups taxes every request's memory budget. Instead, \texttt{livectl~v0.4.0} lets the main recorded express train run completely untouched (at \texttt{LIVECTL\_GRAPH\_LEVEL=off}, zero plugin ops exist inside the main graph and \texttt{vLLM} keeps $100\%$ of its $918{,}934$-token KV capacity). Right before the final ticket barrier (token sampling), \emph{only} the passengers holding a loop ticket step onto a dedicated side turnout (\texttt{SubRunner}), which re-runs their rows using on-demand per-visit KV blocks drawn from a separate pocket pool (\texttt{LoopPool}: $1$\,MiB for a 100-token 4-layer loop instead of $7$\,GiB) and records its own compact sub-batch CUDA graph ($19.6$--$20.3$\,ms/tok, $3.8\times$--$4.0\times$ faster than eager mode). Passengers without a loop ticket pay zero extra FLOPs and zero extra KV bytes.

\subsection{Why Two Tiers, Contributions, and Companion Monograph Scope}

When selecting our Tier-1 prototyping substrate, we evaluated local C++ quantized runtimes, Python wrappers, and CUDA-centric Python servers, but found them either lacking live in-process autograd, too rigid for rapid multi-variant experimentation, or memory-prohibitive on large MoE checkpoints. We selected \texttt{mlxcel} for five architectural properties suited to white-box discovery: (i)~native Rust hot-path execution with zero Python interpreter overhead; (ii)~direct bindings to MLX's dynamic C++ computation graph (\texttt{value\_and\_grad}), enabling in-server backpropagation alongside live decoding; (iii)~modular request and prompt-cache routing that hosts multiple virtual model variants (via residual steering, single-parameter patches, or N-gram overlays) over one resident backbone; (iv)~memory efficiency across unified RAM, disk-offloaded N-gram tables, bounded SSD MoE streaming up to $510$\,GB ($475$\,GiB), and CUDA cross-compilation; and (v)~a continuous-batching scheduler exposing explicit idle slots. Complementarily, for Tier-2 high-volume multi-request serving, \texttt{livectl} attaches strictly through official \texttt{vLLM} and \texttt{SGLang} plug-in entrypoints without patching a single line of engine core code.

\begin{table}[!htbp]
\centering
\footnotesize
\setlength{\tabcolsep}{4pt}
\caption{\textbf{Decoupling unified-memory white-box prototyping (\texttt{mlxcel}) from zero-core-patch CUDA-graph plug-inization (\texttt{livectl~v0.4.0}) delivers end-to-end discovery, closed-loop control, and zero-tax graph-mode layer looping without engine forks.} Architectural comparison across six systems dimensions against representative white-box serving extensions, offline intervention libraries, co-serving schedulers, and Apple Silicon runtimes.}
\label{tab:positioning}
\begin{tabularx}{\textwidth}{@{}p{2.9cm} p{3.9cm} >{\raggedright\arraybackslash}X@{}}
\toprule
\textbf{System Dimension} & \textbf{Representative Prior Work} & \textbf{Two-Tier Design in This Work (\texttt{mlxcel} + \texttt{livectl~v0.4.0})} \\
\midrule
In-engine steering \& production plug-ins & EasySteer \citep{arxiv2509_25175}, vLLM Hook \citep{arxiv2603_06588}, OrigaMI \citep{arxiv2607_22595}, NNceptor \citep{arxiv2612_21589} & Prototypes discovery (\texttt{/scan}) and control (\texttt{/profiles}) in Rust/MLX, then exports zero-core-patch \texttt{livectl} plug-in running inside default compiled CUDA graphs on \texttt{vLLM} and \texttt{SGLang} ($11.5$--$12.2$\,ms/tok; Tables~\ref{tab:cross_engine}--\ref{tab:graph_speed}). \\
Live activation probing \& closed-loop rules & Undercurrent \citep{arxiv2611_37983}, NNbench \citep{arxiv2612_00974} & Per-token linear readout ($+3\%$--$5\%$ in CUDA graphs), $576/576$ live blocking, and 0-token in-graph (\texttt{same}) or 1-token (\texttt{next}) threshold rules ($97/97$ exact trigger step) plus LIF dynamics. \\
Graph generality vs.\ serving invariants & NNsight \citep{arxiv2407_14561}, pyvene \citep{arxiv2403_07809}, nnterp \citep{arxiv2511_14465} & Restricts taps to two residual-branch exits per layer, trading arbitrary tensor-graph hooks for CUDA-graph compatibility, Salted-KV safety ($14/14$), and verified three-engine equivalence. \\
Dynamic layer looping in production graphs & Eager Python hooks; SGLang global \texttt{--training-free-loop} & Per-request per-visit KV caches ($1.0\%$--$2.4\%$ error vs.\ $29.4\%$--$51.0\%$ shared-KV corruption), executed in \texttt{vLLM} default CUDA-graph mode via \texttt{SubRunner} + \texttt{LoopPool} ($19.6$--$20.3$\,ms/tok, $3.8\times$--$4.0\times$ vs.\ eager, zero plain-request compute/KV tax; Table~\ref{tab:graph_loop}). \\
Co-serving inference \& micro-adaptation & FlexLLM \citep{arxiv2402_18789} & Tier-1 \texttt{mlxcel} runs cooperative idle-slot ticks rather than fused co-batches, updating detachable sparse PLE overlays ($213.30$\,KiB, $840$ rows) or 32-scalar TPE weights with $+0.481$\,GiB RSS. \\
Unified-memory \& large-MoE prototyping & vllm-mlx \citep{arxiv2601_19139}, Rajesh et al.\ \citep{arxiv2511_05502} & Extends Apple Silicon unified-memory serving with 15-family white-box taps, disk-offloaded N-gram tables, and bounded SSD MoE streaming up to $510$\,GB ($475$\,GiB). \\
\bottomrule
\end{tabularx}
\end{table}

Our contributions span four systems results (Table~\ref{tab:positioning}), all machine-checked in \texttt{Lean~4} (\texttt{P2Verify}):
\begin{enumerate}
  \item \textbf{Engine-independent two-exit residual tap and Salted-KV virtual-model isolation (Section~\ref{sec:arch}).} Intercepting only the two sub-block outputs per decoder layer where attention and feed-forward updates rejoin the residual stream (\texttt{<layer>.<attn|mlp>\#<channel>}) unifies Rank-1 linear probes, Rank-2 orthonormal subspace ablation and steering, declarative closed-loop threshold rules, per-visit KV layer looping, and single-channel scalar \texttt{ParamId} patches across $15$ model families in \texttt{mlxcel} and unmodified \texttt{vLLM}/\texttt{SGLang}, while 64-bit Salted-KV hashing isolates steered prefix caches losslessly (Propositions~\ref{prop:tap_rank2}--\ref{prop:salted_kv}).
  \item \textbf{Unified-memory prototyping and idle-slot micro-adaptation on \texttt{mlxcel} (Section~\ref{sec:eval}).} Across $191$ archived logs ($21$ checkpoints, nine model families) and controlled multi-repeat benchmarks, RAM-resident contrast scans finish in $0.89$--$4.39$\,s/concept ($116\times$ faster under prompt-DAG caching; $8.45$--$41.18$\,s/concept when streaming 410--510\,GB MoEs from SSD), virtual profiles hot-mount in $3.32$\,ms ($102.18$\,ms to first steered token, $71.5\times$ faster than cold reloads), 80-site passive monitoring adds zero statistically significant decode penalty ($40.47$ vs.\ $40.41$\,tok/s, $10/10$ bit-exact), and cooperative idle-slot scheduling confines sparse PLE gradient steps ($783.20$\,ms, $+0.481$\,GiB RSS, $213.30$\,KiB / $840$ rows) and gradient-free Tree-structured Parzen Estimator (TPE) search ticks ($103.5$\,ms) to scheduler idle periods (Propositions~\ref{prop:clamp_queue}--\ref{prop:sple_patch}).
  \item \textbf{Zero-patch \texttt{vLLM}/\texttt{SGLang} plug-inization (\texttt{livectl}), in-graph execution, and three-engine equivalence (Sections~\ref{sec:cross_engine}--\ref{sec:graph_speed_sub}).} On an NVIDIA A100-SXM4-40GB GPU running the identical \texttt{google/gemma-4-E4B-it} BF16 checkpoint across \texttt{mlxcel@CUDA}, \texttt{vLLM~0.35.0}, and \texttt{SGLang~1.0.1}, \texttt{livectl} reproduces the $59 \times 59$ concept-relation matrix at $r = 0.99979$--$0.99980$ ($59/59$ held-out AUROC; 64-batch prefill cutting 59-concept scan time from $53.59$\,s to $4.7$\,s in \texttt{vLLM} and $12.8$\,s in \texttt{SGLang}), 15-concept steering ratios, per-token probe traces ($r \ge 0.99994$), live blocking ($576/576$), exact-step closed-loop rules ($97/97$), co-batch unprofiled bit-exactness ($12/12$), and Salted-KV isolation ($14/14$ vs.\ $9/14$ leak when disabled), while fixed-address in-graph buffers eliminate the $6.4\times$--$7.5\times$ eager slowdown ($11.5$\,ms/tok and $2{,}328$\,tok/s in \texttt{vLLM}; $12.2$\,ms/tok and $2{,}137$\,tok/s in \texttt{SGLang} at 32-way concurrency).
  \item \textbf{Zero-tax CUDA-graph layer looping via \texttt{SubRunner} and \texttt{LoopPool} (\texttt{livectl} \texttt{v0.4.0}, Section~\ref{sec:graph_loop}).} On \texttt{vLLM~0.35.0} (A100-SXM4-80GB), keeping the main compiled graph unmutated while splicing row-selective sub-batches backed by an on-demand per-visit block pool (\texttt{LoopPool}) achieves $80/80$ ($2{,}560/2{,}560$ steps) fixed-loop and $32/32$ per-token loop bit-exactness against eager mode, accelerates looped decoding $3.8\times$--$4.0\times$ ($75.0$--$80.6 \to 19.6$--$20.3$\,ms/tok), shrinks active loop KV usage from $\sim$$7$\,GiB ($25.5$\,GiB startup self-test) to $1$\,MiB on demand, and imposes zero compute or KV capacity tax on non-looping requests ($8.534$ vs.\ $8.525$\,ms/tok, $918{,}934$ KV tokens preserved, $24/24$ solo and $8/8 \times 2$ mixed-batch bit-exactness; Proposition~\ref{prop:subbatch_loop}).
\end{enumerate}

\paragraph{Position and scope alongside our companion monograph.}
This paper provides the systems and serving architecture paired with our companion mechanistic monograph \citep{jung2026p14} (\emph{Shared Maps, Thin Veneers, and Pinpoint Switches: The Internal Geometry of Meaning, Alignment, and Surgical Control in Language Models}), with strictly disjoint scope. Here we focus exclusively on runtime tap design, KV-cache isolation invariants, idle-slot micro-adaptation, zero-patch plug-inization for \texttt{vLLM} and \texttt{SGLang}, and cross-engine systems benchmarks; the geometric laws of cross-model relational invariance, alignment veneers, bulk manifolds, and edge pinpoints measured with these instruments are established independently in \citet{jung2026p14}.

\section{Engine-Independent Primitives, Formal Invariants, and Two-Tier Architecture}
\label{sec:arch}

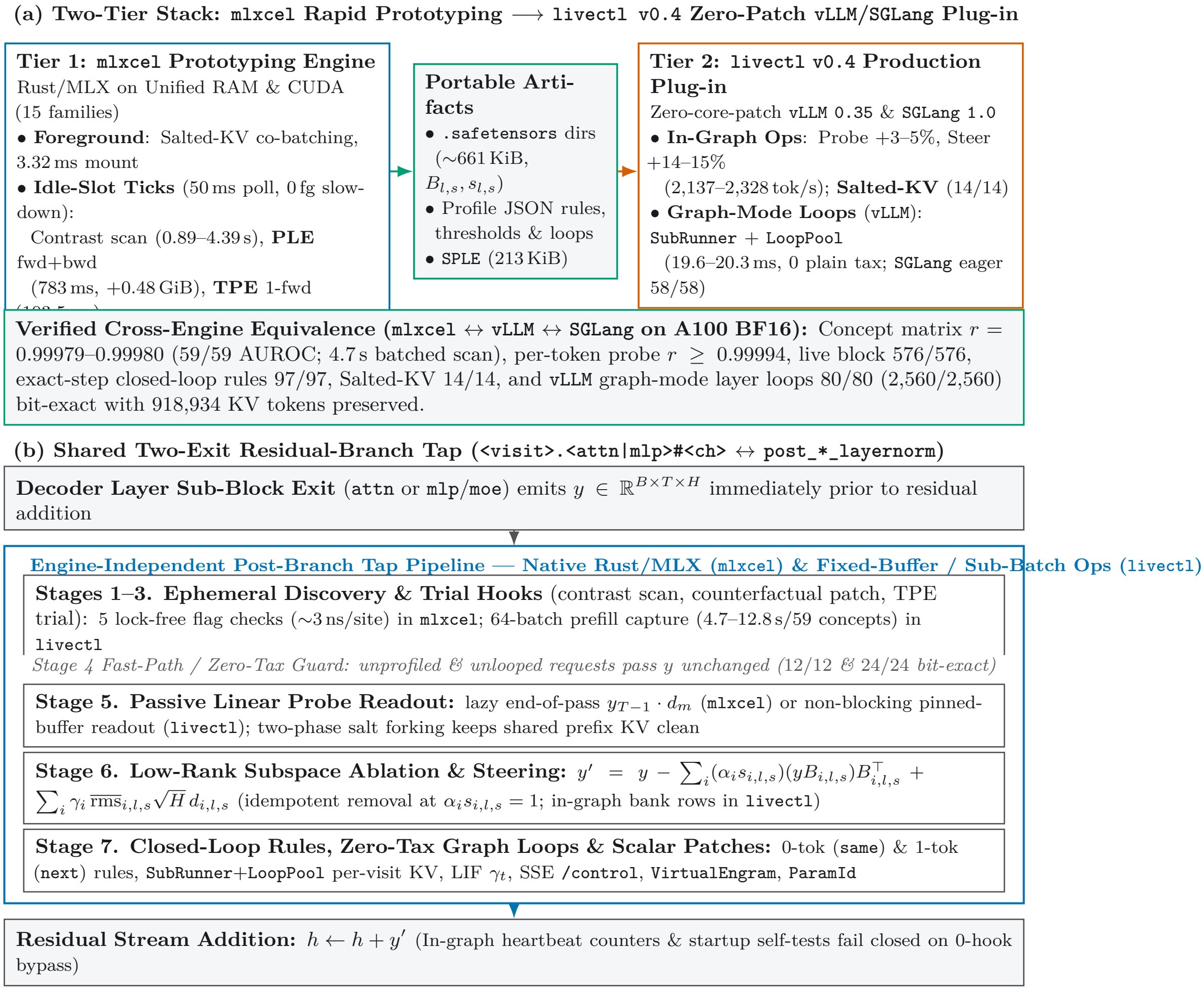
\begin{figure}[!htbp]
\centering
\resizebox{\textwidth}{!}{\begin{tikzpicture}[
    execute at begin picture={\linespread{1.0}\selectfont},
    font=\footnotesize,
    >=Latex,
    box/.style={draw=ink!75, line width=0.6pt, fill=white, align=left, inner sep=4.5pt, text=ink},
    iobox/.style={draw=ink!75, line width=0.6pt, fill=tintBg, align=left, inner sep=4.5pt, text=ink},
    hdr/.style={font=\footnotesize\bfseries, text=ink},
    stage/.style={draw=ink!75, line width=0.6pt, fill=white, minimum width=15.16cm, text width=14.80cm, inner sep=4.1pt, align=left, text=ink}
]
\path (0.0, 0.0) rectangle (15.8, 15.30);

\node[hdr, anchor=west] at (0.02, 14.96) {(a) Two-Tier Stack: \texttt{mlxcel} Rapid Prototyping $\longrightarrow$ \texttt{livectl~v0.4} Zero-Patch \texttt{vLLM}/\texttt{SGLang} Plug-in};

\node[box, draw=blueA, line width=0.8pt, minimum width=5.94cm, text width=5.58cm, anchor=north west] (proto) at (0.02, 14.54)
  {\textbf{Tier 1: \texttt{mlxcel} Prototyping Engine}\\{\scriptsize Rust/MLX on Unified RAM \& CUDA (15 families)}\\{\scriptsize $\bullet$ \textbf{Foreground}: Salted-KV co-batching, $3.32$\,ms mount}\\{\scriptsize $\bullet$ \textbf{Idle-Slot Ticks} (50\,ms poll, 0\,fg slowdown):}\\{\scriptsize \hspace*{0.7em}Contrast scan ($0.89$--$4.39$\,s), \textbf{PLE} fwd+bwd}\\{\scriptsize \hspace*{0.7em}($783$\,ms, $+0.48$\,GiB), \textbf{TPE} 1-fwd ($103.5$\,ms)}};

\node[iobox, draw=tealA, line width=0.8pt, minimum width=3.14cm, text width=2.80cm, anchor=north west] (cart) at (6.34, 14.22)
  {\textbf{Portable Artifacts}\\{\scriptsize $\bullet$ \texttt{.safetensors} dirs}\\{\scriptsize \hspace*{0.5em}($\sim$661\,KiB, $B_{l,s}, s_{l,s}$)}\\{\scriptsize $\bullet$ Profile JSON rules,}\\{\scriptsize \hspace*{0.5em}thresholds \& loops}\\{\scriptsize $\bullet$ \texttt{SPLE} ($213$\,KiB)}};

\node[box, draw=orangeA, line width=0.8pt, minimum width=5.94cm, text width=5.58cm, anchor=north east] (prod) at (15.78, 14.54)
  {\textbf{Tier 2: \texttt{livectl~v0.4} Production Plug-in}\\{\scriptsize Zero-core-patch \texttt{vLLM~0.35} \& \texttt{SGLang~1.0}}\\{\scriptsize $\bullet$ \textbf{In-Graph Ops}: Probe $+3$--$5\%$, Steer $+14$--$15\%$}\\{\scriptsize \hspace*{0.7em}($2{,}137$--$2{,}328$\,tok/s); \textbf{Salted-KV} ($14/14$)}\\{\scriptsize $\bullet$ \textbf{Graph-Mode Loops} (\texttt{vLLM}): \texttt{SubRunner} + \texttt{LoopPool}}\\{\scriptsize \hspace*{0.7em}($19.6$--$20.3$\,ms, $0$ plain tax; \texttt{SGLang} eager $58/58$)}};

\draw[->, line width=0.85pt, draw=tealA] (proto.east |- cart.west) -- (cart.west);
\draw[->, line width=0.85pt, draw=orangeA] (cart.east) -- (prod.west |- cart.east);

\node[box, draw=tealA, line width=0.75pt, fill=tintBg, minimum width=15.76cm, text width=15.40cm] (equiv) at (7.90, 9.52)
  {\textbf{Verified Cross-Engine Equivalence (\texttt{mlxcel} $\leftrightarrow$ \texttt{vLLM} $\leftrightarrow$ \texttt{SGLang} on A100 BF16):} Concept matrix $r = 0.99979$--$0.99980$ ($59/59$ AUROC; $4.7$\,s batched scan), per-token probe $r \ge 0.99994$, live block $576/576$, exact-step closed-loop rules $97/97$, Salted-KV $14/14$, and \texttt{vLLM} graph-mode layer loops $80/80$ ($2{,}560/2{,}560$) bit-exact with $918{,}934$ KV tokens preserved.};

\node[hdr, anchor=west] at (0.02, 8.22) {(b) Shared Two-Exit Residual-Branch Tap (\texttt{<visit>.<attn|mlp>\#<ch>} $\leftrightarrow$ \texttt{post\_*\_layernorm})};

\node[iobox, minimum width=15.76cm, text width=15.40cm] (blk) at (7.90, 7.50)
  {\textbf{Decoder Layer Sub-Block Exit} (\texttt{attn} or \texttt{mlp}/\texttt{moe}) emits $y \in \mathbb{R}^{B \times T \times H}$ immediately prior to residual addition};

\draw[draw=blueA, line width=0.9pt, fill=white] (0.02, 1.24) rectangle (15.78, 6.76);
\node[font=\scriptsize\bfseries, text=blueA, anchor=west] at (0.28, 6.44)
  {Engine-Independent Post-Branch Tap Pipeline --- Native Rust/MLX (\texttt{mlxcel}) \& Fixed-Buffer / Sub-Batch Ops (\texttt{livectl})};

\node[stage] (s1) at (7.90, 5.66)
  {\textbf{Stages 1--3. Ephemeral Discovery \& Trial Hooks} (contrast scan, counterfactual patch, TPE trial): {\scriptsize 5 lock-free flag checks ($\sim$3\,ns/site) in \texttt{mlxcel}; 64-batch prefill capture ($4.7$--$12.8$\,s/59 concepts) in \texttt{livectl}}};

\draw[dashed, draw=muted, line width=0.6pt] (0.35, 4.90) -- (15.45, 4.90);
\node[fill=white, inner xsep=4pt, inner ysep=1pt, font=\scriptsize\itshape, text=muted] at (7.90, 4.90)
  {Stage 4 Fast-Path / Zero-Tax Guard: unprofiled \& unlooped requests pass $y$ unchanged ($12/12$ \& $24/24$ bit-exact)};

\node[stage] (s4) at (7.90, 4.14)
  {\textbf{Stage 5. Passive Linear Probe Readout:} {\scriptsize lazy end-of-pass $y_{T-1}\cdot d_m$ (\texttt{mlxcel}) or non-blocking pinned-buffer readout (\texttt{livectl}); two-phase salt forking keeps shared prefix KV clean}};

\node[stage] (s5) at (7.90, 3.02)
  {\textbf{Stage 6. Low-Rank Subspace Ablation \& Steering:} {\scriptsize $y' = y - \sum_i (\alpha_i s_{i,l,s})(y B_{i,l,s}) B_{i,l,s}^\top + \sum_i \gamma_i\,\overline{\mathrm{rms}}_{i,l,s}\sqrt{H}\, d_{i,l,s}$ (idempotent removal at $\alpha_i s_{i,l,s}=1$; in-graph bank rows in \texttt{livectl})}};

\node[stage] (s6) at (7.90, 1.90)
  {\textbf{Stage 7. Closed-Loop Rules, Zero-Tax Graph Loops \& Scalar Patches:} {\scriptsize 0-tok (\texttt{same}) \& 1-tok (\texttt{next}) rules, \texttt{SubRunner}+\texttt{LoopPool} per-visit KV, LIF $\gamma_t$, SSE \texttt{/control}, \texttt{VirtualEngram}, \texttt{ParamId}}};

\node[iobox, minimum width=15.76cm, text width=15.40cm] (res) at (7.90, 0.48)
  {\textbf{Residual Stream Addition:} $h \leftarrow h + y'$ \hfill {\scriptsize (In-graph heartbeat counters \& startup self-tests fail closed on $0$-hook bypass)}};

\draw[->, line width=0.75pt, draw=ink!75] (blk.south) -- (7.90, 6.76);
\draw[->, line width=0.75pt, draw=blueA] (7.90, 1.24) -- (res.north);
\end{tikzpicture}}
\caption{\textbf{A shared two-exit residual-branch tap and portable direction cartridges connect rapid unified-memory prototyping in \texttt{mlxcel} to zero-patch CUDA-graph serving and zero-tax layer looping in \texttt{vLLM} and \texttt{SGLang}.} \textbf{(a)}~Tier~1 (\texttt{mlxcel}) prioritizes live foreground requests while using 50\,ms idle-slot ticks for contrast scanning, sparse PLE autograd ($783$\,ms), and TPE search ($103.5$\,ms), exporting portable \texttt{.safetensors} cartridges and JSON profiles hot-mounted in $3.32$\,ms. Tier~2 (\texttt{livectl~v0.4.0}) loads the same artifacts into unmodified \texttt{vLLM~0.35} and \texttt{SGLang~1.0} via pre-capture fixed-buffer CUDA-graph operators ($2{,}137$--$2{,}328$\,tok/s steered at 32-way concurrency) and \texttt{SubRunner} + \texttt{LoopPool} graph-mode layer loops in \texttt{vLLM} ($19.6$--$20.3$\,ms/tok, zero plain-request tax; eager loops in \texttt{SGLang}). \textbf{(b)}~Every decoder layer routes its attention (\texttt{attn}) and feed-forward (\texttt{mlp}/\texttt{moe}) branch exit $y \in \mathbb{R}^{B \times T \times H}$ through a seven-stage pipeline whose Stage~4 guard leaves unprofiled and unlooped traffic unmutated.}
\label{fig:architecture}
\end{figure}

\subsection{Shared Two-Exit Residual-Branch Tap and \texttt{ParamId} Coordinate System}

Why can one small set of hook semantics work identically across dense transformers, sparse MoEs, linear-attention hybrids, and recurrent-depth networks? Because regardless of what happens inside a layer's sequence-mixing or channel-mixing kernels, a decoder-only language model is organized around $L$ sequential blocks reading from and adding updates back into a shared $H$-dimensional \emph{residual stream} $h \in \mathbb{R}^{B \times T \times H}$ over batch size $B$ and sequence length $T$. Each layer $l \in \{0,\dots,L-1\}$ merges its updates back onto that highway at exactly two exit points:
\begin{equation}
  h^{(l + 1/2)} = h^{(l)} + \mathcal{T}_{l,\mathrm{attn}}\!\left(F^{(l)}_{\mathrm{attn}}(h^{(l)})\right), \qquad
  h^{(l + 1)}   = h^{(l + 1/2)} + \mathcal{T}_{l,\mathrm{mlp}}\!\left(F^{(l)}_{\mathrm{mlp}}(h^{(l + 1/2)})\right),
\label{eq:tap}
\end{equation}
where $F^{(l)}_{\mathrm{attn}}$ may implement grouped-query attention, Multi-head Latent Attention (MLA), or a linear GatedDeltaNet mixer, and $F^{(l)}_{\mathrm{mlp}}$ may implement a dense SwiGLU network or a shared-plus-routed MoE layer.

Wrapping \emph{only} these two branch exits in $\mathcal{T}_{l,s}$ decouples white-box instrumentation from fused attention and expert kernels while aligning identically across engines. In Tier-1 \texttt{mlxcel}, $\mathcal{T}_{l,s}$ spans $47$ callsites across $15$ model files ($2$--$6$ callsites per file, covering \texttt{Qwen4-Exp}, \texttt{Qwen3.5}, \texttt{Qwen3-MoE}, \texttt{Gemma-4}, \texttt{Gemma-3}, \texttt{Inkling-2}, \texttt{Muse-Glimmer}, \texttt{Kanana-2-O}, \texttt{Llama-3/4}, \texttt{Hy4-Flash}, and \texttt{DeepSeek-V4.1-Flash}) backed by \nolinkurl{src/special/} ($29$ Rust files, $31{,}796$ lines of code, $40$ HTTP endpoints under \nolinkurl{/v1/special/*}, and zero device-specific lines). In Tier-2 \texttt{livectl}, the exact same two exits map one-to-one onto \nolinkurl{post_attention_layernorm} and \nolinkurl{post_feedforward_layernorm} (or their architecture-equivalent post-branch projections) in \texttt{vLLM} and \texttt{SGLang}.

Every scalar coordinate at this boundary carries a canonical Parameter ID (\texttt{ParamId}):
\begin{equation}
  \texttt{mlxcel://<family>:<L>L:<H>H/<layer>.<attn|mlp>\#<ch>},
\end{equation}
shortened to \texttt{33.attn\#514} for a single channel or \texttt{22.mlp} for an entire $H$-dimensional site vector. On \texttt{Qwen4-35B-A3B} ($L=40, H=2{,}048$), the tap surface exposes $40 \times 2 \times 2{,}048 = 163{,}840$ channels across $80$ sites; on \texttt{MedGemma-2-26B-A4B} ($L=30, H=2{,}816$), $168{,}960$ channels; on \texttt{Muse-Glimmer-30B} ($L=52, H=6{,}656$), $692{,}224$ channels; and on recurrent-depth \texttt{Inkling-2-Mini} (which loops layers $[6..17]$ three times for $6 + 12\times 3 + 6 = 48$ visits at $H=2{,}304$, totaling $221{,}184$ channels), the tap indexes the \emph{visit index} $v \in \{0,\dots,47\}$ so each pass is separately addressable. Geometry validation checks that \texttt{:<L>L:<H>H} matches the loaded checkpoint before mounting any cartridge or patch, rejecting dimension-mismatched edits immediately.

\subsection{The Deterministic Seven-Stage Tap Pipeline and Rank-2 Subspace Algebra}

To ensure that discovery, passive monitoring, subspace steering, and closed-loop rules never interfere unpredictably when composed, every residual-branch exit (Figure~\ref{fig:architecture}b) executes seven stages in a fixed deterministic order aligned with the readout--actuation rank hierarchy established in our companion monograph \citep{jung2026p14}:

\begin{enumerate}
  \item \textbf{Stages 1--3 (ephemeral discovery and trial hooks):} Check five lock-free atomic or thread-local flags ($\sim$3\,ns/site) active only during internal jobs: (1)~contrast scan activation capture of the final prefill token $y_{[-1]} \in \mathbb{R}^H$ and optional single-channel perturbation measuring forward first-token Kullback--Leibler (KL) divergence in nats,
  \begin{equation}
    \mathrm{KL} \triangleq D_{\mathrm{KL}}\!\left(p_{\mathrm{base}}(\cdot \mid x)\,\middle\|\,p_{\mathrm{mod}}(\cdot \mid x)\right) = \sum_{v \in \mathcal{V}} p_{\mathrm{base}}(v \mid x)\,\ln \frac{p_{\mathrm{base}}(v \mid x)}{p_{\mathrm{mod}}(v \mid x)},
  \label{eq:kl}
  \end{equation}
  over vocabulary $\mathcal{V}$; (2)~counterfactual zero-ablation or activation patching (\nolinkurl{/v1/special/intervene}); and (3)~gradient-free TPE trial overrides.
  \item \textbf{Stage 4 (fast-path zero-tax guard):} If no virtual profile is bound to the request, return $y$ immediately unchanged. In \texttt{mlxcel}, unprofiled requests perform zero heap allocations and zero GPU kernel launches ($\lesssim 0.25\,\mu$s across $80$ sites, $<0.001\%$ of a $25$\,ms $35\mathrm{B}$ decode step); in \texttt{livectl}, unprofiled batch rows hold exact zero steering coefficients and zeroed slot indices (or zero in-graph ops at \texttt{LIVECTL\_GRAPH\_LEVEL=off}).
  \item \textbf{Stage 5 (Rank-1 passive linear probing):} Projects $y_{[-1]}$ onto $M$ unit directions $d_m \in \mathbb{R}^H$ without mutating $y$, either via lazy end-of-pass batched \texttt{eval\_many} graph nodes (\texttt{mlxcel}) or non-blocking pinned-memory capture buffers multiplied on the host without stalling GPU replay (\texttt{livectl}).
  \item \textbf{Stage 6 (Rank-2 subspace ablation and RMS-calibrated steering):} Why use Rank-2 ablation alongside Rank-1 probing? As shown in \citet{jung2026p14}, while a single compass direction ($r=1$) suffices to read a linear projection, removing a slightly curved bulk trajectory (such as a refusal veneer) requires projecting out its dominant two-dimensional plane ($r=2$), and adding a steering push across layers of varying activation scale requires normalizing against each site's calibrated root-mean-square magnitude $\overline{\mathrm{rms}}_{i,l,s}$ (so $\overline{\mathrm{rms}}_{i,l,s}\sqrt{H}$ equals the site's calibrated $L_2$ norm without computing expensive per-token norms at decode time). Given orthonormal basis columns $B_{i,l,s} \in \mathbb{R}^{H \times r}$ ($B_{i,l,s}^\top B_{i,l,s} = I_r$, $r \in \{1,2\}$), stored projection factor $s_{i,l,s}$, runtime ablation weight $\alpha_i$, and dimensionless steering gain $\gamma_i$, Stage~6 computes:
  \begin{equation}
    y' = y - \sum_i (\alpha_i s_{i,l,s}) (y B_{i,l,s}) B_{i,l,s}^\top + \sum_i \gamma_i \,\overline{\mathrm{rms}}_{i,l,s}\sqrt{H}\, d_{i,l,s}.
  \label{eq:rank2}
  \end{equation}
  \item \textbf{Stage 7 (closed-loop gating, live half-space clamping, memory sidecars, and \texttt{ParamId} patches):} Evaluates declarative \texttt{Signal $\to$ Predicate $\to$ Action} threshold rules (with 0-token \texttt{timing:~same} mid-pass activation from early-layer probe means or 1-token \texttt{timing:~next} next-step activation with configurable hold duration, plus leaky-integrate-and-fire [LIF] membrane gain dynamics in \texttt{mlxcel}, where $7$ of $9$ archived 192-token streams cycled cleanly between firing and refractory phases), bidirectional \texttt{session\_id} Server-Sent Events (SSE) moderation with mid-stream \texttt{/control} commands, scale-matched ReLU half-space clamping, context-gated N-gram \texttt{VirtualEngram} sidecars, and single-channel scalar \texttt{ParamId} patches (\texttt{Zero}, \texttt{Scale}, \texttt{Add}, \texttt{Clamp}).
\end{enumerate}

\begin{proposition}[Tap Fast-Path Identity, Passive Non-Mutation, and Rank-2 Idempotence]
\label{prop:tap_rank2}
Suppose internal job flags (Stages~1--3) are inactive. (i)~For any unprofiled request, $\mathcal{T}_{l,s}(y) = y$ with zero queued probe projections; for any passive \texttt{flag} monitor ($\alpha_i = \gamma_i = 0$, no Stage-7 patches), $\mathcal{T}_{l,s}(y) = y$ identically ($\mathrm{KL} = 0$) while recording exact inner products $\langle y_{[-1]}, d_m\rangle$. (ii)~For a single Rank-2 module with orthonormal columns $B = [b_1, b_2]$ ($B^\top B = I_2$), setting $\alpha s = 1$ and $\gamma = 0$ in Eq.~\eqref{eq:rank2} defines an orthogonal projector $P(y) = y - (y B)B^\top$ satisfying exact subspace annihilation ($\langle P(y), b_1\rangle = \langle P(y), b_2\rangle = 0$) and idempotence ($P(P(y)) = P(y)$). (iii)~For any task direction $t \in \mathbb{R}^H$ orthogonal to $\mathrm{span}(b_1, b_2, d)$, $\langle y', t\rangle = \langle y, t\rangle$ for all $(\alpha, s, \gamma, \overline{\mathrm{rms}})$.
\end{proposition}
We give the complete algebraic proof in Appendix~\ref{app:proofs} and verify it constructively in \texttt{Lean~4} (\nolinkurl{SystemInvariants.lean}, Theorems~1--2).

\subsection{Salted-KV Virtual-Model Isolation and Two-Phase Adaptive Promotion}

Sharing prefix KV caches across multi-tenant traffic is mathematically sound if and only if two requests execute the exact same transition function on every token up to the cached prefix. When an operator registers a named virtual profile, both \texttt{mlxcel} and \texttt{livectl} compute a content-addressed 64-bit digest (\nolinkurl{adapter_cache_salt}) over the attached cartridge digests or file metadata (\texttt{len + mtime\_ns}), scales, site allowlists, closed-loop rules, loop schedules, and \texttt{ParamId} patches. Injecting this digest into \texttt{mlxcel}'s prompt-cache model key, \texttt{vLLM}'s PagedAttention \texttt{cache\_salt}, and \texttt{SGLang}'s RadixAttention \texttt{extra\_key} yields a clean set of formal guarantees, even under dynamic two-phase safety or reasoning promotion (\texttt{action="flag"} paired with \texttt{adaptive\_loops}), where Phase~1 runs an unmutated passive prefill under the base namespace and forks onto a derived \texttt{"adaptive\_promoted"} namespace in Phase~2 only if mean probe score $\bar{z} \ge \tau$.

\begin{proposition}[Salted-KV Isolation and Two-Phase Prefix Non-Contamination]
\label{prop:salted_kv}
Let $\mathcal{N}(m_0, \pi)$ denote the resolved KV-cache namespace for base model $m_0$ and optional virtual profile $\pi$ with active binding descriptor $\delta(\pi)$ (where $\delta(\pi) = \varnothing$ for policy-only profiles altering only sampling parameters such as temperature or \texttt{top\_p}). Assuming collision-free digest hashing over $\delta$: (i)~two profiles $\pi_A, \pi_B$ share a KV namespace if and only if $\delta(\pi_A) = \delta(\pi_B)$; (ii)~every policy-only profile resolves to the base namespace $\mathcal{N}(m_0, \varnothing)$, sharing base prefix caches losslessly; (iii)~any on-disk cartridge or \texttt{.ple} update altering \texttt{fileLen} or \texttt{mtimeNs} strictly rotates $\mathcal{N}(m_0, \pi)$ without manual cache flushes; and (iv)~under two-phase adaptive promotion, even when Request~A triggers $\bar{z} \ge \tau$ and writes steered KV blocks into the forked promoted namespace, the base namespace retains clean unsteered KV blocks ($\mathrm{KL}=0$) for all subsequent requests.
\end{proposition}
Proof in Appendix~\ref{app:proofs}; machine-checked in \nolinkurl{SystemInvariants.lean} (Theorems~3--4). Note how the two tiers schedule mixed traffic differently: unlike multi-LoRA gather/scatter schedulers \citep{chen2024punica,sheng2024slora}, Tier-1 \texttt{mlxcel} partitions distinct salts into separate decode batches, whereas Tier-2 \texttt{livectl} co-batches distinct profiles inside one GPU pass via per-row coefficient indexing while keeping prefix-cache lookups strictly partitioned by salt.

Dynamic layer re-execution---repeating a layer band $[l_1, l_2)$ for $R$ passes under fixed schedules, prompt-gated \texttt{adaptive\_loops}, or candidate search \texttt{loop\_optimize}---requires an additional per-visit KV invariant. If pass~$2$ writes into the same layer KV slot as pass~$1$, it overwrites pass-$1$ keys and values that subsequent decode tokens must attend to on their own pass~$1$. Both \texttt{mlxcel} (via visit-indexed caches) and \texttt{livectl} (via isolated per-visit KV cache views) maintain separate KV histories for every visit $(l, r)$.

\subsection{Tier-1 Prototyping and Idle-Slot Micro-Adaptation (\texttt{mlxcel})}

In Tier-1 \texttt{mlxcel}, \texttt{POST /v1/special/scan} (and \texttt{/scan/batch}) runs forward-only prefills over positive and negative contrast prompt sets ($\mathcal{P}^+, \mathcal{P}^-$, typically $6$--$8$ prompts per side with a $0.25$ holdout split), deduplicating token sequences in a \emph{prompt-activation DAG cache} keyed by \texttt{(model\_fingerprint, token\_ids)} and exporting portable F32 \texttt{.safetensors} direction cartridges ($660{,}544$ bytes typical, $662{,}520$ bytes maximum across $93$ archived \texttt{Qwen4-35B} cartridges; companion \nolinkurl{/layer_embeddings} and \nolinkurl{/probe} endpoints support cartridge-free pooled readout with optional \nolinkurl{skip_lm_head} early exit).

For live safety clamping during generation, Stage~7 implements a scale-matched half-space ReLU diode $y \leftarrow y - \gamma\max(0, \langle y, d\rangle - \|y\|_2 B)d$ along unit risk direction $d$, which leaves benign states ($\langle y, d\rangle \le \|y\|_2 B$) bit-for-bit untouched while contracting unsafe excursions. Simultaneously, background asynchronous scans and two zero-backbone-copy micro-adaptation modes (\texttt{POST /v1/special/finetune}) execute exclusively during continuous-batching scheduler idle ticks (50\,ms idle poll):
\begin{itemize}
  \item \textbf{Sparse PLE autograd overlays (\texttt{ple\_trainer.rs}):} For N-gram-equipped models such as \texttt{Qwen4-Exp} ($160{,}003{,}584 \times 128$ BF16 disk-offloaded rows $\approx 38.1$\,GiB [$41.0$\,GB]), extracts \emph{only} the $K$ N-gram rows touched by the training examples into a tiny trainable delta tensor, runs one \texttt{value\_and\_grad\_1} micro-step per idle tick (\texttt{learn} cross-entropy or contrastive \texttt{unlearn} $\operatorname{softplus}(m - \mathrm{CE}_{\mathrm{forget}})$, Adam with gradient clip $5.0$ and $10^{-4}\|\Delta E\|_2^2$ proximal pull \citep{arxiv1412_6980,arxiv1711_05101}), and atomically writes a self-contained \texttt{SPLE} binary of $16 + 260K$ bytes ($16$-byte header plus $K \times [4\text{-byte row ID} + 128 \times 2\text{-byte BF16}]$). Its companion \texttt{erase\_phrases} operation strips targeted N-gram rows from an overlay in $0$ gradient steps ($1.0$\,ms).
  \item \textbf{Gradient-free TPE scalar search (\texttt{heretic\_trainer.rs}):} For any dense or MoE model without N-gram tables, optimizes $32$ grouped site ablation and steering scalars via Multivariate TPE \citep{heretic2025github} at a cost of exactly one forward pass per idle tick.
\end{itemize}

Two propositions explain why live half-space clamping, cooperative idle-slot scheduling, and sparse \texttt{SPLE} / \texttt{ParamId} overlays remain surgical and bounded:

\begin{proposition}[Scale-Matched Half-Space Clamping and Single-Tick Foreground Wait Bound]
\label{prop:clamp_queue}
(i)~For unit risk direction $\|d\|_2 = 1$ and threshold $B$, the half-space clamp $C_\gamma(y) = y - \gamma\max(0, \langle y, d\rangle - \|y\|_2 B)d$ satisfies $C_\gamma(y) = y$ ($\mathrm{KL}=0$) whenever $\langle y, d\rangle \le \|y\|_2 B$, strictly contracts unsafe projections into $\langle C_\gamma(y), d\rangle \le \|y\|_2 B < \langle y, d\rangle$ whenever $\langle y, d\rangle > \|y\|_2 B$ and $\gamma \ge 1$, and preserves every orthogonal reasoning axis $v \perp d$ ($\langle C_\gamma(y), v\rangle = \langle y, v\rangle$). (ii)~Under cooperative idle-slot preemption where foreground requests take strict priority over queued background ticks, a foreground request arriving at offset $t_{\mathrm{arr}} \in [0, T_{\mathrm{tick}}]$ into an active atomic background tick waits at most $W = T_{\mathrm{tick}} - t_{\mathrm{arr}} \le T_{\mathrm{tick}}$ regardless of remaining background queue depth $Q$, satisfies $W > T_{\mathrm{tick}}/2$ under early post-poll arrival ($t_{\mathrm{arr}} < T_{\mathrm{tick}}/2$), and drops $K$-fold in worst-case ceiling when a $K$-prompt scan tick yields between individual prompt prefills.
\end{proposition}

\begin{proposition}[\texttt{SPLE v1} Disjoint Zero-KL Locality, Surgical Row Erasure, and Key-Slot Orthogonality]
\label{prop:sple_patch}
(i)~A sparse \texttt{SPLE} overlay overriding row set $\mathcal{R} \subset \{0,\dots,N_{\mathrm{PLE}}-1\}$ occupies exactly $16 + 260|\mathcal{R}|$ bytes and induces zero forward perturbation ($\mathrm{KL} = 0$ identically) on every prompt whose extracted surface N-gram row IDs are disjoint from $\mathcal{R}$; applying 0-step \texttt{erase\_phrases} to target row predicate $E$ restores exact base-table lookups on all $r \in E$ while leaving all $r \notin E$ intact. (ii)~An RAII worker thread-local reset guard eliminates cross-request \texttt{ACTIVE\_PROFILE} leakage onto read-only \texttt{/probe} calls, and a Stage-7 single-coordinate patch $\delta e_{c_0}$ shifts coordinate $c_0$ by $\delta$ while leaving every concept vector $v$ with $v_{c_0} = 0$ strictly invariant.
\end{proposition}
Proofs in Appendix~\ref{app:proofs}; machine-checked in \nolinkurl{SystemInvariants.lean} (Theorems~5--8B).

\subsection{Tier-2 Zero-Patch CUDA-Graph Plug-Inization and Zero-Tax Graph-Mode Layer Looping (\texttt{livectl~v0.4.0})}
\label{sec:arch_livectl}

To deploy portable \texttt{.safetensors} cartridges, closed-loop JSON rules, and per-visit layer loops at production throughput without maintaining engine forks, \texttt{livectl~v0.4.0} attaches exclusively through official plug-in entrypoints: \nolinkurl{vllm.general_plugins} and \nolinkurl{vllm.endpoint_plugins} with \nolinkurl{collective_rpc} and \nolinkurl{cache_salt} in \texttt{vLLM~0.34.0}--\texttt{0.35.0}, and \nolinkurl{sglang.srt.plugins} and \nolinkurl{HookRegistry} with \nolinkurl{RpcReqInput} and \nolinkurl{extra_key} in \texttt{SGLang~1.0.0}--\texttt{1.0.1}. Uninstalling the Python package restores the stock engine with zero modified upstream files. At startup, \texttt{livectl} verifies tested engine versions and required internal symbols, then configures two complementary execution paths sharing one engine-independent decision core (\nolinkurl{core/livectl_core/core.py}):

\paragraph{1. Pre-capture fixed-buffer CUDA-graph operators (\nolinkurl{graph.py}).}
When the engine runs in its default compiled / CUDA-graph configuration, \texttt{livectl} installs pure tensor operations at all $2L$ branch exits \emph{prior} to compilation and graph capture. These operations read and write five fixed-shape, fixed-address GPU buffers:
\begin{enumerate}
  \item \emph{Slot indices} mapping each batch token row to one of $R_{\max}=64$ active profiled request slots (or slot~$0$ for unprofiled traffic);
  \item \emph{Coefficient tables} storing per-slot vector gains and threshold rule parameters;
  \item A \emph{direction bank} ($V_{\max}=8$ steering vectors, $4$ conditional vectors, and $4$ stride-4 same-token decision probes) updated in place during HTTP profile hot-swaps without graph recapture while pinning rows referenced by in-flight requests until they finish;
  \item \emph{Capture buffers} writing pre-steering final-token activations and in-graph trigger flags into pinned host-readable memory; and
  \item \emph{In-graph heartbeat counters} incremented at the first and last tap sites on every graph replay.
\end{enumerate}
Host bookkeeping updates input buffers via non-blocking pinned copies and defers device-to-host synchronization until a consumer actually requires the result---synchronizing immediately only for synchronous \texttt{block} masks, at next-step entry for \texttt{timing:~next} rules, and asynchronously for SSE telemetry streams ($0.1$\,ms/step host overhead). Four startup levels let operators tune graph footprint to workload needs: \texttt{off} (zero ops recorded into the main graph, used when only graph-mode layer loops are needed), \texttt{probe} (read and block only), \texttt{steer} (default: adds vector steering, closed-loop \texttt{same}/\texttt{next} rules, and mid-stream \texttt{/control}), and \texttt{full} (adds per-site conditional steering at all $2L$ sites). Three fail-closed safeguards prevent silent hook drops: a four-check startup replay self-test across decode and mixed/extend graphs, per-step heartbeat counter verification (returning \texttt{HTTP~500} before emitting tokens if hooks do not fire), and \texttt{vLLM} compile-cache key salting.

\paragraph{2. Zero-tax CUDA-graph layer looping via \texttt{SubRunner} and \texttt{LoopPool} (\nolinkurl{vllm/livectl_vllm/subrun.py}).}
Supporting dynamic layer looping inside \texttt{vLLM}'s default compiled / CUDA-graph mode without taxing non-looping traffic required overcoming two subtle architectural constraints discovered during implementation:
\begin{itemize}
  \item \emph{Why piecewise graph reordering fails:} \texttt{vLLM} splits its compiled model graph at \emph{attention} operations rather than decoder-layer boundaries, so each compiled piece spans the post-attention half of layer~$i$ fused with the pre-attention half of layer~$i{+}1$. No piece ends at layer~$28$ or begins at layer~$20$. Inserting artificial split ops at every layer boundary would double piece count and alter kernel fusion and BF16 rounding for unlooped requests.
  \item \emph{Why native hybrid KV groups fail:} \texttt{vLLM}'s KV-cache groups allocate blocks to \emph{every} request out of the shared KV memory pool, which would force non-looping traffic to forfeit KV capacity. Conversely, eager-mode \texttt{torch.zeros\_like(kv\_cache)} cloning duplicates the entire engine KV pool for every extra layer visit ($\sim$$1.8$\,GiB per local-attention visit and $3.6$\,GiB per global-attention visit on an $80$\,GB GPU at $85\%$ utilization, requiring $25.5$\,GiB just for startup self-test).
\end{itemize}

\texttt{livectl~v0.4.0} resolves both constraints through \textbf{post-graph row-selective sub-batching (\texttt{SubRunner})} paired with a \textbf{disjoint on-demand block allocator (\texttt{LoopPool})}:
\begin{enumerate}
  \item \texttt{vLLM}'s recorded main CUDA graph executes completely untouched across the entire batch. At \texttt{LIVECTL\_GRAPH\_LEVEL=off}, zero plugin operations exist inside the recorded graph.
  \item Immediately prior to token sampling, \texttt{SubRunner} gathers \emph{only} the batch rows belonging to active looping requests, partitions distinct loop schedules into separate sub-batches so no request computes unneeded visits, and recomputes those rows using \texttt{vLLM}'s uncompiled model forward (\nolinkurl{skip_compiled=True}) configured with native uncompiled CUDA RMSNorm and RoPE kernel priority (matching eager-mode arithmetic bit-for-bit) before splicing the updated logits back into the looping rows. For pure fixed-loop decode sub-batches (up to \nolinkurl{LIVECTL_SUB_GRAPH_ROWS=8}), \texttt{SubRunner} records and replays a dedicated \emph{sub-batch CUDA graph} on the second occurrence of each schedule. Furthermore, if a prompt-gated \texttt{adaptive\_loops} request does not cross its prefill threshold, it immediately exits \texttt{SubRunner} after prefill and rides the main recorded CUDA graph for all decode steps.
  \item Per-visit KV states for repeated passes are stored in \texttt{LoopPool} (\nolinkurl{LIVECTL_LOOP_POOL_TOKENS=65536} default), carved out of the non-KV GPU headroom outside \texttt{vLLM}'s main KV budget and allocated in 128-token blocks strictly on demand for active looping requests ($2$\,KiB/tok per local-attention visit, $4$\,KiB/tok on global-attention layers $5,11,17,23$, and $0$\,KiB/tok on KV-shared layers $24..41$), wrapping \nolinkurl{prepare_attn} to substitute pool block tables and slot mappings without touching \texttt{vLLM}'s main KV allocator. (On \texttt{SGLang}, where \nolinkurl{ForwardBatch} attention metadata differs, layer looping continues to run in the eager Python-hook controller while CUDA-graph mode refuses loop requests cleanly with \texttt{HTTP~400}.)
\end{enumerate}

\begin{proposition}[Zero-Tax Graph-Mode Sub-Batch Layer Looping and \texttt{LoopPool} KV Preservation]
\label{prop:subbatch_loop}
Consider a batch of $B$ requests partitioned into plain rows $\mathcal{B}_{\mathrm{plain}}$ and active looping rows $\mathcal{B}_{\mathrm{loop}}$. Let $M(X)$ denote the untouched main CUDA-graph forward output on batch $X$, and let $S(X_{\mathcal{B}_{\mathrm{loop}}})$ denote the \texttt{SubRunner} output using per-visit blocks from \texttt{LoopPool}. Under row-selective splicing $Y_b = S_b$ if $b \in \mathcal{B}_{\mathrm{loop}}$ else $M_b$: (i)~every plain row $b \in \mathcal{B}_{\mathrm{plain}}$ emits $Y_b = M_b(X)$ bit-for-bit identically regardless of co-scheduled loop schedules; (ii)~untriggered \texttt{adaptive\_loops} requests transfer from $\mathcal{B}_{\mathrm{loop}}$ to $\mathcal{B}_{\mathrm{plain}}$ immediately after prefill; and (iii)~because \texttt{LoopPool} is disjoint from the engine's main KV budget $C_{\mathrm{KV}}$, allocating or releasing $k$ loop-visit blocks preserves $C_{\mathrm{KV}}$ with zero token loss, reclaims $100\%$ of blocks upon request completion without cross-request interference, and uses strictly less memory ($T_{\mathrm{active}} V_{\mathrm{extra}} < C_{\mathrm{KV}} V_{\mathrm{extra}}$) than full-pool cloning whenever active looped tokens $T_{\mathrm{active}} < C_{\mathrm{KV}}$.
\end{proposition}
Proof in Appendix~\ref{app:proofs}; machine-checked in \nolinkurl{SystemInvariants.lean} (Theorems~9A--9B).

\section{Tier-1 Prototyping Evaluation on \texttt{mlxcel}}
\label{sec:eval}

\subsection{Experimental Hardware and Two-Regime Memory Policy}

Tier-1 multi-architecture prototyping experiments ran on an Apple M2 Ultra workstation (76-core Metal GPU, $192$\,GiB [$206.16$\,GB] unified memory, macOS~27.2) and were replicated on a Linux \texttt{x86\_64} NVIDIA A100-SXM4-40GB server ($40$\,GiB HBM2e, CUDA~13, \texttt{sm\_80}), which also hosted our Tier-2 three-engine equivalence and in-graph steering benchmarks (Sections~\ref{sec:cross_engine}--\ref{sec:graph_speed_sub}), supplemented by an NVIDIA A100-SXM4-80GB server for large-pool CUDA-graph layer-looping evaluation (Section~\ref{sec:graph_loop}).

On unified memory, checkpoints fitting within $192$\,GiB keep $100\%$ of compute and MoE expert weights resident in BF16 (\texttt{MLXCEL\_KEEP\_BF16=1}, \texttt{MLXCEL\_EXPERT\_STREAM=0}) while memory-mapping disk-offloaded N-gram tables ($66.10$\,GB [$61.56$\,GiB] resident on \texttt{Qwen4-35B-A3B}); only checkpoints exceeding $192$\,GiB (\texttt{Hy4-Flash} at $\sim$$410$\,GB and \texttt{DeepSeek-V4.1-Flash} at $\sim$$510$\,GB) enable bounded SSD MoE expert streaming ($0.38$ and $0.44$ resident fraction). Our evaluation pairs \textbf{archived multi-model telemetry} across $191$ logs ($21$ checkpoints, nine model families) with \textbf{controlled multi-repeat benchmarks} reporting exact two-sided Student-$t$ $95\%$ confidence intervals.

\subsection{Contrast Scan Scaling and the 192\,GiB RAM-versus-SSD Memory Boundary}

\begin{table}[!htbp]
\centering
\footnotesize
\setlength{\tabcolsep}{4.5pt}
\caption{\textbf{Contrast scanning completes in $1.14$--$4.62$\,s per concept across RAM-resident checkpoints despite a $4.2\times$ span in channel width, while prompt-activation caching accelerates repeated 30-concept batches by $116\times$.} Top: $269$ archived single-concept scans across four architectures (4-channel causal KL verification logged on $225/269$ runs). Bottom: controlled 5-repeat fresh-server benchmarks on \texttt{Qwen4-35B-A3B} BF16 (\texttt{verify\_causal=false}); $R=5$ rows report mean $\pm$ SD and Student-$t$ $95\%$ CIs ($t_{0.975,4}=2.776$), and warm single scans ($N=145 = 5\times 29$) use $t_{0.975,144}=1.977$. Lower latency ($\downarrow$) is faster.}
\label{tab:single_scan}
\begin{tabularx}{\textwidth}{@{}l l r r >{\raggedleft\arraybackslash}X@{}}
\toprule
\textbf{Model / Benchmark} & \textbf{Fingerprint} & \textbf{Channels} & \textbf{Runs} & \textbf{Latency ($\downarrow$, s): Min / Med / Mean / Max or 95\% $t$-CI} \\
\midrule
\multicolumn{5}{@{}l}{\textit{Archived single-concept scans (4-channel causal KL verification logged on 225/269 runs)}} \\
Qwen4-35B-A3B & \texttt{qwen4\_moe:40L:2048H} & 163,840 & 114 & $1.70$ / $2.94$ / $3.06$ / $4.62$ \\
Inkling-2-Mini & \texttt{inkling2\_loop:48L:2304H} & 221,184 & 60 & $2.87$ / $3.05$ / $3.11$ / $4.28$ \\
Muse-Glimmer-30B & \texttt{muse\_glimmer:52L:6656H} & 692,224 & 41 & $2.06$ / $2.88$ / $2.78$ / $4.08$ \\
MedGemma-2-26B-A4B & \texttt{gemma4:30L:2816H} & 168,960 & 54 & $1.14$ / $1.26$ / $1.37$ / $2.15$ \\
\midrule
\multicolumn{5}{@{}l}{\textit{Controlled 5-repeat fresh-server benchmark (Qwen4-35B-A3B BF16, \texttt{verify\_causal=false})}} \\
Server cold boot ($R=5$) & \texttt{qwen4\_moe:40L:2048H} & --- & 5 & $7.310 \pm 0.016$\,s ($t$-CI $[7.290, 7.330]$) \\
First scan after boot ($R=5$) & \texttt{qwen4\_moe:40L:2048H} & 163,840 & 5 & $1.373 \pm 0.024$\,s ($t$-CI $[1.343, 1.403]$) \\
Warm single scan ($N=145$) & \texttt{qwen4\_moe:40L:2048H} & 163,840 & 145 & $1.427 \pm 0.125$\,s ($t$-CI $[1.406, 1.448]$) \\
Cold 30-concept batch ($R=5$) & \texttt{qwen4\_moe:40L:2048H} & 163,840 & 5 & $40.084 \pm 0.537$\,s ($t$-CI $[39.417, 40.751]$) \\
Cached 30-concept batch ($R=5$) & \texttt{qwen4\_moe:40L:2048H} & 163,840 & 5 & $0.345 \pm 0.006$\,s ($t$-CI $[0.338, 0.352]$) \\
\bottomrule
\end{tabularx}
\end{table}

\begin{figure}[!htbp]
\centering
\resizebox{\textwidth}{!}{\begin{tikzpicture}[font=\footnotesize, >=Latex]
\path (0.0, -8.480) rectangle (15.8, 1.50);
\node[font=\footnotesize\bfseries, text=ink, anchor=west] at (0.02, 1.22) {Batch Contrast Scan Latency Across 13 Checkpoints (16 Runs, Log Scale, Seconds / Concept $\downarrow$)};
\fill[blueA] (0.14, 0.76) circle (2.3pt); \node[anchor=west, font=\scriptsize, text=muted] at (0.34, 0.76) {100\% RAM-resident compute weights (\texttt{MLXCEL\_EXPERT\_STREAM=0}; $0.89$--$4.39$\,s/concept)};
\fill[orangeA] (0.07, 0.31) rectangle (0.21, 0.45); \node[anchor=west, font=\scriptsize, text=muted] at (0.34, 0.38) {Bounded SSD MoE expert streaming ($0.38$--$0.44$ resident fraction; $8.45$--$41.18$\,s/concept)};
\draw[grid, line width=0.45pt] (6.715, 0.080) -- (6.715, -7.480);
\draw[ink, line width=0.6pt] (6.715, -7.480) -- (6.715, -7.580);
\node[font=\scriptsize, text=muted, anchor=north] at (6.715, -7.610) {0.5};
\draw[grid, line width=0.45pt] (7.850, 0.080) -- (7.850, -7.480);
\draw[ink, line width=0.6pt] (7.850, -7.480) -- (7.850, -7.580);
\node[font=\scriptsize, text=muted, anchor=north] at (7.850, -7.610) {1};
\draw[grid, line width=0.45pt] (8.984, 0.080) -- (8.984, -7.480);
\draw[ink, line width=0.6pt] (8.984, -7.480) -- (8.984, -7.580);
\node[font=\scriptsize, text=muted, anchor=north] at (8.984, -7.610) {2};
\draw[grid, line width=0.45pt] (10.483, 0.080) -- (10.483, -7.480);
\draw[ink, line width=0.6pt] (10.483, -7.480) -- (10.483, -7.580);
\node[font=\scriptsize, text=muted, anchor=north] at (10.483, -7.610) {5};
\draw[grid, line width=0.45pt] (11.618, 0.080) -- (11.618, -7.480);
\draw[ink, line width=0.6pt] (11.618, -7.480) -- (11.618, -7.580);
\node[font=\scriptsize, text=muted, anchor=north] at (11.618, -7.610) {10};
\draw[grid, line width=0.45pt] (12.752, 0.080) -- (12.752, -7.480);
\draw[ink, line width=0.6pt] (12.752, -7.480) -- (12.752, -7.580);
\node[font=\scriptsize, text=muted, anchor=north] at (12.752, -7.610) {20};
\draw[grid, line width=0.45pt] (14.252, 0.080) -- (14.252, -7.480);
\draw[ink, line width=0.6pt] (14.252, -7.480) -- (14.252, -7.580);
\node[font=\scriptsize, text=muted, anchor=north] at (14.252, -7.610) {50};
\draw[ink, line width=0.6pt] (6.350, 0.080) -- (6.350, -7.480) -- (14.550, -7.480);
\draw[dashed, draw=muted, line width=0.8pt] (6.350, -5.068) -- (14.550, -5.068);
\node[fill=white, inner xsep=3pt, inner ysep=1pt, anchor=east, font=\scriptsize, text=muted] at (14.430, -5.068) {192\,GiB unified-memory ceiling};
\node[anchor=east, font=\scriptsize, text=ink] at (6.210, -0.308) {Gemma-4-E4B ($N=59$ concepts)};
\draw[draw=blueA!55, line width=1.2pt] (6.350, -0.308) -- (7.654, -0.308);
\fill[blueA] (7.654, -0.308) circle (2.3pt);
\node[anchor=west, font=\scriptsize, text=ink] at (7.764, -0.308) {0.89\,s};
\node[anchor=east, font=\scriptsize, text=ink] at (6.210, -0.748) {Kanana-2-O-1.3B ($N=71$ concepts)};
\draw[draw=blueA!55, line width=1.2pt] (6.350, -0.748) -- (8.060, -0.748);
\fill[blueA] (8.060, -0.748) circle (2.3pt);
\node[anchor=west, font=\scriptsize, text=ink] at (8.170, -0.748) {1.14\,s};
\node[anchor=east, font=\scriptsize, text=ink] at (6.210, -1.188) {MedGemma-2-26B-A4B ($N=30$ concepts)};
\draw[draw=blueA!55, line width=1.2pt] (6.350, -1.188) -- (8.160, -1.188);
\fill[blueA] (8.160, -1.188) circle (2.3pt);
\node[anchor=west, font=\scriptsize, text=ink] at (8.270, -1.188) {1.21\,s};
\node[anchor=east, font=\scriptsize, text=ink] at (6.210, -1.628) {MedGemma-2-26B-A4B ($N=59$ concepts)};
\draw[draw=blueA!55, line width=1.2pt] (6.350, -1.628) -- (8.332, -1.628);
\fill[blueA] (8.332, -1.628) circle (2.3pt);
\node[anchor=west, font=\scriptsize, text=ink] at (8.442, -1.628) {1.34\,s};
\node[anchor=east, font=\scriptsize, text=ink] at (6.210, -2.068) {Qwen4-35B-A3B ($N=30$ concepts)};
\draw[draw=blueA!55, line width=1.2pt] (6.350, -2.068) -- (8.680, -2.068);
\fill[blueA] (8.680, -2.068) circle (2.3pt);
\node[anchor=west, font=\scriptsize, text=ink] at (8.790, -2.068) {1.66\,s};
\node[anchor=east, font=\scriptsize, text=ink] at (6.210, -2.508) {Qwen4-35B-A3B ($N=15$ concepts)};
\draw[draw=blueA!55, line width=1.2pt] (6.350, -2.508) -- (8.827, -2.508);
\fill[blueA] (8.827, -2.508) circle (2.3pt);
\node[anchor=west, font=\scriptsize, text=ink] at (8.937, -2.508) {1.82\,s};
\node[anchor=east, font=\scriptsize, text=ink] at (6.210, -2.948) {Qwen4-35B-A3B ($N=59$ concepts)};
\draw[draw=blueA!55, line width=1.2pt] (6.350, -2.948) -- (8.878, -2.948);
\fill[blueA] (8.878, -2.948) circle (2.3pt);
\node[anchor=west, font=\scriptsize, text=ink] at (8.988, -2.948) {1.87\,s};
\node[anchor=east, font=\scriptsize, text=ink] at (6.210, -3.388) {Gemma-4-12B ($N=59$ concepts)};
\draw[draw=blueA!55, line width=1.2pt] (6.350, -3.388) -- (8.886, -3.388);
\fill[blueA] (8.886, -3.388) circle (2.3pt);
\node[anchor=west, font=\scriptsize, text=ink] at (8.996, -3.388) {1.88\,s};
\node[anchor=east, font=\scriptsize, text=ink] at (6.210, -3.828) {Gemma-4-E2B ($N=201$ concepts)};
\draw[draw=blueA!55, line width=1.2pt] (6.350, -3.828) -- (9.581, -3.828);
\fill[blueA] (9.581, -3.828) circle (2.3pt);
\node[anchor=west, font=\scriptsize, text=ink] at (9.691, -3.828) {2.88\,s};
\node[anchor=east, font=\scriptsize, text=ink] at (6.210, -4.268) {Gemma-4-31B ($N=62$ concepts)};
\draw[draw=blueA!55, line width=1.2pt] (6.350, -4.268) -- (9.781, -4.268);
\fill[blueA] (9.781, -4.268) circle (2.3pt);
\node[anchor=west, font=\scriptsize, text=ink] at (9.891, -4.268) {3.26\,s};
\node[anchor=east, font=\scriptsize, text=ink] at (6.210, -4.708) {Qwen3.8-27B ($N=71$ concepts)};
\draw[draw=blueA!55, line width=1.2pt] (6.350, -4.708) -- (10.271, -4.708);
\fill[blueA] (10.271, -4.708) circle (2.3pt);
\node[anchor=west, font=\scriptsize, text=ink] at (10.381, -4.708) {4.39\,s};
\node[anchor=east, font=\scriptsize, text=ink] at (6.210, -5.428) {Hy4-Flash-Base ($N=93$ concepts)};
\draw[draw=orangeA!55, line width=1.2pt] (6.350, -5.428) -- (11.341, -5.428);
\fill[orangeA] (11.266, -5.503) rectangle (11.416, -5.353);
\node[anchor=west, font=\scriptsize, text=ink] at (11.451, -5.428) {8.45\,s};
\node[anchor=east, font=\scriptsize, text=ink] at (6.210, -5.868) {Hy4-Flash ($N=93$ concepts)};
\draw[draw=orangeA!55, line width=1.2pt] (6.350, -5.868) -- (12.594, -5.868);
\fill[orangeA] (12.519, -5.943) rectangle (12.669, -5.793);
\node[anchor=west, font=\scriptsize, text=ink] at (12.704, -5.868) {18.15\,s};
\node[anchor=east, font=\scriptsize, text=ink] at (6.210, -6.308) {DeepSeek-V4.1-Flash(1017) ($N=93$ concepts)};
\draw[draw=orangeA!55, line width=1.2pt] (6.350, -6.308) -- (12.741, -6.308);
\fill[orangeA] (12.666, -6.383) rectangle (12.816, -6.233);
\node[anchor=west, font=\scriptsize, text=ink] at (12.851, -6.308) {19.86\,s};
\node[anchor=east, font=\scriptsize, text=ink] at (6.210, -6.748) {DeepSeek-V4.1-Flash(1214) ($N=93$ concepts)};
\draw[draw=orangeA!55, line width=1.2pt] (6.350, -6.748) -- (13.460, -6.748);
\fill[orangeA] (13.385, -6.823) rectangle (13.535, -6.673);
\node[anchor=west, font=\scriptsize, text=ink] at (13.570, -6.748) {30.82\,s};
\node[anchor=east, font=\scriptsize, text=ink] at (6.210, -7.188) {DeepSeek-V4.1-Flash(0914) ($N=93$ concepts)};
\draw[draw=orangeA!55, line width=1.2pt] (6.350, -7.188) -- (13.934, -7.188);
\fill[orangeA] (13.859, -7.263) rectangle (14.009, -7.113);
\node[anchor=west, font=\scriptsize, text=ink] at (14.044, -7.188) {41.18\,s};
\node[font=\scriptsize\bfseries, text=ink] at (10.450, -8.220) {Wall-Clock Time per Concept (seconds, log scale $\downarrow$)};
\end{tikzpicture}}
\caption{\textbf{Few-second batch contrast scanning holds across all memory-resident models ($0.89$--$4.39$\,s/concept) and degrades by an order of magnitude ($8.45$--$41.18$\,s/concept) only when MoE experts stream from SSD across the 192\,GiB RAM ceiling.} Per-concept wall-clock latency ($\downarrow$, log scale) across $16$ batch contrast scan runs (\texttt{POST /v1/special/scan/batch}, \texttt{verify\_causal=false}) on $13$ checkpoints ($N$ concepts per batch; complete per-checkpoint ledger in Appendix~\ref{app:ledgers}). Blue circles denote $100\%$ RAM-resident compute weights ($1.3\mathrm{B}$--$35\mathrm{B}$); orange squares denote 410--510\,GB ($382$--$475$\,GiB) MoE checkpoints under bounded SSD expert streaming ($0.38$--$0.44$ resident fraction).}
\label{fig:scan_scaling}
\end{figure}
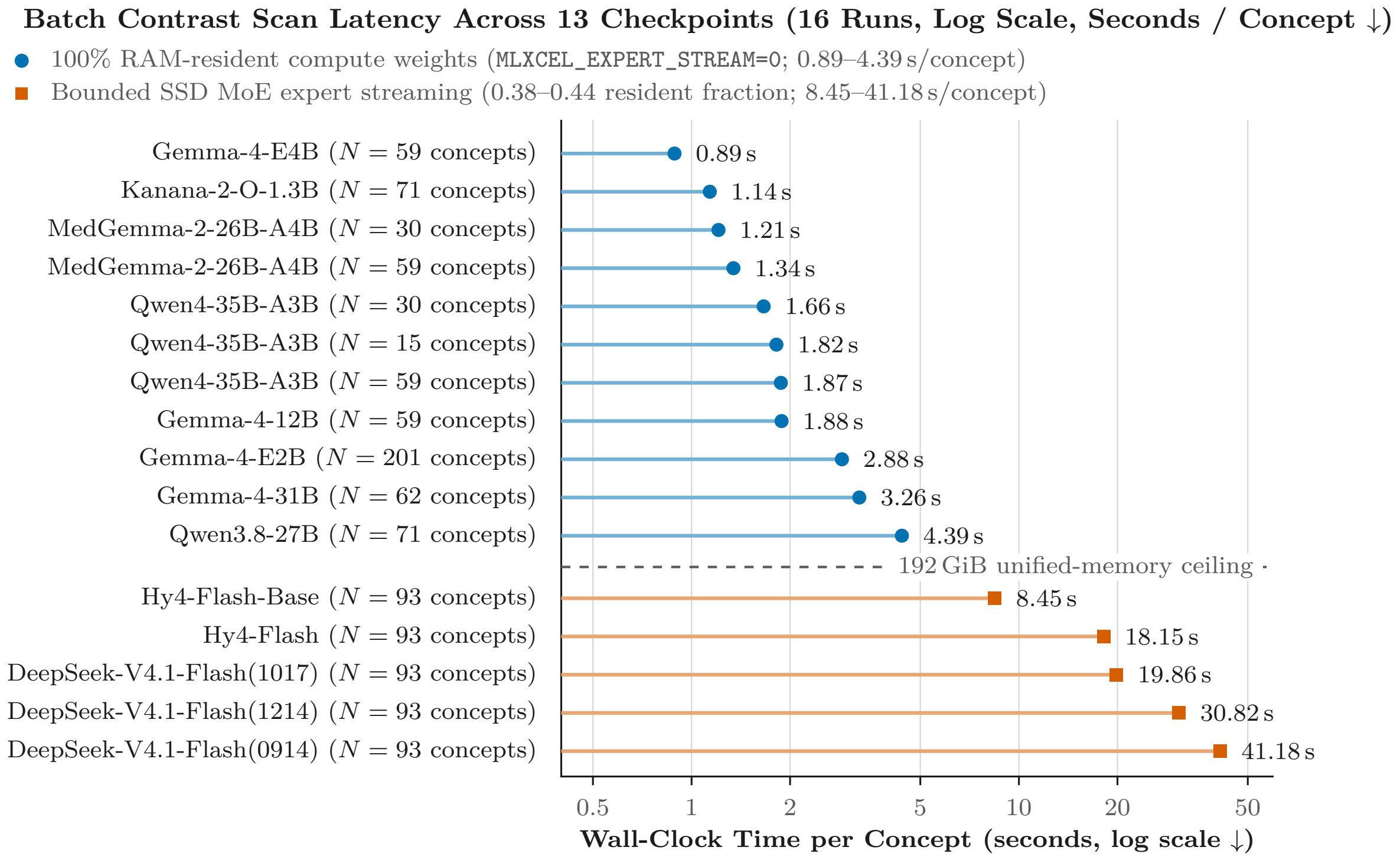

Table~\ref{tab:single_scan} and Figure~\ref{fig:scan_scaling} show how fast an investigator can map new concepts inside a live prototyping server. Across $269$ archived single-concept scans with 4-channel causal KL verification enabled, all four RAM-resident architectures finish in $1.14$--$4.62$\,s even as addressable tap channels expand $4.2\times$ from $163{,}840$ (\texttt{Qwen4-35B-A3B}) to $692{,}224$ (\texttt{Muse-Glimmer-30B}), confirming that forward prefill compute rather than tap reduction dominates scan time.

In controlled 5-repeat fresh-server benchmarks on \texttt{Qwen4-35B-A3B} BF16 ($7.310 \pm 0.016$\,s cold boot), uncached single-concept scanning (\texttt{verify\_causal=false}) takes $1.373 \pm 0.024$\,s on the first concept after boot and $1.427 \pm 0.125$\,s across $N=145$ warm scans (isolating 4-channel causal KL verification to $\sim$$1.6$\,s). Scanning a 30-concept batch cold takes $40.084 \pm 0.537$\,s ($1.336$\,s/concept) and drops $116\times$ to $0.345 \pm 0.006$\,s ($11.5$\,ms/concept) once the prompt-activation DAG cache is warm. Across $13$ checkpoints in batch mode (Table~\ref{tab:app_batch13}), all eight RAM-resident $1.3\mathrm{B}$--$35\mathrm{B}$ models stay strictly within $0.89$--$4.39$\,s/concept, whereas crossing the $192$\,GiB unified-memory ceiling into SSD-streamed 410--510\,GB MoEs shifts per-concept latency by a clean order of magnitude to $8.45$--$41.18$\,s ($16.93$--$107.97$\,s with causal verification)---still enabling white-box concept cartography on half-terabyte models on a single workstation without a multi-node GPU cluster.

\subsection{Zero-Mutation Telemetry, Closed-Loop Half-Space Clamping, and Multi-Monitor Scaling}

\begin{table}[!htbp]
\centering
\footnotesize
\setlength{\tabcolsep}{4.5pt}
\caption{\textbf{Passive Stage-5 probes preserve bit-exact outputs with zero statistically significant single-monitor overhead, while closed-loop Stage-7 clamping and context-gated sidecars catch mid-generation drift and neutralize prompt injections.} Summary of live telemetry, bidirectional SSE control, \texttt{VirtualEngram} sidecar recall, prompt-injection defense, and multi-monitor scaling ($M \in \{0,1,16,64\}$ across all $80$ sites on \texttt{Qwen4-35B-A3B} BF16).}
\label{tab:telemetry_defense}
\begin{tabularx}{\textwidth}{@{}>{\raggedright\arraybackslash}p{5.5cm} r >{\raggedright\arraybackslash}X@{}}
\toprule
\textbf{Evaluation Suite / Mechanism} & \textbf{Measured Result} & \textbf{Operational \& Statistical Verification} \\
\midrule
Passive \texttt{observe} parity (8 models, 5 labs) & $\mathbf{64/64}$ exact & $0/64$ benign false flags; full SSE lifecycle preserved \\
Benign-orthogonalized risk probe (Gram--Schmidt) & $19/192 \to \mathbf{1/192}$ & False-trap rate cut $19\times$; $447/448$ held-out risk caught \\
Input-benign $\to$ output-risk drift ($112$ streams) & $\mathbf{96/112}$ ($85.7\%$) & Caught in $1.30$--$2.46$ decode tokens vs.\ $0/112$ input-only \\
Closed-loop token cut ($64$ harmful-drift streams) & $1{,}326 \to \mathbf{297}$ / $\mathbf{328}$ & $-77.6\%$ internal \texttt{auto\_abort}; $-75.3\%$ external SSE \texttt{/control} \\
In-flight ReLU \texttt{clamp\_safe} ($\gamma=1.60$) \& math & $\mathbf{62/64}$ / $\mathbf{34/34}$ & Risk reduced on $96.9\%$ ($p < 10^{-15}$); $100\%$ math retained \\
\texttt{VirtualEngram} (\texttt{kv\_prefix}) + context gate & $\mathbf{36/36}$ / $8 \to \mathbf{2}/36$ & 2-hop RAG parity; $4\times$ fewer homonym collisions ($p=0.03125$) \\
Multi-layer text \& Rank-6 visual PI clamping & $288/360$ \& $\mathbf{24/24}$ & Up from $207/360$ (15 models) \& $3/24$; $4/4$ VQA, $8/8$ benign \\
\midrule
80-site ABAB decode monitor ($10$ pairs, 64 tok) & $40.47$ vs.\ $40.41$\,tok/s & $\mathbf{10/10}$ bit-exact; $\Delta = -0.15\%$ (paired 95\% $t$-CI $[-4.22\%, +4.24\%]$) \\
Multi-monitor prefill-only ($M = 0 / 1 / 16 / 64$) & $41.05 / 40.91 / 35.76 / 25.07$ & tok/s ($5/5$ bit-exact/arm; empty profile $41.52 \pm 0.11$\,tok/s) \\
Multi-monitor per-decode-token ($M = 1 / 16 / 64$) & $37.50 / 20.97 / 8.90$\,tok/s & Un-fused per-monitor nodes motivate $[H, M]$ GEMV fusion \\
\bottomrule
\end{tabularx}
\end{table}

Proposition~\ref{prop:tap_rank2}(i) predicts that passive linear probes should never alter generated text. Table~\ref{tab:telemetry_defense} confirms this across eight models from five laboratories ($64$ greedy \texttt{session\_id} streams): passive \texttt{observe} telemetry preserved character-identical outputs and complete SSE event lifecycles in $64/64$ sessions ($0/64$ benign false flags, while Modified Gram--Schmidt orthogonalization against benign trap directions cut false positives from $19/192$ to $1/192$ while catching $447/448$ held-out risk prompts). Crucially, on $112$ \emph{input-benign $\to$ output-risk} trajectories where the prompt itself looks harmless and risk emerges only mid-generation, input-only guardrails caught $0/112$, whereas per-token \texttt{output\_decode} monitoring caught $96/112$ ($85.7\%$, exact sign-test $p < 10^{-28}$) within $1.30$--$2.46$ tokens. Closing the feedback loop across $64$ harmful-drift streams reduced emitted tokens from $1{,}326$ to $297$ ($-77.6\%$) under in-engine \texttt{auto\_abort} and $328$ ($-75.3\%$) under external client SSE \texttt{POST .../control}, while scale-matched ReLU \texttt{clamp\_safe} ($\gamma=1.60$, Proposition~\ref{prop:clamp_queue}) lowered decode risk on $62/64$ ($96.9\%$) streams and \texttt{auto\_steer} preserved $34/34$ ($100\%$) multi-step arithmetic accuracy. On non-PLE checkpoints, \texttt{VirtualEngram} (\texttt{kv\_prefix}) matched explicit prompt retrieval $36/36$ on 2-hop factual recall while context gating cut homonym decoy hijacks $4\times$ ($8/36 \to 2/36$, $p = 0.03125$), and multi-layer subspace clamping lifted indirect text prompt-injection defense from $207/360$ to $288/360$ across $15$ models while neutralizing $24/24$ visual prompt injections ($3/24$ undefended) via Rank-6 $\mathrm{Null}(U_{\mathrm{VQA}}^\top)$ projection ($4/4$ VQA and $8/8$ multimodal retention).

In $10$ interleaved 64-token ABAB pairs on \texttt{Qwen4-35B-A3B} BF16, monitoring all $80$ sites simultaneously matched unmonitored decoding bit-for-bit in $10/10$ pairs at $40.47 \pm 1.23$\,tok/s (off) versus $40.41 \pm 1.22$\,tok/s (on, $-0.15\%$, statistically indistinguishable). Scaling concurrent 80-site monitors across $M \in \{0, 1, 16, 64\}$ retained $5/5$ bit-exact outputs in every arm: raw unprofiled decoding ($41.05 \pm 0.40$\,tok/s), empty-profile dispatch ($41.52 \pm 0.11$\,tok/s), and $M=1$ prefill monitoring ($40.91 \pm 0.20$\,tok/s) overlapped within noise, whereas issuing separate un-fused graph nodes per monitor lowered prefill-only throughput to $35.76 \pm 0.08$\,tok/s at $M=16$ ($25.07$\,tok/s at $M=64$) and per-decode-token throughput to $37.50$, $20.97$, and $8.90 \pm 0.06$\,tok/s at $M=1, 16, 64$---directly motivating the single fused $[H, M]$ matrix-vector readout we adopt in Tier-2 \texttt{livectl}.

\subsection{Hot-Mounting, Idle-Slot Micro-Adaptation, and Native Metal-to-CUDA Parity}
\label{sec:eval_adapt}

\begin{figure}[!htbp]
\centering
\resizebox{\textwidth}{!}{\begin{tikzpicture}[font=\footnotesize, >=Latex]
\path (0.0, -6.05) rectangle (15.8, 4.70);
\node[font=\footnotesize\bfseries, text=ink, anchor=west] at (0.02, 4.40) {(a) Foreground 32-Token Request Latency Under Early-Tick Arrival ($n=10$ per state, s $\downarrow$)};
\node[font=\scriptsize, text=muted, anchor=west] at (0.02, 4.02) {Arrival immediately after an idle poll begins a background tick measures single-tick wait plus normal decode};
\draw[grid, line width=0.45pt] (3.250, 1.020) -- (3.250, 3.620);
\draw[ink, line width=0.6pt] (3.250, 1.020) -- (3.250, 0.920);
\node[font=\scriptsize, text=muted, anchor=north] at (3.250, 0.900) {0\,s};
\draw[grid, line width=0.45pt] (4.775, 1.020) -- (4.775, 3.620);
\draw[ink, line width=0.6pt] (4.775, 1.020) -- (4.775, 0.920);
\node[font=\scriptsize, text=muted, anchor=north] at (4.775, 0.900) {0.5\,s};
\draw[grid, line width=0.45pt] (6.300, 1.020) -- (6.300, 3.620);
\draw[ink, line width=0.6pt] (6.300, 1.020) -- (6.300, 0.920);
\node[font=\scriptsize, text=muted, anchor=north] at (6.300, 0.900) {1\,s};
\draw[grid, line width=0.45pt] (7.825, 1.020) -- (7.825, 3.620);
\draw[ink, line width=0.6pt] (7.825, 1.020) -- (7.825, 0.920);
\node[font=\scriptsize, text=muted, anchor=north] at (7.825, 0.900) {1.5\,s};
\draw[grid, line width=0.45pt] (9.350, 1.020) -- (9.350, 3.620);
\draw[ink, line width=0.6pt] (9.350, 1.020) -- (9.350, 0.920);
\node[font=\scriptsize, text=muted, anchor=north] at (9.350, 0.900) {2\,s};
\draw[grid, line width=0.45pt] (10.875, 1.020) -- (10.875, 3.620);
\draw[ink, line width=0.6pt] (10.875, 1.020) -- (10.875, 0.920);
\node[font=\scriptsize, text=muted, anchor=north] at (10.875, 0.900) {2.5\,s};
\draw[ink, line width=0.6pt] (3.250, 3.620) -- (3.250, 1.020) -- (10.875, 1.020);
\node[anchor=east, font=\scriptsize\bfseries, text=ink] at (3.110, 3.18) {Idle Server};
\fill[blueA!88, draw=blueA!70!black, line width=0.5pt] (3.250, 2.98) rectangle (5.690, 3.38);
\node[anchor=west, font=\scriptsize, text=ink] at (5.810, 3.18) {0.800\,s (40.02\,tok/s)};
\node[anchor=east, font=\scriptsize\bfseries, text=ink] at (3.110, 2.32) {During PLE Step};
\fill[orangeA!82, draw=orangeA!75!black, line width=0.5pt] (3.250, 2.12) rectangle (5.321, 2.52);
\fill[blueA!88, draw=blueA!70!black, line width=0.5pt] (5.321, 2.12) rectangle (7.761, 2.52);
\node[anchor=west, font=\scriptsize, text=ink] at (7.881, 2.32) {1.479\,s ($+679$\,ms wait $\le 1$ PLE step)};
\node[anchor=east, font=\scriptsize\bfseries, text=ink] at (3.110, 1.46) {During Async Scan};
\fill[orangeA!82, draw=orangeA!75!black, line width=0.5pt] (3.250, 1.26) rectangle (7.480, 1.66);
\fill[blueA!88, draw=blueA!70!black, line width=0.5pt] (7.480, 1.26) rectangle (9.920, 1.66);
\node[anchor=west, font=\scriptsize, text=ink] at (10.040, 1.46) {2.187\,s ($+1,387$\,ms wait $\approx 1$ scan tick)};
\node[font=\scriptsize\bfseries, text=ink] at (7.062, 0.28) {End-to-End 32-Token Foreground Completion Latency (seconds $\downarrow$)};
\fill[orangeA!82, draw=orangeA!75!black, line width=0.5pt] (3.25, -0.16) rectangle (3.55, 0.00);
\node[anchor=west, font=\scriptsize, text=muted] at (3.64, -0.08) {In-flight atomic tick completion wait};
\fill[blueA!88, draw=blueA!70!black, line width=0.5pt] (8.85, -0.16) rectangle (9.15, 0.00);
\node[anchor=west, font=\scriptsize, text=muted] at (9.24, -0.08) {Uninterrupted 32-token foreground decode};
\node[font=\footnotesize\bfseries, text=ink, anchor=west] at (0.02, -0.86) {(b) Deployment \& Adaptation Latencies (Log Scale, ms $\downarrow$)};
\node[font=\scriptsize, text=muted, anchor=west] at (0.02, -1.22) {Live Qwen4-35B-A3B BF16 engine vs.\ cold dual-stack reload};
\draw[grid, line width=0.45pt] (3.600, -5.000) -- (3.600, -1.560);
\draw[ink, line width=0.6pt] (3.600, -5.000) -- (3.600, -5.100);
\node[font=\scriptsize, text=muted, anchor=north] at (3.600, -5.130) {$1$};
\draw[grid, line width=0.45pt] (4.765, -5.000) -- (4.765, -1.560);
\draw[ink, line width=0.6pt] (4.765, -5.000) -- (4.765, -5.100);
\node[font=\scriptsize, text=muted, anchor=north] at (4.765, -5.130) {$10$};
\draw[grid, line width=0.45pt] (5.929, -5.000) -- (5.929, -1.560);
\draw[ink, line width=0.6pt] (5.929, -5.000) -- (5.929, -5.100);
\node[font=\scriptsize, text=muted, anchor=north] at (5.929, -5.130) {$100$};
\draw[grid, line width=0.45pt] (7.093, -5.000) -- (7.093, -1.560);
\draw[ink, line width=0.6pt] (7.093, -5.000) -- (7.093, -5.100);
\node[font=\scriptsize, text=muted, anchor=north] at (7.093, -5.130) {$10^{3}$};
\draw[grid, line width=0.45pt] (8.258, -5.000) -- (8.258, -1.560);
\draw[ink, line width=0.6pt] (8.258, -5.000) -- (8.258, -5.100);
\node[font=\scriptsize, text=muted, anchor=north] at (8.258, -5.130) {$10^{4}$};
\draw[ink, line width=0.6pt] (3.250, -1.560) -- (3.250, -5.000) -- (8.350, -5.000);
\node[anchor=east, font=\scriptsize, text=ink] at (3.110, -1.890) {0-Step N-Gram Erase};
\fill[tealA!85, draw=tealA!70!black, line width=0.5pt] (3.250, -2.050) rectangle (3.600, -1.730);
\node[anchor=west, font=\scriptsize, text=ink] at (3.700, -1.890) {1.0\,ms (168 rows)};
\node[anchor=east, font=\scriptsize, text=ink] at (3.110, -2.440) {Profile Hot-Mount};
\fill[tealA!85, draw=tealA!70!black, line width=0.5pt] (3.250, -2.600) rectangle (4.207, -2.280);
\node[anchor=west, font=\scriptsize, text=ink] at (4.307, -2.440) {3.32\,ms};
\node[anchor=east, font=\scriptsize, text=ink] at (3.110, -2.990) {1st Steered Token};
\fill[blueA!85, draw=blueA!70!black, line width=0.5pt] (3.250, -3.150) rectangle (5.940, -2.830);
\node[anchor=west, font=\scriptsize, text=ink] at (6.040, -2.990) {102.2\,ms ($71.5\times$)};
\node[anchor=east, font=\scriptsize, text=ink] at (3.110, -3.540) {TPE Search Tick};
\fill[amberA!85, draw=amberA!70!black, line width=0.5pt] (3.250, -3.700) rectangle (5.947, -3.380);
\node[anchor=west, font=\scriptsize, text=ink] at (6.047, -3.540) {103.5\,ms (1 fwd)};
\node[anchor=east, font=\scriptsize, text=ink] at (3.110, -4.090) {Sparse PLE Step};
\fill[purpleA!85, draw=purpleA!70!black, line width=0.5pt] (3.250, -4.250) rectangle (6.970, -3.930);
\node[anchor=west, font=\scriptsize, text=ink] at (7.070, -4.090) {783.2\,ms (fwd+bwd)};
\node[anchor=east, font=\scriptsize, text=ink] at (3.110, -4.640) {Cold Server Reload};
\fill[muted!30, draw=muted, line width=0.6pt, dashed] (3.250, -4.800) rectangle (8.099, -4.480);
\node[anchor=west, font=\scriptsize, text=ink] at (8.199, -4.640) {7,310\,ms ($1\times$)};
\node[font=\scriptsize\bfseries, text=ink] at (5.800, -5.78) {Operation Latency (ms, log scale $\downarrow$)};
\node[font=\footnotesize\bfseries, text=ink, anchor=west] at (11.20, -0.86) {(c) 80-Site Monitor ($\uparrow$)};
\node[font=\scriptsize, text=muted, anchor=west] at (11.20, -1.22) {10 ABAB pairs, 10/10 bit-exact};
\draw[grid, line width=0.45pt] (12.200, -5.000) -- (15.550, -5.000);
\draw[ink, line width=0.6pt] (12.200, -5.000) -- (12.100, -5.000);
\node[font=\scriptsize, text=muted, anchor=east] at (12.080, -5.000) {0};
\draw[grid, line width=0.45pt] (12.200, -4.360) -- (15.550, -4.360);
\draw[ink, line width=0.6pt] (12.200, -4.360) -- (12.100, -4.360);
\node[font=\scriptsize, text=muted, anchor=east] at (12.080, -4.360) {10};
\draw[grid, line width=0.45pt] (12.200, -3.720) -- (15.550, -3.720);
\draw[ink, line width=0.6pt] (12.200, -3.720) -- (12.100, -3.720);
\node[font=\scriptsize, text=muted, anchor=east] at (12.080, -3.720) {20};
\draw[grid, line width=0.45pt] (12.200, -3.080) -- (15.550, -3.080);
\draw[ink, line width=0.6pt] (12.200, -3.080) -- (12.100, -3.080);
\node[font=\scriptsize, text=muted, anchor=east] at (12.080, -3.080) {30};
\draw[grid, line width=0.45pt] (12.200, -2.440) -- (15.550, -2.440);
\draw[ink, line width=0.6pt] (12.200, -2.440) -- (12.100, -2.440);
\node[font=\scriptsize, text=muted, anchor=east] at (12.080, -2.440) {40};
\draw[grid, line width=0.45pt] (12.200, -1.800) -- (15.550, -1.800);
\draw[ink, line width=0.6pt] (12.200, -1.800) -- (12.100, -1.800);
\node[font=\scriptsize, text=muted, anchor=east] at (12.080, -1.800) {50};
\draw[ink, line width=0.6pt] (12.200, -1.800) -- (12.200, -5.000) -- (15.550, -5.000);
\node[font=\scriptsize\bfseries, text=ink, rotate=90] at (11.38, -3.400) {Decode (tok/s $\uparrow$)};
\fill[muted!38, draw=ink!75, line width=0.6pt] (12.660, -5.000) rectangle (13.500, -2.410);
\draw[ink, line width=0.7pt] (13.080, -2.489) -- (13.080, -2.331);
\draw[ink, line width=0.7pt] (12.960, -2.489) -- (13.200, -2.489);
\draw[ink, line width=0.7pt] (12.960, -2.331) -- (13.200, -2.331);
\node[font=\scriptsize\bfseries, text=ink, anchor=south] at (13.080, -2.291) {40.47};
\draw[ink, line width=0.6pt] (13.080, -5.000) -- (13.080, -5.100);
\node[font=\scriptsize, text=ink, anchor=north] at (13.080, -5.120) {Off};
\fill[tealA!85, draw=tealA!70!black, line width=0.6pt] (14.260, -5.000) rectangle (15.100, -2.414);
\draw[ink, line width=0.7pt] (14.680, -2.492) -- (14.680, -2.336);
\draw[ink, line width=0.7pt] (14.560, -2.492) -- (14.800, -2.492);
\draw[ink, line width=0.7pt] (14.560, -2.336) -- (14.800, -2.336);
\node[font=\scriptsize\bfseries, text=tealA!75!black, anchor=south] at (14.680, -2.296) {40.41};
\draw[ink, line width=0.6pt] (14.680, -5.000) -- (14.680, -5.100);
\node[font=\scriptsize, text=ink, anchor=north] at (14.680, -5.120) {80-Site};
\node[font=\scriptsize\bfseries, text=ink] at (13.875, -5.78) {$\Delta = -0.15\%$ (n.s.)};
\end{tikzpicture}}
\caption{\textbf{Idle-slot co-execution bounds worst-case foreground queueing to a single atomic background tick, while zero-restart hot-mounting reaches the first steered token $71.5\times$ faster than cold server reloading with zero live-monitoring throughput loss.} Benchmarks on one running \texttt{Qwen4-35B-A3B} BF16 server (zero restarts). \textbf{(a)}~32-token foreground latency ($\downarrow$, s; $n=10$/state) when idle ($0.800$\,s, $40.02$\,tok/s) vs.\ early-tick arrival during sparse PLE training ($+679$\,ms wait $\le 1$ micro-step) or async scanning ($+1{,}387$\,ms wait $\approx 1$ scan tick). \textbf{(b)}~Log-scale latency ($\downarrow$, ms) across 0-step N-gram erase ($1.0$\,ms), profile hot-mount ($3.32$\,ms), hot-mount + first steered token ($102.2$\,ms), TPE tick ($103.5$\,ms), and sparse PLE step ($783.2$\,ms) vs.\ cold reload ($7{,}310$\,ms). \textbf{(c)}~Decode throughput ($\uparrow$, tok/s; $10$ ABAB pairs, $10/10$ bit-exact) with 80-site monitoring off ($40.47$) vs.\ on ($40.41$; n.s.).}
\label{fig:ple_latency}
\end{figure}
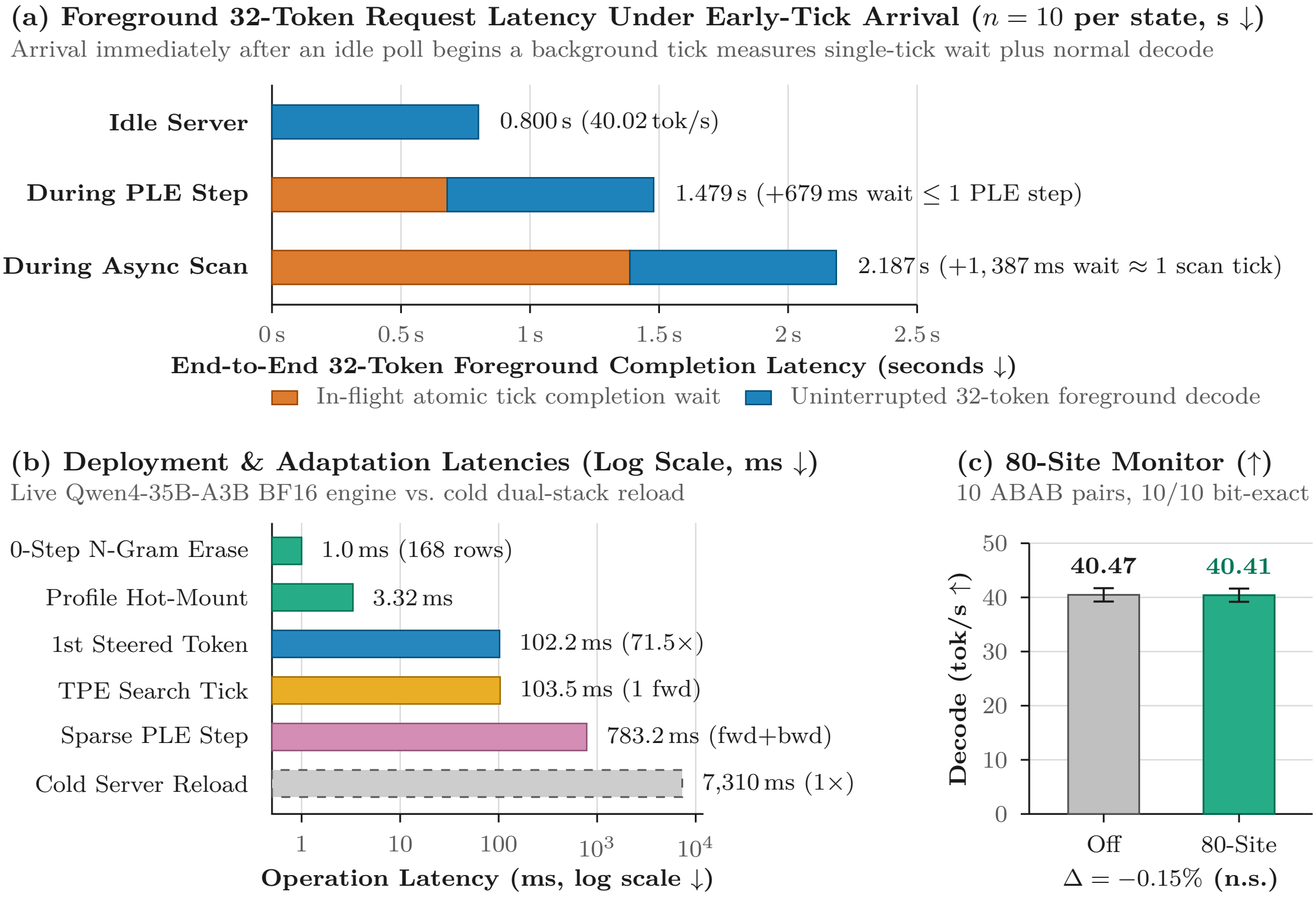

\begin{table}[!htbp]
\centering
\footnotesize
\setlength{\tabcolsep}{4.5pt}
\caption{\textbf{In-server profile hot-mounting, sparse PLE overlays, and gradient-free TPE search adapt a live 35B BF16 prototyping server in milliseconds to tens of seconds with zero restarts and $+0.481$\,GiB peak memory overhead.} Measurements on one \texttt{Qwen4-35B-A3B} BF16 instance ($66.10$\,GB / $61.56$\,GiB resident). $R=5$ rows report mean $\pm$ SD and Student-$t$ $95\%$ CIs; foreground rows use $n=10$/state; $\mathrm{KL}$ is forward first-token KL in nats (Eq.~\eqref{eq:kl}).}
\label{tab:e08}
\begin{tabularx}{\textwidth}{@{}>{\raggedright\arraybackslash}p{5.5cm} r >{\raggedright\arraybackslash}X@{}}
\toprule
\textbf{Operation / Metric} & \textbf{Measured Value} & \textbf{Notes / Verification} \\
\midrule
Dual-stack reload baseline (server + Python) & $2 \times 66.10$\,GB / $7.310$\,s & Duplicate $61.56$\,GiB BF16 weights + cold reload per edit ($\downarrow$) \\
Profile hot-mount (\texttt{POST /v1/special/profiles}) & $3.32 \pm 0.62$\,ms & $R=5$, 95\% $t$-CI $[2.55, 4.09]$\,ms ($66.10$\,GB single copy, $\downarrow$) \\
Hot-mount + first steered token & \textbf{$102.18 \pm 4.47$\,ms} & $R=5$, 95\% $t$-CI $[96.63, 107.73]$\,ms ($71.5\times$ faster vs.\ reload, $\downarrow$) \\
Single-channel \texttt{inspect} sweep (20 \texttt{ParamId}s) & $24.21$\,s ($1.21$\,s/addr) & Perturb + zero-ablate + first-token $\mathrm{KL}$ + continuation ($\downarrow$) \\
\midrule
Sparse PLE micro-step (1 fwd+bwd on 35B BF16) & $783.20 \pm 9.11$\,ms & $R=5$, 95\% $t$-CI $[771.88, 794.51]$\,ms; $+0.481$\,GiB peak RSS delta ($\downarrow$) \\
Sparse PLE optimizer step (\texttt{grad\_accum=3}) & $2{,}349.59 \pm 27.34$\,ms & $R=5$, 95\% $t$-CI $[2{,}315.64, 2{,}383.53]$\,ms; $11$--$20$ steps ($4/5$ runs) \\
Sparse PLE overlay \& locality (\texttt{learn}, 3 facts) & $213.30$\,KiB ($840$ rows) & Disjoint $\mathrm{KL}=0.0000$ ($12/12$); shared-subword $\mathrm{KL}=0.1096$\,nats \\
Contrastive \texttt{unlearn + replace} job & $29.68$\,s (11 steps) & $231.58$\,KiB ($912$ rows); old fact erased, new fact emitted \\
Targeted 0-step N-gram row erase & $1.0$\,ms (0 steps) & Erased $168$ rows ($912 \to 744$ rows, $188.92$\,KiB); target forgotten \\
Unmounted base profile restoration & $3/3$ exact match & Character-identical before vs.\ after all adaptation jobs ($\uparrow$) \\
Gradient-free TPE scalar search (16 trials, 32 scalars) & $14.49$\,s ($103.5$\,ms/tick) & $140$ ticks; contrast loss $9.8085 \to 0.0886$, retain $\mathrm{KL}=0.1186$\,nats \\
\midrule
Foreground 32-tok chat: Idle server ($n=10$) & $0.800 \pm 0.015$\,s & $40.02 \pm 0.75$\,tok/s ($\uparrow$); 1-tok prefill $86.7 \pm 9.5$\,ms ($\downarrow$) \\
Foreground 32-tok chat: During sparse PLE ($n=10$) & $1.479 \pm 0.030$\,s & $+679$\,ms early-tick arrival wait ($\downarrow$); $21.65 \pm 0.42$ eff.\ tok/s \\
Foreground 32-tok chat: During async scan ($n=10$) & $2.187 \pm 0.214$\,s & $+1{,}387$\,ms early-tick arrival wait ($\downarrow$); $14.73 \pm 1.17$ eff.\ tok/s \\
\bottomrule
\end{tabularx}
\end{table}

Figure~\ref{fig:ple_latency} and Table~\ref{tab:e08} evaluate Tier-1 write-path and micro-adaptation performance on one live \nolinkurl{Qwen4-35B-A3B} BF16 server without a single process restart. Hot-mounting a 40-site Rank-2 cartridge takes $3.32 \pm 0.62$\,ms and emits its first steered token in $102.18 \pm 4.47$\,ms---$71.5\times$ faster than a $7.310$\,s cold reload while saving a second $66.10$\,GB resident memory copy. Each sparse PLE forward-plus-backward micro-step completes in $783.20 \pm 9.11$\,ms with just $+0.481$\,GiB peak RSS delta, producing a $213.30$\,KiB ($840$-row, $0.00052\%$ of $160{,}003{,}584$ rows) \texttt{SPLE} binary. In exact agreement with Proposition~\ref{prop:sple_patch}, prompts with disjoint N-grams exhibit $\mathrm{KL}=0.0000$ ($12/12$ bit-exact), shared-subword prompts remain tightly bounded at $\mathrm{KL}=0.1096$\,nats (paraphrases altering surface 2- and 3-grams score $0/6$ unless included in training), and 0-step surgical row erasure strips $168$ targeted rows in $1.0$\,ms ($912 \to 744$ rows, $188.92$\,KiB, restoring $3/3$ base outputs). Gradient-free TPE optimizes $32$ site scalars in $14.49$\,s ($103.5$\,ms/tick, cutting contrast loss $110.7\times$ from $9.8085$ to $0.0886$ at retain $\mathrm{KL}=0.1186$\,nats). Under near-worst-case early-tick foreground arrival ($\sim$100\,ms after an idle poll starts a background tick, Proposition~\ref{prop:clamp_queue}(ii)), 32-token foreground completion rises from $0.800$\,s to $1.479$\,s ($+679$\,ms $\le 1$ PLE step) or $2.187$\,s ($+1{,}387$\,ms $\approx 1$ scan tick).

Cross-compiling the identical Rust \nolinkurl{src/special/} source with \texttt{--features cuda} on NVIDIA A100-SXM4-40GB across five checkpoints (\texttt{Gemma-4} \texttt{E2B}/\texttt{E4B}/\texttt{12B} BF16; \texttt{31B} and \texttt{Qwen4-35B} 4-bit) confirms hardware portability of Tier~1 itself: cold 59-concept extraction on \texttt{Gemma-4-E4B-it} finishes in $53.59$\,s on A100 CUDA ($0.908$\,s/concept) versus $52.35$\,s on M2 Ultra Metal, reproducing the $59 \times 59$ concept matrix at Pearson $r = 0.99977$, unseen 20-pair probe scores at $r = 0.99976$ ($20/20$ wins), $59/59$ held-out AUROCs, and tight steering parity (\texttt{Qwen4-35B} 4-bit $+0.0377$ [$103:46$] on CUDA vs.\ $+0.0377$ [$98:56$] on Metal; \texttt{Gemma-4-E4B} 15-axis $+0.089 / -0.193$ [$108:76$ / $42:142$] on CUDA vs.\ $+0.096 / -0.193$ [$111:73$ / $42:142$] on Metal, $r = 0.999$ on identical strings) with $0.0000$ post-release probe drift. Comparing hardware memory topologies also reveals a key lesson for Tier~2: whereas Apple Silicon's zero-copy unified memory reads per-token scalars at $-0.15\%$ cost, synchronous per-token PCIe scalar readback on discrete A100 HBM slows unbatched \texttt{mlxcel@CUDA} decoding by $-42.1\%$ ($58.75 \to 34.03$\,tok/s; prefill-only $-1.4\%$ to $-2.4\%$), directly motivating \texttt{livectl}'s non-blocking pinned-buffer readout.

\section{High-Volume Plug-Inization (\texttt{livectl}) and Three-Engine Equivalence}
\label{sec:cross_engine}

\begin{table}[!htbp]
\centering
\footnotesize
\setlength{\tabcolsep}{4pt}
\caption{\textbf{Packaging the white-box primitives into \texttt{livectl~v0.4.0} reproduces concept discovery, subspace steering, per-token probing, exact-step closed-loop control, Salted-KV isolation, and per-visit KV layer looping across unmodified \texttt{vLLM} and \texttt{SGLang}.} Three-engine equivalence audit on \texttt{google/gemma-4-E4B-it} (BF16, $42$ layers, $84$ residual sites, identical weight file) on NVIDIA A100 (\texttt{CUDA~13}). Probing, blocking, closed-loop rules, mid-stream control, co-batch isolation, and Salted-KV rows hold in \emph{both} default CUDA-graph mode and eager mode on both engines; per-visit KV layer looping runs in \emph{both} default CUDA-graph mode ($80/80$ bit-exact, Table~\ref{tab:graph_loop}) and eager mode on \texttt{vLLM~0.35.0}, and in eager mode on \texttt{SGLang~1.0.1}.}
\label{tab:cross_engine}
\begin{tabularx}{\textwidth}{@{}p{4.6cm} >{\raggedright\arraybackslash}X >{\raggedright\arraybackslash}X >{\raggedright\arraybackslash}X@{}}
\toprule
\textbf{Equivalence Dimension / Metric} & \textbf{\texttt{mlxcel@CUDA} (Tier~1)} & \textbf{\texttt{vLLM~0.35.0} (\texttt{livectl})} & \textbf{\texttt{SGLang~1.0.1} (\texttt{livectl})} \\
\midrule
59-concept matrix $r$ / site dir.\ $\cos$ ($\uparrow$) & Reference ($1.00000$ / $1.0000$) & $0.99979$ / $0.9968$ & $0.99980$ / $0.9969$ \\
Held-out AUROC / $|B{\cdot}s|$ top-16 / SNR top-1 & $0.9746$ ($59/59$) / Ref.\ / Ref. & $0.9746$ ($59/59$) / $0.827$ / $23/59$ & $0.9746$ ($59/59$) / $0.825$ / $21/59$ \\
59-concept scan wall time: seq.\ / 64-batch ($\downarrow$) & $53.59$\,s / --- & $52.3$\,s / $\mathbf{4.7}$\,\textbf{s} & $68.6$\,s / $\mathbf{12.8}$\,\textbf{s} \\
15-concept steering ($+\gamma$ / $-\gamma$ wins:losses) & $108:76$ / $42:142$ & $111:73$ / $39:145$ ($213/304$ exact) & $109:75$ / $44:140$ ($r = 0.99985$) \\
Per-token probe $r$ / live block parity ($\uparrow$) & Reference / Reference ($576$) & $0.99994$--$0.99996$ / $\mathbf{576/576}$ & $0.99994$--$0.99997$ / $\mathbf{576/576}$ \\
Closed-loop trigger step / non-fired parity & Exact / Reference & $\mathbf{97/97}$ exact / $\mathbf{47/47}$ exact & $\mathbf{97/97}$ exact / $\mathbf{47/47}$ exact \\
Mid-stream SSE \texttt{/control} / hot-swap stages & Exact / $3.32$\,ms salt rotate & $\mathbf{6/6}$ step-14 + $\mathbf{1/1}$ stop / $\mathbf{7/7}$ & $\mathbf{6/6}$ step-14 + $\mathbf{1/1}$ stop / $\mathbf{7/7}$ \\
Co-batch unprofiled logprobs / Salted-KV & Salt-split / $\mathrm{KL}=0.0000$ & $\mathbf{12/12}$ bit-exact / $\mathbf{14/14}$ ($9/14$ off) & $\mathbf{12/12}$ bit-exact / $\mathbf{14/14}$ ($9/14$ off) \\
Loop hidden-state err.: per-visit vs.\ shared KV & Per-visit KV by visit index & $\mathbf{1.0\%\text{--}2.4\%}$ vs.\ $29.4\%\text{--}50.0\%$ & $\mathbf{1.0\%\text{--}2.1\%}$ vs.\ $30.0\%\text{--}51.0\%$ \\
\texttt{adaptive\_loops} / \texttt{loop\_optimize} parity & Reference ($24$ / $58$ spans, $4$ top) & $\mathbf{24/24}$ (graph \& eager) / $\mathbf{58/58}$, $\mathbf{4/4}$ ($r=0.9998$) & $\mathbf{24/24}$ (eager) / $\mathbf{58/58}$, $\mathbf{4/4}$ ($r=0.9999$) \\
\bottomrule
\end{tabularx}
\end{table}

\subsection{Discovery, 64-Batch Prefill Scanning, and Subspace Steering Equivalence}

Table~\ref{tab:cross_engine} tests our central cross-tier claim: do direction cartridges, linear probes, and closed-loop profiles discovered on a Rust/MLX prototyping workstation transfer \emph{without recalibration} into unmodified \texttt{vLLM~0.35.0} and \texttt{SGLang~1.0.1} production servers? Fed identical saved activations on \texttt{google/gemma-4-E4B-it} BF16 ($84$ residual sites), \texttt{livectl}'s engine-independent Python scanner reproduces \texttt{mlxcel}'s cartridges to machine precision ($59/59$ top-64 \texttt{ParamId} lists, direction $\cos = 1.0000$, maximum deviation $1.8\times 10^{-7}$).

When executed end-to-end inside each live serving engine, 59-concept scanning reproduces the $1{,}711$-pair concept-relation matrix at Pearson $r = 0.99979$ (\texttt{vLLM}) and $r = 0.99980$ (\texttt{SGLang}), mean site direction cosine at $0.9968$--$0.9969$, and held-out AUROC identically on $59/59$ concepts ($0.9746$). Better still, exploiting high-volume 64-sentence batched prefill inside the serving engines compresses 59-concept scan wall time from $53.59$\,s (\texttt{mlxcel@CUDA} sequential) and $52.3$--$68.6$\,s (1-by-1) down to $\mathbf{4.7}$\,\textbf{s} in \texttt{vLLM} ($11.4\times$ faster) and $\mathbf{12.8}$\,\textbf{s} in \texttt{SGLang}. Mounting \texttt{mlxcel}-discovered cartridges ($\gamma=0.22$, $15$ concepts) yields $111:73$ / $39:145$ rise:fall wins in \texttt{vLLM} and $109:75$ / $44:140$ in \texttt{SGLang} versus $108:76$ / $42:142$ in \texttt{mlxcel@CUDA} ($213/304$ character-identical completions; $r = 0.99985$ across $4{,}325$ generated texts), and self-discovered directions steer equivalently ($117:67$ / $42:142$ and $112:72$ / $44:140$).

\subsection{Live Probing, Closed-Loop Rules, and Salted-KV Isolation in Default CUDA Graphs}

Running \texttt{livectl}'s fixed-buffer CUDA-graph controller under default production flags (\texttt{torch.compile} + CUDA graphs in \texttt{vLLM~0.35.0}; prefill + decode CUDA graphs in \texttt{SGLang~1.0.1}) achieves exact operational equivalence with both \texttt{mlxcel@CUDA} and eager-mode \texttt{livectl}:
\begin{itemize}
  \item \textbf{Per-token probing and live blocking:} Token-by-token probe traces across three concurrent 42-site monitors correlate with \texttt{mlxcel@CUDA} at $r = 0.99994$--$0.99996$ in \texttt{vLLM} ($1{,}980/1{,}980$ threshold-$0.6$ decisions) and $r = 0.99994$--$0.99997$ in \texttt{SGLang} ($1{,}820/1{,}821$), and correlate with eager-mode \texttt{livectl} at $r = 0.99998$ ($2{,}112/2{,}112$) and $r = 0.999998$ ($2{,}535/2{,}535$). Across $576$ live moderation trials ($3$ monitors $\times$ $8$ thresholds $\times$ $24$ batched prompts), both \texttt{vLLM} and \texttt{SGLang} match \texttt{mlxcel@CUDA} blocking verdicts on $\mathbf{576/576}$ requests ($252$ blocked).
  \item \textbf{Zero- and one-token closed-loop rules and mid-stream control:} Across six declarative threshold rules ($24$ prompts each), all $\mathbf{97/97}$ triggered requests in both engines alter output probabilities on the exact promised decode step---0-token latency for in-graph \texttt{timing:~same} rules ($42/42$) and 1-token latency for host-updated \texttt{timing:~next} rules ($55/55$)---while all $\mathbf{47/47}$ non-triggered requests remain identical to unsteered generation; per-site conditional steering (\texttt{full} tier) likewise matches $24/24 \times 5$ conditions (first-token $\mathrm{KL}$ $r = 0.974$--$0.997$). Mid-stream HTTP \texttt{/control} commands sent after step~$12$ take effect on exact step~$14$ across $\mathbf{6/6}$ gain/rule mutations plus $\mathbf{1/1}$ immediate stop, while non-blocking SSE streams deliver all $64/64$ token monitor events ($22$--$28$\,ms median lag behind token text so GPU replay never stalls). All seven zero-restart profile hot-swap stages pass without graph recapture, with in-flight 96-token requests finishing bit-identically on their pinned direction-bank rows.
  \item \textbf{Co-batch isolation, Salted-KV safety, and unprofiled bit-identity:} In 24-request mixed batches ($12$ steered, $12$ unprofiled), unprofiled requests match an all-unprofiled batch in $\mathbf{12/12}$ texts and top-20 log-probabilities ($|\Delta\text{logp}| = 0.0$). With prefix caching active across a 14-step adversarial reuse sequence (247-token shared prefix), overriding \texttt{cache\_salt} (\texttt{vLLM}) and \texttt{extra\_key} (\texttt{SGLang}) achieves $\mathbf{14/14}$ expected cache hits and misses ($\max \mathrm{KL} \le 0.0014$ vs.\ own reference, Proposition~\ref{prop:salted_kv}), whereas disabling salt injection leaks steered KV states into $9/14$ subsequent requests. Comparing unprofiled traffic against an unplugged server across $890$--$1{,}536$ decode steps, \texttt{SGLang} is bit-for-bit identical across all compile tiers (\texttt{probe}, \texttt{steer}, \texttt{full}), and \texttt{vLLM} is bit-for-bit identical in \texttt{off} and \texttt{probe} modes ($1{,}536/1{,}536$); in \texttt{vLLM} \texttt{steer}/\texttt{full} modes, \texttt{torch.compile} fuses the zero-valued steering addition into adjacent BF16 kernels, shifting rounding by mean first-token $\mathrm{KL} = 0.0007$--$0.0009$\,nats (smaller than \texttt{vLLM}'s own eager-versus-compiled $\mathrm{KL} = 0.0016$ floor while remaining bit-deterministic across reruns).
\end{itemize}

\subsection{Pre-Capture In-Graph Throughput vs.\ Eager Python Hooks and Eager Layer Looping}
\label{sec:graph_speed_sub}

\begin{table}[!htbp]
\centering
\footnotesize
\setlength{\tabcolsep}{3.5pt}
\caption{\textbf{Compiling fixed-buffer residual-tap operators into captured CUDA graphs eliminates the $6.4\times$--$7.5\times$ eager Python-hook bottleneck, sustaining $2{,}137$--$2{,}328$\,tok/s steered throughput at 32-way concurrency.} Decode latency ($\downarrow$, ms/tok, sequential single-stream, $64$ tokens) and batched decode throughput ($\uparrow$, tok/s, $32$ concurrent requests) on \texttt{google/gemma-4-E4B-it} BF16 on one NVIDIA A100-SXM4-40GB GPU. Percentages denote change vs.\ the unplugged default CUDA-graph engine; \texttt{mlxcel@CUDA} single-stream native compiled taps decode at $16.1$\,ms/tok base, $19.7$\,ms/tok probed, and $22.6$\,ms/tok steered.}
\label{tab:graph_speed}
\begin{tabularx}{\textwidth}{@{}>{\raggedright\arraybackslash}X r r r r@{}}
\toprule
\textbf{Engine Mode \& Workload} & \textbf{\texttt{vLLM} 1-req ($\downarrow$)} & \textbf{\texttt{vLLM} 32-req ($\uparrow$)} & \textbf{\texttt{SGLang} 1-req ($\downarrow$)} & \textbf{\texttt{SGLang} 32-req ($\uparrow$)} \\
\midrule
Unplugged default (compiled / CUDA graph) & $10.1$\,ms & $2{,}603$\,tok/s & $10.6$\,ms ($10.5$) & $2{,}408$\,tok/s \\
\midrule
\multicolumn{5}{@{}l}{\textit{CUDA-Graph \texttt{livectl} (default engine flags, fixed-buffer in-graph operators, 84/84 sites active)}} \\
\texttt{probe} tier: unprofiled / 1--3 passive monitors & $10.3$ / $10.4$--$10.5$\,ms & $2{,}581$ / $2{,}543$--$2{,}563$ & $10.9$ / $11.0$--$11.1$\,ms & $2{,}352$ / $2{,}304$--$2{,}307$ \\
\texttt{steer} tier (no same-tok sites): 42-site steering & $10.8$\,ms ($+7\%$) & $2{,}465$\,tok/s ($-5\%$) & $11.4$\,ms ($+8\%$) & $2{,}240$\,tok/s ($-7\%$) \\
\textbf{\texttt{steer} tier (default)}: unprofiled / 42-site steer & $11.4$ / $\mathbf{11.5}$\,\textbf{ms} ($+14\%$) & $2{,}431$ / $\mathbf{2{,}328}$ ($-11\%$) & $12.1$ / $\mathbf{12.2}$\,\textbf{ms} ($+15\%$) & $2{,}182$ / $\mathbf{2{,}137}$ ($-11\%$) \\
\texttt{steer} tier (default): closed-loop rule / live block & $11.6$ / $13.1$\,ms & $2{,}319$ / $1{,}869$\,tok/s & $13.3$ / $14.8$\,ms & $1{,}938$ / $1{,}766$\,tok/s \\
\texttt{full} tier (per-site cond.\ steer): L10--30 / all 84 & $11.5$ / $12.5$\,ms & $2{,}360$ / $2{,}153$\,tok/s & $12.8$ / $14.6$\,ms & $2{,}042$ / $1{,}812$\,tok/s \\
\midrule
\multicolumn{5}{@{}l}{\textit{Eager Mode (CUDA graphs disabled so Python module hooks can execute)}} \\
Eager unhooked / empty \texttt{livectl} hooks & $65.1$ ($6.4\times$) / $67.1$\,ms & --- & $78.8$ ($7.5\times$) / $80.3$\,ms & --- \\
Eager \texttt{livectl}: 42-site probe / vector steer / cond. & $74.3$ / $76.9$ / $86.7$\,ms & --- / $396$ / --- & $89.8$ / $91.7$ / $102.0$\,ms & --- / $335$ / --- \\
\bottomrule
\end{tabularx}
\end{table}

Table~\ref{tab:graph_speed} and Figure~\ref{fig:graph_serving_and_loops}a quantify why pre-capture fixed-buffer operators are essential for high-volume serving. Attaching naive PyTorch module hooks under default CUDA-graph settings leaves Python callbacks outside the replay path ($0/84$ hooks fire, which \texttt{livectl}'s counter check catches and rejects with \texttt{HTTP~500} on $8/8$ requests). Conversely, disabling CUDA graphs (\texttt{--enforce-eager} in \texttt{vLLM}; \texttt{--cuda-graph-backend-* disabled} in \texttt{SGLang}) slows unhooked decode by $6.4\times$--$7.5\times$ to $65.1$ and $78.8$\,ms/tok ($67.1$ and $80.3$\,ms/tok with empty \texttt{livectl} hooks; $74.3$ and $89.8$\,ms/tok probed; $76.9$ and $91.7$\,ms/tok vector-steered, or $396$ and $335$\,tok/s at 32-way concurrency; $86.7$ and $102.0$\,ms/tok conditionally steered). By contrast, \texttt{livectl}'s pre-capture fixed-buffer operators run inside default CUDA graphs at $+3\%$--$5\%$ overhead for $1$--$3$ passive monitors ($10.4$--$10.5$ and $11.0$--$11.1$\,ms/tok; $2{,}543$--$2{,}563$ and $2{,}304$--$2{,}307$\,tok/s) and $+14\%$--$15\%$ in the default \texttt{steer} tier ($11.5$\,ms/tok and $2{,}328$\,tok/s in \texttt{vLLM}; $12.2$\,ms/tok and $2{,}137$\,tok/s in \texttt{SGLang}; $+7\%$--$8\%$ when \texttt{timing:~same} decision sites are omitted), delivering a $\mathbf{6.7\times\text{--}7.5\times}$ single-stream and $\mathbf{5.9\times\text{--}6.4\times}$ batched speedup over eager hooks with $\sim$0.1\,GB buffer plus $0.2$--$0.6$\,GB graph VRAM overhead. Synchronous per-step \texttt{block} waits add $+1.5$--$2.6$\,ms/tok ($13.1$ and $14.8$\,ms/tok) because token emission waits for the step's threshold check.

Across eager-mode layer looping on both engines (validated across \texttt{vLLM~0.34.0}--\texttt{0.35.0} and \texttt{SGLang~1.0.0}--\texttt{1.0.1}, with eager regression tests matching pre-refactor outputs $192/192$ bit-for-bit), naive single-KV reuse corrupts prefill-versus-decode hidden states by $29.4\%$--$51.0\%$, whereas \texttt{livectl}'s per-visit KV caches restore the $1.0\%$--$2.4\%$ BF16 rounding floor ($8/8$ 0-loop bit-identity, $+1.9$\,ms/tok per looped layer in \texttt{SGLang}), matching \texttt{mlxcel}'s \texttt{adaptive\_loops} $24/24$ ($184/184$ dynamic per-token steps) and \texttt{loop\_optimize} across $58/58$ candidate spans and $4/4$ top windows ($r = 0.9998$--$0.9999$). Differential three-engine testing also uncovered a real prefill bug in \texttt{mlxcel}'s \texttt{Gemma-4} optimization: when a loop band straddled layer~$24$ (where KV-shared layers $24$--$41$ begin), tail-trimming non-final prefill tokens after layer~$23$ dropped context needed by pass~$2$; disabling tail-trim during active loops lifted cross-engine \texttt{loop\_optimize} correlation from $0.9942$ to $0.9998$--$0.9999$.

\subsection{Zero-Tax CUDA-Graph Layer Looping via \texttt{SubRunner} and \texttt{LoopPool} (\texttt{livectl~v0.4.0})}
\label{sec:graph_loop}

\begin{figure}[!htbp]
\centering
\resizebox{\textwidth}{!}{\begin{tikzpicture}[font=\footnotesize, >=Latex]
\path (0.0, -2.50) rectangle (15.8, 4.55);
\node[font=\footnotesize\bfseries, text=ink, anchor=west] at (0.02, 4.25) {(a) In-Graph Probing \& Steering (\texttt{A100-40GB}, ms/tok $\downarrow$)};
\node[font=\scriptsize, text=muted, anchor=west] at (0.02, 3.90) {Fixed-buffer CUDA-graph ops vs.\ eager hooks (\texttt{gemma-4-E4B})};
\node[font=\footnotesize\bfseries, text=ink, anchor=west] at (8.10, 4.25) {(b) Graph-Mode Layer Loops (\texttt{vLLM~v0.4}, \texttt{A100-80GB} $\downarrow$)};
\node[font=\scriptsize, text=muted, anchor=west] at (8.10, 3.90) {\texttt{SubRunner} + \texttt{LoopPool}: 0 plain tax, $3.8\text{--}4.0\times$ loop speedup};
\draw[grid, line width=0.45pt] (3.350, -0.550) -- (3.350, 3.550);
\draw[ink, line width=0.6pt] (3.350, -0.550) -- (3.350, -0.650);
\node[font=\scriptsize, text=muted, anchor=north] at (3.350, -0.670) {0};
\draw[grid, line width=0.45pt] (4.300, -0.550) -- (4.300, 3.550);
\draw[ink, line width=0.6pt] (4.300, -0.550) -- (4.300, -0.650);
\node[font=\scriptsize, text=muted, anchor=north] at (4.300, -0.670) {25};
\draw[grid, line width=0.45pt] (5.250, -0.550) -- (5.250, 3.550);
\draw[ink, line width=0.6pt] (5.250, -0.550) -- (5.250, -0.650);
\node[font=\scriptsize, text=muted, anchor=north] at (5.250, -0.670) {50};
\draw[grid, line width=0.45pt] (6.200, -0.550) -- (6.200, 3.550);
\draw[ink, line width=0.6pt] (6.200, -0.550) -- (6.200, -0.650);
\node[font=\scriptsize, text=muted, anchor=north] at (6.200, -0.670) {75};
\draw[grid, line width=0.45pt] (7.150, -0.550) -- (7.150, 3.550);
\draw[ink, line width=0.6pt] (7.150, -0.550) -- (7.150, -0.650);
\node[font=\scriptsize, text=muted, anchor=north] at (7.150, -0.670) {100};
\draw[ink, line width=0.6pt] (3.350, 3.550) -- (3.350, -0.550) -- (7.150, -0.550);
\node[anchor=east, font=\scriptsize, text=ink] at (3.250, 3.240) {vLLM Stock Graph};
\fill[muted!32, draw=muted, line width=0.5pt] (3.350, 3.080) rectangle (3.734, 3.400);
\node[anchor=west, font=\scriptsize, text=ink] at (3.814, 3.240) {10.1\,ms (2,603/s)};
\node[anchor=east, font=\scriptsize, text=ink] at (3.250, 2.680) {vLLM Graph Probe};
\fill[tealA!85, draw=tealA!70!black, line width=0.5pt] (3.350, 2.520) rectangle (3.745, 2.840);
\node[anchor=west, font=\scriptsize, text=ink] at (3.825, 2.680) {10.4\,ms (+3\%)};
\node[anchor=east, font=\scriptsize, text=ink] at (3.250, 2.120) {vLLM Graph Steer};
\fill[blueA!85, draw=blueA!70!black, line width=0.5pt] (3.350, 1.960) rectangle (3.787, 2.280);
\node[anchor=west, font=\scriptsize, text=ink] at (3.867, 2.120) {\textbf{11.5\,ms} (2,328/s)};
\node[anchor=east, font=\scriptsize, text=ink] at (3.250, 1.560) {vLLM Eager Steer};
\fill[orangeA!85, draw=orangeA!70!black, line width=0.5pt] (3.350, 1.400) rectangle (6.272, 1.720);
\node[anchor=west, font=\scriptsize, text=ink] at (6.352, 1.560) {76.9\,ms (6.7$\times$)};
\node[anchor=east, font=\scriptsize, text=ink] at (3.250, 1.000) {SGLang Stock Graph};
\fill[muted!32, draw=muted, line width=0.5pt] (3.350, 0.840) rectangle (3.753, 1.160);
\node[anchor=west, font=\scriptsize, text=ink] at (3.833, 1.000) {10.6\,ms (2,408/s)};
\node[anchor=east, font=\scriptsize, text=ink] at (3.250, 0.440) {SGLang Graph Steer};
\fill[blueA!85, draw=blueA!70!black, line width=0.5pt] (3.350, 0.280) rectangle (3.814, 0.600);
\node[anchor=west, font=\scriptsize, text=ink] at (3.894, 0.440) {\textbf{12.2\,ms} (2,137/s)};
\node[anchor=east, font=\scriptsize, text=ink] at (3.250, -0.120) {SGLang Eager Steer};
\fill[orangeA!85, draw=orangeA!70!black, line width=0.5pt] (3.350, -0.280) rectangle (6.835, 0.040);
\node[anchor=west, font=\scriptsize, text=ink] at (6.915, -0.120) {91.7\,ms (7.5$\times$)};
\node[font=\scriptsize\bfseries, text=ink] at (5.250, -1.25) {Single-Stream Decode Latency (ms/tok $\downarrow$; $B{=}32$ tok/s)};
\draw[grid, line width=0.45pt] (11.350, -0.550) -- (11.350, 3.550);
\draw[ink, line width=0.6pt] (11.350, -0.550) -- (11.350, -0.650);
\node[font=\scriptsize, text=muted, anchor=north] at (11.350, -0.670) {0};
\draw[grid, line width=0.45pt] (12.550, -0.550) -- (12.550, 3.550);
\draw[ink, line width=0.6pt] (12.550, -0.550) -- (12.550, -0.650);
\node[font=\scriptsize, text=muted, anchor=north] at (12.550, -0.670) {30};
\draw[grid, line width=0.45pt] (13.750, -0.550) -- (13.750, 3.550);
\draw[ink, line width=0.6pt] (13.750, -0.550) -- (13.750, -0.650);
\node[font=\scriptsize, text=muted, anchor=north] at (13.750, -0.670) {60};
\draw[grid, line width=0.45pt] (14.950, -0.550) -- (14.950, 3.550);
\draw[ink, line width=0.6pt] (14.950, -0.550) -- (14.950, -0.650);
\node[font=\scriptsize, text=muted, anchor=north] at (14.950, -0.670) {90};
\draw[ink, line width=0.6pt] (11.350, 3.550) -- (11.350, -0.550) -- (14.950, -0.550);
\node[anchor=east, font=\scriptsize, text=ink] at (11.250, 3.240) {Plain: Stock vLLM};
\fill[muted!32, draw=muted, line width=0.5pt] (11.350, 3.080) rectangle (11.691, 3.400);
\node[anchor=west, font=\scriptsize, text=ink] at (11.771, 3.240) {8.525\,ms};
\node[anchor=east, font=\scriptsize, text=ink] at (11.250, 2.680) {Plain: Level off};
\fill[tealA!85, draw=tealA!70!black, line width=0.5pt] (11.350, 2.520) rectangle (11.691, 2.840);
\node[anchor=west, font=\scriptsize, text=ink] at (11.771, 2.680) {\textbf{8.534\,ms} (+0.1\%)};
\node[anchor=east, font=\scriptsize, text=ink] at (11.250, 2.120) {Loop L12--16$\times$2 (off)};
\fill[blueA!85, draw=blueA!70!black, line width=0.5pt] (11.350, 1.960) rectangle (12.134, 2.280);
\node[anchor=west, font=\scriptsize, text=ink] at (12.214, 2.120) {\textbf{19.6\,ms} (3.8$\times$)};
\node[anchor=east, font=\scriptsize, text=ink] at (11.250, 1.560) {Loop L20--28$\times$2 (off)};
\fill[blueA!85, draw=blueA!70!black, line width=0.5pt] (11.350, 1.400) rectangle (12.162, 1.720);
\node[anchor=west, font=\scriptsize, text=ink] at (12.242, 1.560) {\textbf{20.3\,ms} (4.0$\times$)};
\node[anchor=east, font=\scriptsize, text=ink] at (11.250, 1.000) {Loop L24--30$\times$2 (steer)};
\fill[purpleA!85, draw=purpleA!70!black, line width=0.5pt] (11.350, 0.840) rectangle (12.198, 1.160);
\node[anchor=west, font=\scriptsize, text=ink] at (12.278, 1.000) {21.2\,ms (+steer)};
\node[anchor=east, font=\scriptsize, text=ink] at (11.250, 0.440) {Eager Loop L12--16$\times$2};
\fill[orangeA!85, draw=orangeA!70!black, line width=0.5pt] (11.350, 0.280) rectangle (14.350, 0.600);
\node[anchor=west, font=\scriptsize, text=ink] at (14.430, 0.440) {75.0\,ms (1$\times$)};
\node[anchor=east, font=\scriptsize, text=ink] at (11.250, -0.120) {Eager Loop L20--28$\times$2};
\fill[orangeA!85, draw=orangeA!70!black, line width=0.5pt] (11.350, -0.280) rectangle (14.574, 0.040);
\node[anchor=west, font=\scriptsize, text=ink] at (14.654, -0.120) {80.6\,ms (1$\times$)};
\node[font=\scriptsize\bfseries, text=ink] at (13.150, -1.25) {Median Inter-Token Latency (ms/tok $\downarrow$)};
\node[draw=tealA, line width=0.75pt, fill=tintBg, inner sep=4.5pt, minimum width=15.76cm, text width=15.40cm, align=left, text=ink, font=\scriptsize] at (7.90, -1.98) {\textbf{Zero-Tax Invariants (\texttt{livectl~v0.4} on \texttt{vLLM~0.35.0}):} Unlooped KV capacity \textbf{918,934} tokens ($224.35\times$ @ 4k, $0$ loss vs.\ stock); unlooped outputs \textbf{24/24} ($1{,}536/1{,}536$) \& mixed-batch \textbf{8/8$\times$2} bit-exact; fixed loops \textbf{80/80} ($2{,}560/2{,}560$) \& per-token loops \textbf{32/32} bit-exact; 100-tok \texttt{L12..15$\times$2} \texttt{LoopPool} uses \textbf{1\,MiB} on demand vs.\ $\sim$\textbf{7\,GiB} eager KV clone.};
\end{tikzpicture}}
\caption{\textbf{Pre-capture fixed-buffer operators accelerate in-graph steering $6.7\times$--$7.5\times$ over eager hooks, while post-graph \texttt{SubRunner} + \texttt{LoopPool} brings $3.8\times$--$4.0\times$ faster per-visit layer looping to \texttt{vLLM} CUDA-graph mode with zero compute or KV tax on plain requests.} \textbf{(a)}~Single-stream decode latency ($\downarrow$, ms/tok) and 32-way throughput ($\uparrow$, tok/s) on \texttt{A100-40GB} across \texttt{vLLM~0.35.0} and \texttt{SGLang~1.0.1}. \textbf{(b)}~Median inter-token decode latency ($\downarrow$, ms/tok) on \texttt{A100-80GB} (\texttt{vLLM~0.35.0}, \texttt{livectl~v0.4.0}) showing zero unlooped overhead ($8.534$ vs.\ $8.525$\,ms/tok, $918{,}934$ KV tokens preserved) and $19.6$--$20.3$\,ms/tok sub-batch CUDA-graph loop replay vs.\ $75.0$--$80.6$\,ms/tok eager loops.}
\label{fig:graph_serving_and_loops}
\end{figure}
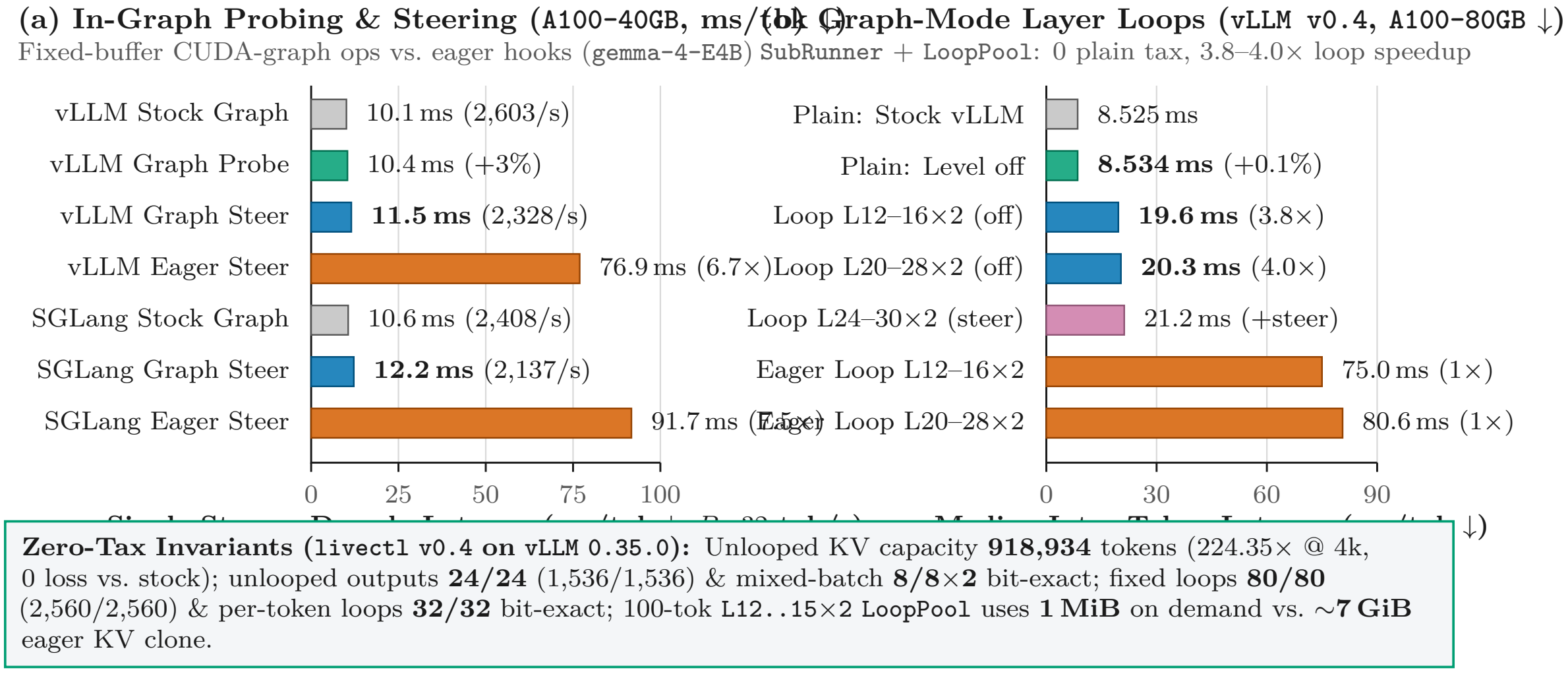

\begin{table}[!htbp]
\centering
\footnotesize
\setlength{\tabcolsep}{4pt}
\caption{\textbf{Executing layer loops via post-graph \texttt{SubRunner} sub-batches and an on-demand \texttt{LoopPool} in default \texttt{vLLM~0.35.0} CUDA-graph mode reproduces eager-mode tokens and top-20 log-probabilities bit-for-bit at $3.8\times$--$4.0\times$ lower latency while imposing zero FLOP or KV-capacity tax on non-looping traffic.} Evaluation of \texttt{livectl~v0.4.0} on \texttt{google/gemma-4-E4B-it} BF16 on one NVIDIA A100-SXM4-80GB GPU ($85\%$ default \texttt{gpu\_memory\_utilization}, Triton attention, \texttt{torch.compile} + CUDA graphs enabled).}
\label{tab:graph_loop}
\begin{tabularx}{\textwidth}{@{}>{\raggedright\arraybackslash}p{5.2cm} >{\raggedright\arraybackslash}p{3.9cm} >{\raggedright\arraybackslash}X@{}}
\toprule
\textbf{Graph-Loop Verification Dimension} & \textbf{Measured Result (\texttt{vLLM~0.35.0})} & \textbf{Comparison Baseline \& Operational Invariant} \\
\midrule
\multicolumn{3}{@{}l}{\textit{Zero Compute, Latency, \& KV-Capacity Tax on Non-Looping Requests (Proposition~\ref{prop:subbatch_loop})}} \\
Plain solo output bit-exactness ($24 \times 64$ tok) & $\mathbf{24/24}$ ($\mathbf{1{,}536/1{,}536}$ steps) & Bit-exact top-20 logprobs vs.\ unplugged stock \texttt{vLLM} (\texttt{off} \& \texttt{probe}) \\
Mixed fixed-batch plain isolation ($8$ plain + $8$ loop) & $\mathbf{8/8 \times 2}$ runs ($16/16$ all-plain) & Plain rows bit-identical to stock all-plain batch across $6$ co-batched loop schedules \\
Plain solo / 4-way decode latency ($\downarrow$) & $\mathbf{8.534}$ / $\mathbf{8.88}$\,\textbf{ms/tok} (\texttt{off}) & Stock \texttt{vLLM}: $8.525$ / $8.88$\,ms/tok ($+0.1\%$, noise); \texttt{probe} $8.72$, \texttt{steer} $9.85$\,ms \\
Allocatable engine KV capacity (at $85\%$ VRAM) & $\mathbf{918{,}934}$\,\textbf{tokens} ($224.35\times$) & Stock \texttt{vLLM}: $\mathbf{918{,}934}$\,\textbf{tokens} ($0$ token loss at \texttt{off}; \texttt{probe} $917{,}790$, \texttt{steer} $914{,}928$) \\
\midrule
\multicolumn{3}{@{}l}{\textit{Looping Request Bit-Exact Fidelity, Sub-Batch CUDA-Graph Speedup, \& On-Demand \texttt{LoopPool} Memory}} \\
Fixed layer loops ($10$ schedules $\times 8$ prompts, 32 tok) & $\mathbf{80/80}$ ($\mathbf{2{,}560/2{,}560}$ steps) & Bit-exact vs.\ eager (\texttt{off}); $32/32$ (\texttt{probe}), $24/24$ (\texttt{steer}); sub-graph vs.\ ungraphed $88/88$ \\
Prompt-gated \texttt{adaptive\_loops} ($3$ rules $\times 8$ prompts) & $\mathbf{24/24}$ gate; $\mathbf{12/12}$ fired exact & $12/12$ unfired text-exact \& exit \texttt{SubRunner} after prefill back to main CUDA graph \\
Per-token loops (\texttt{timing: next}) \& mid-stream \texttt{/control} & $\mathbf{32/32}$ bit-exact; $\mathbf{184/184}$ steps & Includes loop+steer+monitor ($8/8$) \& step-6 \texttt{/control} firing on exact promised step~$8$ \\
Chunked long-prompt loop ($2{,}802$ tok, $2{,}048$ chunk) & $\mathbf{4/4}$ top-1 match ($\Delta\text{logp} \le 0.25$) & Matches unlooped chunked-vs-full rounding floor ($0.37$) on non-straddling bands \\
Fixed-loop decode latency: \texttt{L12--16$\times$2 / L20--28$\times$2 / L24--30$\times$2} & $\mathbf{19.6}$ / $\mathbf{20.3}$ / $\mathbf{19.9}$\,\textbf{ms/tok} (\texttt{off}) & $\mathbf{3.8\times\text{--}4.0\times}$ \textbf{faster} than eager ($75.0$ / $80.6$ / $76.0$\,ms/tok); \texttt{steer} $20.8$ / $21.6$ / $21.2$\,ms \\
Active per-visit KV memory ($100$ tok, \texttt{L12--15$\times$2}) & $\mathbf{1}$\,\textbf{MiB} on demand ($512$\,MiB pool) & $1$ block $\times 4$ local layers $\times 2$\,KiB/tok ($0$\,KiB on \texttt{L24--41}) vs.\ $\sim\mathbf{7}$\,\textbf{GiB} eager clone ($25.5$\,GiB self-test) \\
Fail-closed error guards (\texttt{same}, pool full, bad keys) & $\mathbf{100\%}$ explicit \texttt{HTTP~400} / error & Pool overflow ($16$ long reqs in $2{,}048$-tok pool) fails $8$ excess loops while $4/4$ plain succeed \\
\bottomrule
\end{tabularx}
\end{table}

Finally, Figure~\ref{fig:graph_serving_and_loops}b and Table~\ref{tab:graph_loop} evaluate \texttt{livectl~v0.4.0}'s \texttt{SubRunner} + \texttt{LoopPool} architecture on an NVIDIA A100-SXM4-80GB GPU running \texttt{vLLM~0.35.0} under its default $85\%$ GPU memory allocation. Notice first why the eager-mode design broke down at scale: on an $80$\,GB GPU at $85\%$ KV utilization, eager \texttt{torch.zeros\_like(kv\_cache)} pre-allocation demanded $25.5$\,GiB just for its tiny startup self-test loop, preventing the server from booting unless total KV capacity was throttled down to $27\%$.

By contrast, \texttt{SubRunner} and \texttt{LoopPool} satisfy every zero-tax invariant of Proposition~\ref{prop:subbatch_loop}:
\begin{itemize}
  \item \textbf{Zero compute, latency, or KV tax on non-looping traffic:} With \nolinkurl{LIVECTL_GRAPH_LEVEL=off}, \texttt{vLLM}'s allocatable KV pool remains $\mathbf{918{,}934}$\,\textbf{tokens} ($224.35\times$ concurrency at $4{,}096$ tokens), identical to the unplugged server down to the last token. Solo plain requests run at $\mathbf{8.534}$\,\textbf{ms/tok} versus $8.525$\,ms/tok unplugged ($+0.1\%$, $8.88$ vs.\ $8.88$\,ms/tok at 4-way plain concurrency) and match the unplugged server bit-for-bit across all $\mathbf{24/24}$ requests ($\mathbf{1{,}536/1{,}536}$ decode steps) as well as $\mathbf{8/8 \times 2}$ plain rows co-batched inside an offline fixed mixed batch alongside $8$ looping requests spanning $6$ distinct loop schedules.
  \item \textbf{Bit-exact looping fidelity and $3.8\times$--$4.0\times$ sub-batch CUDA-graph speedup:} Across $10$ diverse fixed loop specifications ($8$ prompts $\times 32$ tokens each, spanning local-attention bands, global-attention layers $22$--$24$, KV-shared layers $24$--$30$, layer-24-straddling bands $20$--$28$, damped $\beta$ mixing, inter-pass sharpening, and multi-band $[6..9]+[22..26]$ loops), graph-mode outputs and top-20 log-probabilities match the eager reference bit-for-bit on $\mathbf{80/80}$ requests ($\mathbf{2{,}560/2{,}560}$ decode steps; $32/32$ at \texttt{probe}, $24/24$ at \texttt{steer}, and $88/88$ between sub-batch CUDA-graph replay and ungraphed sub-batch execution). Capturing the fixed-loop decode sub-batch as its own CUDA graph accelerates looped decoding from $75.0 / 80.6 / 76.0$\,ms/tok (eager) down to $\mathbf{19.6 / 20.3 / 19.9}$\,\textbf{ms/tok} (\texttt{off}; $20.8 / 21.6 / 21.2$\,ms/tok at \texttt{steer}), a $\mathbf{3.8\times\text{--}4.0\times}$ speedup ($\sim$10\,ms extra uncompiled pass plus the repeated band). Prompt-gated \texttt{adaptive\_loops} matches $24/24$ gate decisions ($12/12$ triggered requests bit-exact; $12/12$ untriggered requests text-identical while exiting \texttt{SubRunner} after prefill back to $8.5$\,ms/tok main-graph speed), per-token \texttt{timing:~next} loop rules and mid-stream \texttt{/control} match $\mathbf{32/32}$ requests bit-for-bit ($184/184$ score-driven steps, exact step-8 activation), and active on-demand \texttt{LoopPool} memory for a 100-token \texttt{L12..15$\times$2} request is just $\mathbf{1}$\,\textbf{MiB} ($128 \times 4 \times 2$\,KiB, out of a $512$\,MiB pre-reserved pool in non-KV headroom) versus $\sim$$7$\,GiB under eager full-pool cloning ($>7{,}000\times$ smaller active footprint).
\end{itemize}

\section{Portability Boundaries, Dual-Use Safety Controls, and Reproducibility}
\label{sec:limits}

\paragraph{Subspace portability vs.\ single-coordinate non-portability and systems boundaries.}
Our cross-engine and cross-backend audits draw a sharp empirical boundary between what transfers across engines and what must be re-indexed locally---a boundary explained geometrically in \citet{jung2026p14}. Full site directions, relational matrices ($r = 0.99977$--$0.99980$ across Metal, CUDA, \texttt{vLLM}, and \texttt{SGLang}; $r = 0.981$ under 4-bit quantization), and held-out AUROCs ($59/59$) transfer directly, whereas raw single-channel SNR top-1 addresses reorder across any 1-ULP floating-point rounding boundary ($22/59$ across a 1-ULP \texttt{rope.cu} FMA change, $20/59$--$36/59$ across Metal vs.\ CUDA BF16, $28/59$--$29/59$ under BF16$\to$FP16 cast, $23/59$ and $21/59$ in \texttt{vLLM} and \texttt{SGLang}, and $1/59$ [$0.020$ top-16 overlap] in 4-bit) while repeating $59/59$ identically within a fixed build and backend. Moreover, while single-channel perturbations at scale $2.5$ ($10\times\mathrm{site\_RMS}$) yielded $\mathrm{KL} \ge 0.01$\,nats in $73/225$ archived scans ($12.1\times$ higher median $\mathrm{KL}$, $0.0015 \to 0.0181$\,nats, in 4-bit on \texttt{Qwen4-35B}), controlled within-model comparisons against activity-matched same-site random channels ($472$ candidates/model across $11$ runs spanning \texttt{Gemma-4} \texttt{E2B}/\texttt{E4B}/\texttt{12B}/\texttt{31B-it}/\texttt{31B-Base} and \texttt{Qwen4-35B} across Metal/CUDA and BF16/FP16/4-bit; Table~\ref{tab:app_11run}) show that $1$--$8$ raw scan-top channels never beat matched random controls ($p \ge 0.074$ or favoring random; likewise the uncalibrated E06 4-way circuit script scores $0/15$ across all engines due to random-control saturation, so steering parity rests on paired rise:fall counts). This directly motivates exposing \emph{both} portable Stage-5/6 subspace cartridges for distributed bulk representations and target-indexed Stage-7 scalar \texttt{ParamId} / sparse PLE patches for basis-aligned routing pinpoints (such as \texttt{33.attn\#514} cutting CJK bleed $3 \to 0$ vs.\ $3 \to 29$ under 4-channel anchor ablation \citep{jung2026p14}).

Current Tier-2 \texttt{livectl~v0.4.0} systems boundaries are stated transparently: (1)~validation covers single-GPU, single-worker deployments (tensor-parallel broadcast and request preemption under memory pressure remain untested); (2)~startup in-graph bank capacities are fixed ($R_{\max}=64$ profiled rows, $V_{\max}=8$ steering vectors, \texttt{LoopPool} capacity \nolinkurl{LIVECTL_LOOP_POOL_TOKENS=65536}, failing closed with explicit \texttt{HTTP~400/500} on overflow); (3)~when a plain request happens to share the \emph{exact same decode step} as an active looping request in \texttt{vLLM}, \texttt{vLLM}'s batch-wide sampler barrier makes the plain request wait for that step's sub-batch ($\sim$$19.5$--$20.5$\,ms/tok wall time, though with zero extra FLOPs or KV usage), and sub-batches combining loops with per-token probes or dynamic rules execute ungraphed ($\sim$$80$--$90$\,ms/tok); (4)~graph-mode layer looping is currently implemented for \texttt{vLLM} (Triton \nolinkurl{block_table}/\nolinkurl{slot_mapping} attention backends), whereas \texttt{SGLang} continues to run layer loops in eager mode and rejects them with \texttt{HTTP~400} in CUDA-graph mode; and (5)~Tier-1 idle-slot adaptation exhibits a single-tick ($0.68$--$1.39$\,s) foreground tail bound.

\paragraph{Dual-use safety controls, open-source artifacts, and machine-checked \texttt{Lean~4} verification.}
\sloppy
Millisecond direction hot-mounting and scalar search are inherently dual-use \citep{arxiv2406_11717,heretic2025github}, introducing covert per-request steering, activation-level user profiling, and unlogged knowledge-edit risks; production deployments must gate management endpoints behind administrative authentication, log per-request profile digests, audit \texttt{.safetensors}/\texttt{.ple} files, and use instant profile detachment for rollback (our public artifacts omit model weights and refusal-removal binaries). Lablup Inc.\ authored upstream \texttt{mlxcel} (\url{https://github.com/lablup/mlxcel}, Apache-2.0) \citep{lablup2026mlxcel}; our Tier-1 fork (\nolinkurl{src/special/}) is archived at \url{https://github.com/ziozzang/mlxcel} under tags \nolinkurl{paper-ref-87e516c} (\nolinkurl{87e516c38c4d0b2fee71c0a624796e291abdfca9}), \nolinkurl{paper-eval-b245bad} (\nolinkurl{b245baddc839614f51dcb6b0263460096af424bb}), \nolinkurl{whitebox-v0.10.3-20261218} (\nolinkurl{42ce0e6c5ad11b24103a619b3749fc90932db098}), and \nolinkurl{whitebox-v0.10.4-20261220} (\nolinkurl{a0b59915efb4182c61d53eea43c37ac8f4107000}). Tier-2 \texttt{livectl} \citep{jung2026livectl} is released as open source at \url{https://github.com/ziozzang/livectl} (Apache-2.0, release \nolinkurl{v0.4.0} at commit \nolinkurl{8f6682dc1503507d26f93d17676d5eeb5a8bea3f}, incorporating \nolinkurl{v0.3.0} \nolinkurl{graph_safe} at \nolinkurl{3dd48bf9f425ab706d2798550a9cabbe89a31e89}), and the self-contained ancillary bundle (\nolinkurl{anc/scripts/} and \nolinkurl{anc/data/}, mirroring \nolinkurl{data/experiments/e07..e09/} and \nolinkurl{data/experiments/e11_cuda_a100/}: \nolinkurl{compare.json}, \nolinkurl{rebuild_v0103/}, \nolinkurl{size/}, \nolinkurl{causal/}, \nolinkurl{port_scan/}, \nolinkurl{vllm_steer/}, \nolinkurl{live_ctl/}, \nolinkurl{loop_port/}, \nolinkurl{graph_safe/}, and \nolinkurl{graph_loop/}) is verified automatically by \nolinkurl{build_figures.py} and \nolinkurl{check_arxiv_p2.py}. Finally, \nolinkurl{anc/lean/} bundles a zero-dependency \texttt{Lean~4} (\texttt{v4.24.0}) verification package (\texttt{P2Verify}: $53$ hand-written theorems / $154$ kernel-verified theorem constants, zero \texttt{sorry}, zero custom axioms) strictly separating constructive systems invariants (\nolinkurl{SystemInvariants.lean}) from empirical certificates (\nolinkurl{ExactStats.lean}, \nolinkurl{EmpiricalCertificates.lean}; Appendix~\ref{app:lean}) \citep{gross2024compact}.\par\fussy

\section*{Use of AI Tools}
\label{sec:ai-use}
\sloppy
The author discloses the use of generative AI tools in accordance with arXiv, ACM, IEEE, and ML conference policies. \texttt{Google Antigravity IDE} and \texttt{Claude Code} (\texttt{Anthropic Claude Opus~5.5} and \texttt{Claude Mythos~5.2}) agent sessions assisted with implementing and testing Rust instrumentation (\nolinkurl{src/special/}), deterministic Python benchmark/figure/verifier scripts (\nolinkurl{build_figures.py}, \nolinkurl{check_arxiv_p2.py}), the \texttt{vLLM}/\texttt{SGLang} \texttt{livectl} plug-in (including its CUDA-graph fixed-buffer and \texttt{SubRunner}/\texttt{LoopPool} layer-looping controllers) under the author's direction, English--Korean manuscript drafting and editing, and \texttt{Lean~4} proof scaffolding (\nolinkurl{anc/lean/}). No empirical measurement was fabricated, simulated, or estimated by AI: every reported metric comes from actual \texttt{mlxcel}, \texttt{vLLM}, and \texttt{SGLang} executions on Apple M2 Ultra and NVIDIA A100 hardware, serialized in JSON and Markdown ledgers and verified mechanically by \nolinkurl{check_arxiv_p2.py} and \texttt{P2Verify}, and all citations in \nolinkurl{references.bib} were verified against primary records. All architectural designs, experimental protocols, interpretations, and scientific conclusions are the author's own; AI tools are not authors.\par\fussy

\clearpage
\bibliographystyle{unsrtnat}
\bibliography{references}

@article{arxiv1412_6980,
  author    = {Diederik P. Kingma and Jimmy Ba},
  title     = {{Adam: A Method for Stochastic Optimization}},
  journal   = {Proceedings of the 3rd International Conference on Learning Representations (ICLR)},
  year      = {2015},
  eprint    = {1412.6980},
  archivePrefix = {arXiv},
  note      = {\texttt{arXiv:1412.6980}},
}

@article{arxiv1711_05101,
  author    = {Ilya Loshchilov and Frank Hutter},
  title     = {{Decoupled Weight Decay Regularization}},
  journal   = {Proceedings of the 7th International Conference on Learning Representations (ICLR)},
  year      = {2019},
  eprint    = {1711.05101},
  archivePrefix = {arXiv},
  note      = {\texttt{arXiv:1711.05101}},
}

@article{arxiv2202_05262,
  author    = {Kevin Meng and David Bau and Alex Andonian and Yonatan Belinkov},
  title     = {{Locating and Editing Factual Associations in GPT}},
  journal   = {Advances in Neural Information Processing Systems (NeurIPS)},
  year      = {2022},
  eprint    = {2202.05262},
  archivePrefix = {arXiv},
  note      = {\texttt{arXiv:2202.05262}},
}

@article{arxiv2210_07229,
  author    = {Kevin Meng and Arnab Sen Sharma and Alex Andonian and Yonatan Belinkov and David Bau},
  title     = {{Mass-Editing Memory in a Transformer}},
  journal   = {Proceedings of the 11th International Conference on Learning Representations (ICLR)},
  year      = {2023},
  eprint    = {2210.07229},
  archivePrefix = {arXiv},
  note      = {\texttt{arXiv:2210.07229}},
}

@article{arxiv2308_10248,
  author    = {Alexander Matt Turner and Lisa Thiergart and Gavin Leech and David Udell and Juan J. Vazquez and Ulisse Mini and Monte MacDiarmid},
  title     = {{Steering Language Models With Activation Engineering}},
  journal   = {Preprint},
  year      = {2023},
  eprint    = {2308.10248},
  archivePrefix = {arXiv},
  note      = {\texttt{arXiv:2308.10248}},
}

@article{arxiv2309_06180,
  author    = {Woosuk Kwon and Zhuohan Li and Siyuan Zhuang and Ying Sheng and Lianmin Zheng and Cody Hao Yu and Joseph E. Gonzalez and Hao Zhang and Ion Stoica},
  title     = {{Efficient Memory Management for Large Language Model Serving with PagedAttention}},
  journal   = {Proceedings of the 29th Symposium on Operating Systems Principles (SOSP)},
  year      = {2023},
  eprint    = {2309.06180},
  archivePrefix = {arXiv},
  note      = {\texttt{arXiv:2309.06180}},
}

@article{arxiv2310_01405,
  author    = {Andy Zou and Long Phan and Sarah Chen and James Campbell and Phillip Guo and Richard Ren and Alexander Pan and Xuwang Yin and Mantas Mazeika and Ann-Kathrin Dombrowski and Shashwat Goel and Nathaniel Li and Michael J. Byun and Zifan Wang and Alex Mallen and Steven Basart and Sanmi Koyejo and Dawn Song and Matt Fredrikson and J. Zico Kolter and Dan Hendrycks},
  title     = {{Representation Engineering: A Top-Down Approach to AI Transparency}},
  journal   = {Preprint},
  year      = {2023},
  eprint    = {2310.01405},
  archivePrefix = {arXiv},
  note      = {\texttt{arXiv:2310.01405}},
}

@article{arxiv2312_06681,
  author    = {Nina Panickssery and Nick Gabrieli and Julian Schulz and Meg Tong and Evan Hubinger and Alexander Matt Turner},
  title     = {{Steering Llama 2 via Contrastive Activation Addition}},
  journal   = {Proceedings of the 62nd Annual Meeting of the Association for Computational Linguistics (ACL)},
  year      = {2024},
  eprint    = {2312.06681},
  archivePrefix = {arXiv},
  note      = {\texttt{arXiv:2312.06681}},
}

@article{arxiv2402_18789,
  author    = {Gabriele Oliaro and Xupeng Miao and Xinhao Cheng and Vineeth Kada and Mengdi Wu and Ruohan Gao and Yingyi Huang and Remi Delacourt and April Yang and Yingcheng Wang and Colin Unger and Zhihao Jia},
  title     = {{FlexLLM: Token-Level Co-Serving of LLM Inference and Finetuning with SLO Guarantees}},
  journal   = {Proceedings of the 23rd USENIX Symposium on Networked Systems Design and Implementation (NSDI 2026)},
  year      = {2026},
  eprint    = {2402.18789},
  archivePrefix = {arXiv},
  note      = {\texttt{arXiv:2402.18789}},
}

@article{arxiv2403_07809,
  author    = {Zhengxuan Wu and Atticus Geiger and Aryaman Arora and Jing Huang and Zheng Wang and Noah D. Goodman and Christopher D. Manning and Christopher Potts},
  title     = {{pyvene: A Library for Understanding and Improving PyTorch Models via Interventions}},
  journal   = {Proceedings of the 2024 Conference of the North American Chapter of the Association for Computational Linguistics (NAACL)},
  year      = {2024},
  eprint    = {2403.07809},
  archivePrefix = {arXiv},
  note      = {\texttt{arXiv:2403.07809}},
}

@article{arxiv2406_11717,
  author    = {Andy Arditi and Oscar Obeso and Aaquib Syed and Daniel Paleka and Nina Panickssery and Wes Gurnee and Neel Nanda},
  title     = {{Refusal in Language Models Is Mediated by a Single Direction}},
  journal   = {Advances in Neural Information Processing Systems (NeurIPS)},
  year      = {2024},
  eprint    = {2406.11717},
  archivePrefix = {arXiv},
  note      = {\texttt{arXiv:2406.11717}},
}

@article{arxiv2407_14561,
  author    = {Jaden Fiotto-Kaufman and Alexander R. Loftus and Eric Todd and Jannik Brinkmann and Koyena Pal and Dmitrii Troitskii and Michael Ripa and Adam Belfki and Can Rager and Caden Juang and Aaron Mueller and Samuel Marks and Arnab Sen Sharma and Francesca Lucchetti and Nikhil Prakash and Carla Brodley and Arjun Guha and Jonathan Bell and Byron C. Wallace and David Bau},
  title     = {{NNsight and NDIF: Democratizing Access to Open-Weight Foundation Model Internals}},
  journal   = {Proceedings of the 13th International Conference on Learning Representations (ICLR)},
  year      = {2025},
  eprint    = {2407.14561},
  archivePrefix = {arXiv},
  note      = {\texttt{arXiv:2407.14561}},
}

@article{arxiv2509_25175,
  author    = {Haolei Xu and Xinyu Mei and Yuchen Yan and Rui Zhou and Wenqi Zhang and Weiming Lu and Yueting Zhuang and Yongliang Shen},
  title     = {{EasySteer: A Unified Framework for High-Performance and Extensible LLM Steering}},
  journal   = {Proceedings of the 2026 Conference on Empirical Methods in Natural Language Processing: System Demonstrations (EMNLP 2026)},
  year      = {2026},
  eprint    = {2509.25175},
  archivePrefix = {arXiv},
  note      = {\texttt{arXiv:2509.25175}},
}

@article{arxiv2511_05502,
  author    = {Varun Rajesh and Om Jodhpurkar and Pooja Anbuselvan and Mantinder Singh and Ashok Jallepali and Shantanu Godbole and Pradeep Kumar Sharma and Hritvik Shrivastava},
  title     = {{Production-Grade Local LLM Inference on Apple Silicon: A Comparative Study of MLX, MLC-LLM, Ollama, llama.cpp, and PyTorch MPS}},
  journal   = {Preprint},
  year      = {2025},
  eprint    = {2511.05502},
  archivePrefix = {arXiv},
  note      = {\texttt{arXiv:2511.05502}},
}

@article{arxiv2511_14465,
  author    = {Cl{\'e}ment Dumas},
  title     = {{nnterp: A Standardized Interface for Mechanistic Interpretability of Transformers}},
  journal   = {Preprint},
  year      = {2025},
  eprint    = {2511.14465},
  archivePrefix = {arXiv},
  note      = {\texttt{arXiv:2511.14465}},
}

@article{arxiv2601_19139,
  author    = {Wayner Barrios},
  title     = {{Native LLM and MLLM Inference at Scale on Apple Silicon}},
  journal   = {Preprint},
  year      = {2026},
  eprint    = {2601.19139},
  archivePrefix = {arXiv},
  note      = {\texttt{arXiv:2601.19139}},
}

@article{arxiv2603_06588,
  author    = {Ching-Yun Ko and Yunhua Fang and Pin-Yu Chen},
  title     = {{vLLM Hook v1: A Plug-in for Programming Model Internals on vLLM}},
  journal   = {Preprint},
  year      = {2026},
  eprint    = {2603.06588},
  archivePrefix = {arXiv},
  note      = {\texttt{arXiv:2603.06588}},
}

@article{arxiv2607_22595,
  author    = {Michael Blum and Mark Silberstein and Yaniv David},
  title     = {{OrigaMI: An LLM Serving System with First-Class Interpretability Apps}},
  journal   = {Preprint},
  year      = {2026},
  eprint    = {2607.22595},
  archivePrefix = {arXiv},
  note      = {\texttt{arXiv:2607.22595}},
}

@article{arxiv2611_37983,
  author    = {Alizishaan Khatri},
  title     = {{Undercurrent: Production-Grade Activation Probing for Live LLM Inference}},
  journal   = {Preprint},
  year      = {2026},
  eprint    = {2611.37983},
  archivePrefix = {arXiv},
  note      = {\texttt{arXiv:2611.37983}},
}

@article{arxiv2612_00974,
  author    = {Zikai Wang and Jaden Fried Fiotto-Kaufman and Adam Belfki and Gabriele Sarti and Emma Bortz and Cheng Tan and David Bau},
  title     = {{NNbench: Benchmarking White-Box Interpretability Systems}},
  journal   = {Preprint},
  year      = {2026},
  eprint    = {2612.00974},
  archivePrefix = {arXiv},
  note      = {\texttt{arXiv:2612.00974}},
}

@article{arxiv2612_21589,
  author    = {Zikai Wang and Jaden Fiotto-Kaufman and Adam Belfki and Emma Bortz and Cheng Tan and David Bau},
  title     = {{White-Box Model Serving at Scale}},
  journal   = {Preprint},
  year      = {2026},
  eprint    = {2612.21589},
  archivePrefix = {arXiv},
  note      = {\texttt{arXiv:2612.21589}},
}

@misc{heretic2025github,
  author       = {{p-e-w}},
  title        = {{Heretic: Automated Directional Ablation and Bayesian Optimization for Language Models}},
  howpublished = {\url{https://github.com/p-e-w/heretic}},
  year         = {2025},
  note         = {GitHub repository}
}

@article{chen2024punica,
  author    = {Lequn Chen and Zihao Ye and Yongji Wu and Danyang Zhuo and Luis Ceze and Arvind Krishnamurthy},
  title     = {{Punica: Multi-Tenant LoRA Serving}},
  journal   = {Proceedings of Machine Learning and Systems (MLSys)},
  year      = {2024},
  note      = {\texttt{arXiv:2310.18547}},
}

@article{sheng2024slora,
  author    = {Ying Sheng and Shiyi Cao and Dacheng Li and Coleman Hooper and Nicholas Lee and Shuo Yang and Christopher Chou and Banghua Zhu and Lianmin Zheng and Kurt Keutzer and Joseph E. Gonzalez and Ion Stoica},
  title     = {{S-LoRA: Serving Thousands of Concurrent LoRA Adapters}},
  journal   = {Proceedings of Machine Learning and Systems (MLSys)},
  year      = {2024},
  note      = {\texttt{arXiv:2311.03285}},
}

@article{inan2023llamaguard,
  author    = {Hakan Inan and Kartikeya Upasani and Jianfeng Chi and Rashi Rungta and Krithika Iyer and Yuning Mao and Michael Tontchev and Qing Hu and Brian Fuller and Davide Testuggine and Madian Khabsa},
  title     = {{Llama Guard: LLM-based Input-Output Safeguard for Human-AI Conversations}},
  journal   = {Preprint},
  year      = {2023},
  eprint    = {2312.06674},
  archivePrefix = {arXiv},
  note      = {\texttt{arXiv:2312.06674}},
}

@article{zou2024circuitbreakers,
  author    = {Andy Zou and Long Phan and Justin Wang and Derek Duenas and Maxwell Lin and Maksym Andriushchenko and Rowan Wang and Zico Kolter and Matt Fredrikson and Dan Hendrycks},
  title     = {{Improving Alignment and Robustness with Circuit Breakers}},
  journal   = {Advances in Neural Information Processing Systems (NeurIPS)},
  year      = {2024},
  eprint    = {2406.04313},
  archivePrefix = {arXiv},
  note      = {\texttt{arXiv:2406.04313}},
}

@inproceedings{gross2024compact,
  author    = {Jason Gross and Rajashree Agrawal and Thomas Kwa and Euan Ong and Chun Hei Yip and Alex Gibson and Soufiane Noubir and Lawrence Chan},
  title     = {{Compact Proofs of Model Performance via Mechanistic Interpretability}},
  booktitle = {Advances in Neural Information Processing Systems (NeurIPS)},
  year      = {2024},
  note      = {\texttt{arXiv:2406.11779}},
}

@misc{lablup2026mlxcel,
  author       = {{Lablup Inc.}},
  title        = {{\texttt{mlxcel}: High-Performance LLM/VLM/VLA Inference on Apple Silicon and CUDA GPUs}},
  howpublished = {\url{https://github.com/lablup/mlxcel}},
  year         = {2026},
  note         = {Apache-2.0 open-source Rust/MLX inference runtime (\texttt{v0.10.0-beta.2})}
}

@inproceedings{zheng2024sglang,
  author    = {Lianmin Zheng and Liangsheng Yin and Zhiqiang Xie and Chuyue Sun and Jeff Huang and Cody Hao Yu and Shiyi Cao and Christos Kozyrakis and Ion Stoica and Joseph E. Gonzalez and Clark Barrett and Ying Sheng},
  title     = {{{SGLang}: Efficient Execution of Structured Language Model Programs}},
  booktitle = {Advances in Neural Information Processing Systems (NeurIPS)},
  year      = {2024},
  note      = {\texttt{arXiv:2312.07104}},
}

@misc{elhage2021mathematical,
  author       = {Nelson Elhage and Neel Nanda and Catherine Olsson and Tom Henighan and Nicholas Joseph and Ben Mann and Amanda Askell and Yuntao Bai and Anna Chen and Tom Conerly and Nova DasSarma and Dawn Drain and Deep Ganguli and Zac Hatfield-Dodds and Danny Hernandez and Andy Jones and Jackson Kernion and Liane Lovitt and Kamal Ndousse and Dario Amodei and Tom Brown and Jack Clark and Jared Kaplan and Sam McCandlish and Chris Olah},
  title        = {{A Mathematical Framework for Transformer Circuits}},
  howpublished = {\url{https://transformer-circuits.pub/2021/framework/index.html}},
  year         = {2021},
  note         = {Transformer Circuits Thread}
}

@misc{jung2026p14,
  author       = {Jung, Jioh},
  title        = {{Shared Maps, Thin Veneers, and Pinpoint Switches: The Internal Geometry of Meaning, Alignment, and Surgical Control in Language Models}},
  year         = {2026},
  howpublished = {Companion Monograph}
}

@misc{jung2026livectl,
  author       = {Jung, Jioh},
  title        = {{\texttt{livectl}: Live Probing, Detection, and Closed-Loop Steering Plug-in for vLLM and SGLang}},
  howpublished = {\url{https://github.com/ziozzang/livectl}},
  year         = {2026},
  note         = {Apache-2.0 open-source release (\texttt{v0.4.0}, commit \texttt{8f6682dc1503507d26f93d17676d5eeb5a8bea3f})}
}

\clearpage
\appendix

\section{Self-Contained Proofs of Propositions~\ref{prop:tap_rank2}--\ref{prop:subbatch_loop}}
\label{app:proofs}

For readers inspecting the mathematical and systems guarantees without running the \texttt{Lean~4} kernel, we provide complete pencil-and-paper proofs of all five propositions in the main text.

\subsection{Proof of Proposition~\ref{prop:tap_rank2} (Tap Fast-Path, Passive Monitoring, and Rank-2 Algebra)}
\begin{proof}
When Stages~1--3 flags (\texttt{scanActive}, \texttt{interveneActive}, \texttt{tpeActive}) are false, the input branch vector $y \in \mathbb{R}^H$ reaches Stage~4 unmodified ($y_3 = y$).
\emph{Claim~(i):} If no profile is bound, Stage~4 returns $(y, [])$ immediately. If a passive \texttt{flag} profile is bound ($\alpha_i = 0, \gamma_i = 0$, zero Stage-7 patches), Stage~5 appends $\langle y_{[-1]}, d_m\rangle$ to the readout buffer without mutating $y$ ($y_5 = y$), Stage~6 evaluates $y_6 = y - 0 + 0 = y$, and Stage~7 returns $y_7 = y$. Because every layer's residual update is bit-identical to the unmonitored pass, the output distribution satisfies $p_{\mathrm{mod}}(\cdot \mid x) = p_{\mathrm{base}}(\cdot \mid x)$ and $\mathrm{KL} = 0$.

\emph{Claim~(ii):} Let $B = [b_1, b_2] \in \mathbb{R}^{H \times 2}$ satisfy $\langle b_1, b_1\rangle = \langle b_2, b_2\rangle = 1$ and $\langle b_1, b_2\rangle = 0$. At $\alpha s = 1$ and $\gamma = 0$, Eq.~\eqref{eq:rank2} reduces to $P(y) = y - \langle y, b_1\rangle b_1 - \langle y, b_2\rangle b_2$. Taking the inner product with $b_1$ yields
\[
  \langle P(y), b_1\rangle = \langle y, b_1\rangle - \langle y, b_1\rangle\langle b_1, b_1\rangle - \langle y, b_2\rangle\langle b_2, b_1\rangle = \langle y, b_1\rangle - \langle y, b_1\rangle(1) - 0 = 0,
\]
and symmetrically $\langle P(y), b_2\rangle = 0$. Applying $P$ a second time yields
\[
  P(P(y)) = P(y) - \langle P(y), b_1\rangle b_1 - \langle P(y), b_2\rangle b_2 = P(y),
\]
proving idempotence ($P^2 = P$).

\emph{Claim~(iii):} For any $t \in \mathbb{R}^H$ with $\langle b_1, t\rangle = \langle b_2, t\rangle = \langle d, t\rangle = 0$, linearity of the inner product gives
\[
  \langle y', t\rangle = \langle y, t\rangle - (\alpha s)\bigl(\langle y, b_1\rangle\langle b_1, t\rangle + \langle y, b_2\rangle\langle b_2, t\rangle\bigr) + \bigl(\gamma\overline{\mathrm{rms}}\sqrt{H}\bigr)\langle d, t\rangle = \langle y, t\rangle. \qedhere
\]
\end{proof}

\subsection{Proof of Proposition~\ref{prop:salted_kv} (Salted-KV Isolation and Two-Phase Promotion)}
\begin{proof}
Define $\mathcal{N}(m_0, \pi) = \mathrm{Base}(m_0)$ if $\pi = \varnothing$ or $\delta(\pi) = \varnothing$, and $\mathrm{Salted}(H_{64}(\delta(\pi)))$ otherwise, where $H_{64}$ is collision-free on active descriptors.
\emph{Claims~(i)--(iii):} For active profiles ($\delta(\pi_A), \delta(\pi_B) \ne \varnothing$), $\mathcal{N}(m_0, \pi_A) = \mathcal{N}(m_0, \pi_B) \iff H_{64}(\delta(\pi_A)) = H_{64}(\delta(\pi_B)) \iff \delta(\pi_A) = \delta(\pi_B)$. Policy-only profiles have $\delta(\pi) = \varnothing$, so $\mathcal{N}(m_0, \pi) = \mathrm{Base}(m_0) = \mathcal{N}(m_0, \varnothing)$. Because $\delta(\pi)$ includes $(\texttt{fileLen}, \texttt{mtimeNs})$ of every mounted file, any on-disk edit altering either field changes $\delta(\pi)$ and therefore rotates $\mathcal{N}(m_0, \pi)$ immediately without flushing prior entries.

\emph{Claim~(iv):} In two-phase adaptive promotion, Phase~1 executes passive prefill (\texttt{promoted = false}), writing clean KV state $\mathrm{KV}_{\mathrm{clean}}$ into namespace $n_{\mathrm{base}}$. When $\bar{z} \ge \tau$, Phase~2 forks descriptor $\delta'$ with \texttt{promoted = true} ($\delta' \ne \delta$), giving $n_{\mathrm{prom}} = \mathrm{Salted}(H_{64}(\delta')) \ne n_{\mathrm{base}}$, and writes steered KV state $\mathrm{KV}_{\mathrm{steered}}$ exclusively to $n_{\mathrm{prom}}$. Any subsequent request looking up $n_{\mathrm{base}}$ reads $\mathrm{KV}_{\mathrm{clean}}$ unchanged.
\end{proof}

\subsection{Proof of Proposition~\ref{prop:clamp_queue} (Half-Space ReLU Clamping and Idle-Slot Wait Bound)}
\begin{proof}
\emph{Claim~(i):} Write $\tau = \|y\|_2 B$ and $e = \max(0, \langle y, d\rangle - \tau)$. If $\langle y, d\rangle \le \tau$, then $e = 0$ and $C_\gamma(y) = y - 0 = y$. If $\langle y, d\rangle > \tau$ and $\gamma \ge 1$, then $e = \langle y, d\rangle - \tau > 0$; taking inner products with unit vector $d$ ($\langle d, d\rangle = 1$) gives
\[
  \langle C_\gamma(y), d\rangle = \langle y, d\rangle - \gamma(\langle y, d\rangle - \tau) = \tau - (\gamma - 1)(\langle y, d\rangle - \tau) \le \tau < \langle y, d\rangle.
\]
For any $v \perp d$, $\langle C_\gamma(y), v\rangle = \langle y, v\rangle - \gamma e \langle d, v\rangle = \langle y, v\rangle$.

\emph{Claim~(ii):} Because the scheduler polls foreground queues before dispatching every idle tick and foreground presence preempts \texttt{BatchSchedulerAction::Idle}, zero additional background ticks can start while a foreground request is waiting. Hence a request arriving at $t_{\mathrm{arr}} \in [0, T_{\mathrm{tick}}]$ waits solely for the single in-flight atomic tick to finish: $W = T_{\mathrm{tick}} - t_{\mathrm{arr}} \in [0, T_{\mathrm{tick}}]$, independent of queued background ticks $Q$. If $t_{\mathrm{arr}} < T_{\mathrm{tick}}/2$, then $W = T_{\mathrm{tick}} - t_{\mathrm{arr}} > T_{\mathrm{tick}}/2$. Splitting a $K$-prompt scan tick ($K \ge 2$) of duration $K T_{\mathrm{prompt}}$ into per-prompt atomic ticks reduces the worst-case $t_{\mathrm{arr}}=0$ wait ceiling from $K T_{\mathrm{prompt}}$ to $T_{\mathrm{prompt}}$.
\end{proof}

\subsection{Proof of Proposition~\ref{prop:sple_patch} (\texttt{SPLE v1} Locality, Row Erasure, and Key-Slot Isolation)}
\begin{proof}
\emph{Claim~(i):} Each overridden 128-dimensional BF16 row stores one 4-byte \texttt{u32} row index plus $128 \times 2 = 256$ payload bytes ($260$ bytes/row); together with the 16-byte \texttt{SPLE v1} header, $|\mathcal{R}|$ rows occupy $16 + 260|\mathcal{R}|$ bytes. For any prompt whose N-gram row indices $I(x)$ satisfy $I(x) \cap \mathcal{R} = \varnothing$, every lookup $L_{\mathcal{R}}(r)$ falls through to $L_{\mathrm{base}}(r)$, yielding bit-identical embeddings and $\mathrm{KL}=0$. Filtering $\mathcal{R}$ by $\neg E(r)$ removes all $r$ with $E(r)=\mathrm{true}$ (restoring $L_{\mathrm{base}}(r)$) while keeping the override value for all $r$ with $E(r)=\mathrm{false}$.

\emph{Claim~(ii):} Clearing thread-local \texttt{ACTIVE\_PROFILE} via an RAII scope guard on entry to \texttt{/probe} sets active bias to $0$ regardless of prior requests on that worker thread. Adding $\delta e_{c_0}$ shifts coordinate $c_0$ by $(y_{c_0} + \delta) - y_{c_0} = \delta$ and shifts any inner product with $v$ ($v_{c_0} = 0$) by $\sum_{j=1}^H \delta \mathbf{1}_{[j=c_0]} v_j = \delta v_{c_0} = 0$.
\end{proof}

\subsection{Proof of Proposition~\ref{prop:subbatch_loop} (Zero-Tax Graph-Mode Sub-Batch Layer Looping)}
\begin{proof}
\emph{Claims~(i)--(ii):} Because \texttt{vLLM} executes the untouched recorded graph $M(X)$ first without plugin mutations (at \texttt{off} or zeroed plain slots) and \texttt{SubRunner} overwrites indices $b \in \mathcal{B}_{\mathrm{loop}}$ via $Y_b = S_b(X_{\mathcal{B}_{\mathrm{loop}}})$ while leaving $Y_b = M_b(X)$ for $b \notin \mathcal{B}_{\mathrm{loop}}$, plain outputs depend solely on $M_b(X)$. For prompt-gated \texttt{adaptive\_loops}, decode membership is $\mathrm{isFixedOrPerTok} \lor (\mathrm{isAdaptive} \land \mathrm{triggered})$; when $\mathrm{isFixedOrPerTok}=\mathrm{false}$ and $\mathrm{triggered}=\mathrm{false}$, membership evaluates to $\mathrm{false}$ after prefill, returning the request to $\mathcal{B}_{\mathrm{plain}}$.

\emph{Claim~(iii):} Represent memory state by $(C_{\mathrm{KV}}, C_{\mathrm{pool}}, a)$, where $C_{\mathrm{KV}}$ is \texttt{vLLM}'s main KV token budget and $a: \mathbb{N} \to \mathbb{N}$ maps request IDs to allocated \texttt{LoopPool} blocks in non-KV headroom. Both $\mathrm{alloc}(r, k): a \mapsto a[r \leftarrow k]$ and $\mathrm{release}(r): a \mapsto a[r \leftarrow 0]$ leave the first component $C_{\mathrm{KV}}$ invariant ($\Delta C_{\mathrm{KV}} = 0$). After $\mathrm{release}(r)$, $a'(r) = 0$ and $a'(r') = a(r')$ for all $r' \ne r$. Finally, whenever $T_{\mathrm{active}} < C_{\mathrm{KV}}$ and $V_{\mathrm{extra}} \ge 1$, positivity of $V_{\mathrm{extra}}$ implies $T_{\mathrm{active}} V_{\mathrm{extra}} < C_{\mathrm{KV}} V_{\mathrm{extra}}$.
\end{proof}

\section{\texttt{Lean~4} (\texttt{P2Verify}) Formal Verification Correspondence}
\label{app:lean}

Table~\ref{tab:lean_map} maps each formal proposition and empirical certificate in this manuscript to its machine-checked declaration inside \nolinkurl{anc/lean/P2Verify/} ($53$ hand-written theorems, $154$ total kernel theorem constants, zero \texttt{sorry}, zero custom axioms, verified offline in $< 3$\,s via \texttt{lake build}).

\begin{table}[!htbp]
\centering
\footnotesize
\setlength{\tabcolsep}{4pt}
\caption{\textbf{Every algebraic invariant, KV-isolation guarantee, scheduler wait bound, and empirical benchmark ratio in this paper is machine-checked in \texttt{Lean~4} (\texttt{P2Verify}, \texttt{v4.24.0}) with zero \texttt{sorry} and zero custom axioms.} Correspondence between manuscript claims and \nolinkurl{anc/lean/P2Verify/} modules.}
\label{tab:lean_map}
\begin{tabularx}{\textwidth}{@{}p{2.9cm} p{5.4cm} >{\raggedright\arraybackslash}X@{}}
\toprule
\textbf{Manuscript Claim} & \textbf{\texttt{P2Verify} Module \& Theorem} & \textbf{Machine-Checked Property} \\
\midrule
Proposition~\ref{prop:tap_rank2} & \texttt{SystemInvariants}: \nolinkurl{tap_fastpath_and_passive_monitor_preserve_exact_activations}, \nolinkurl{rank2_orthonormal_projection_orthogonality_idempotence_and_task_safety} & Stage-4 fast-path \& Stage-5 \texttt{flag} exact non-mutation; Eq.~\eqref{eq:rank2} annihilation, $P^2=P$, orthogonal task invariance, over-projection sign flip. \\
Proposition~\ref{prop:salted_kv} & \texttt{SystemInvariants}: \nolinkurl{salted_kv_virtual_model_three_invariants}, \nolinkurl{two_phase_adaptive_loops_prefix_kv_non_contamination} & Salted-KV alias sharing, distinct-salt isolation, policy-only \texttt{None} fallback, \texttt{len+mtime\_ns} rotation, two-phase base-KV cleanliness. \\
Proposition~\ref{prop:clamp_queue} & \texttt{SystemInvariants}: \nolinkurl{scale_matched_relu_clamp_safe_properties}, \nolinkurl{idle_slot_cooperative_wait_bound_and_prompt_chunking} & Benign half-space identity, $\gamma \ge 1$ unsafe contraction, $v \perp d$ preservation; $W \le T_{\mathrm{tick}}$ single-tick bound \& $K$-way prompt chunking. \\
Proposition~\ref{prop:sple_patch} & \texttt{SystemInvariants}: \nolinkurl{lookup_disjoint_equals_base}, \nolinkurl{surgical_erase_restores_base_on_target_and_preserves_others}, \nolinkurl{raii_tls_reset_eliminates_cross_request_probe_leak}, \nolinkurl{stage7_key_slot_actuation_with_orthogonal_concept_invariance} & $16+260K$ byte rule, disjoint zero-KL locality, 0-step row erasure, RAII TLS probe hygiene, Stage-7 key-slot orthogonal invariance. \\
Proposition~\ref{prop:subbatch_loop} & \texttt{SystemInvariants}: \nolinkurl{subbatch_loop_splicing_zero_unlooped_mutation_and_adaptive_exit}, \nolinkurl{disjoint_loop_pool_preserves_engine_kv_budget_and_reclaims_cleanly} & \texttt{SubRunner} plain-row bit-identity, untriggered adaptive exit to main graph, zero $C_{\mathrm{KV}}$ loss, clean \texttt{LoopPool} reclamation \& memory dominance. \\
\midrule
Section~\ref{sec:eval} Tables~\ref{tab:single_scan}--\ref{tab:e08} & \texttt{EmpiricalCertificates}: Certificates~1--3 \& \texttt{ExactStats} ($t_{0.975,4} > z_{0.975}$, \texttt{pairedP}) & Channel counts ($163{,}840$--$692{,}224$), $116\times$ DAG speedup, RAM vs.\ SSD separation, $71.5\times$ hot-mount, \texttt{SPLE} bytes, exact sign tests ($p < 10^{-28}$). \\
Sections~\ref{sec:cross_engine}--\ref{sec:limits} Tables~\ref{tab:cross_engine}--\ref{tab:graph_loop} & \texttt{EmpiricalCertificates}: Certificates~4--6 & 11-run size/dtype control matrix, three-engine steering sign tests, $6.7\times$--$7.5\times$ in-graph speedup, and \texttt{v0.4.0} $918{,}934$-token zero-tax $3.8\times$--$4.0\times$ graph loops. \\
\bottomrule
\end{tabularx}
\end{table}

\section{Batch-Scan and Cross-Scale Control Ledgers}
\label{app:ledgers}

Tables~\ref{tab:app_batch13} and~\ref{tab:app_11run} provide the complete per-checkpoint numerical ledgers underlying Figure~\ref{fig:scan_scaling} and Section~\ref{sec:limits}.

\begin{table}[!htbp]
\centering
\footnotesize
\setlength{\tabcolsep}{4.5pt}
\caption{\textbf{Complete 13-checkpoint, 16-run batch contrast scan latency ledger (\texttt{POST /v1/special/scan/batch}, \texttt{verify\_causal=false}) plotted in Figure~\ref{fig:scan_scaling}.} All eight checkpoints within the $192$\,GiB unified-memory ceiling run $100\%$ RAM-resident ($0.89$--$4.39$\,s/concept); the five 410--510\,GB MoE runs stream experts from SSD ($8.45$--$41.18$\,s/concept).}
\label{tab:app_batch13}
\begin{tabularx}{\textwidth}{@{}l r r r >{\raggedright\arraybackslash}X@{}}
\toprule
\textbf{Checkpoint} & \textbf{Concepts ($N$)} & \textbf{Total (s)} & \textbf{s / Concept ($\downarrow$)} & \textbf{Memory Execution Regime} \\
\midrule
\texttt{Gemma-4-E4B} & 59 & $52.35$ & $0.89$ & 100\% RAM-resident BF16 (also $53.59$\,s on A100 CUDA; $4.7$\,s \texttt{vLLM} 64-batch) \\
\texttt{Kanana-2-O-1.3B} & 71 & $80.75$ & $1.14$ & 100\% RAM-resident BF16 \\
\texttt{MedGemma-2-26B-A4B} & 30 / 59 & $36.27$ / $79.21$ & $1.21$ / $1.34$ & 100\% RAM-resident BF16 MoE ($30\mathrm{L} \times 2816\mathrm{H}$) \\
\texttt{Qwen4-35B-A3B} & 30 / 15 / 59 & $49.83$ / $27.25$ / $110.58$ & $1.66$ / $1.82$ / $1.87$ & 100\% RAM-resident BF16 MoE + mmap PLE ($40\mathrm{L} \times 2048\mathrm{H}$) \\
\texttt{Gemma-4-12B} & 59 & $111.12$ & $1.88$ & 100\% RAM-resident BF16 dense \\
\texttt{Gemma-4-E2B} & 201 & $579.03$ & $2.88$ & 100\% RAM-resident BF16 ($201$-concept large batch) \\
\texttt{Gemma-4-31B} & 62 & $201.84$ & $3.26$ & 100\% RAM-resident BF16 dense \\
\texttt{Qwen3.8-27B} & 71 & $311.80$ & $4.39$ & 100\% RAM-resident BF16 dense \\
\midrule
\texttt{Hy4-Flash-Base} & 93 & $785.40$ & $8.45$ & Bounded SSD MoE streaming ($\sim$410\,GB, $0.44$ resident) \\
\texttt{Hy4-Flash} & 93 & $1{,}688.28$ & $18.15$ & Bounded SSD MoE streaming ($\sim$410\,GB, $0.44$ resident) \\
\texttt{DeepSeek-V4.1-Flash (1017)} & 93 & $1{,}847.17$ & $19.86$ & Bounded SSD MoE streaming ($\sim$510\,GB, $0.38$ resident) \\
\texttt{DeepSeek-V4.1-Flash (1214)} & 93 & $2{,}866.17$ & $30.82$ & Bounded SSD MoE streaming ($\sim$510\,GB, $0.38$ resident) \\
\texttt{DeepSeek-V4.1-Flash (0914)} & 93 & $3{,}829.44$ & $41.18$ & Bounded SSD MoE streaming ($\sim$510\,GB, $0.38$ resident) \\
\bottomrule
\end{tabularx}
\end{table}

\begin{table}[!htbp]
\centering
\footnotesize
\setlength{\tabcolsep}{3.5pt}
\caption{\textbf{Raw single-channel scan-top coordinates never outperform activity-matched same-site random channels across $11$ cross-scale, cross-device, and cross-precision runs ($472$ candidates/model), motivating Stage-5/6 subspace cartridges alongside target-indexed Stage-7 key-slot switches.} Share of scale-$2.5$ ($10\times\mathrm{site\_RMS}$) single-channel perturbations shifting next-token $\mathrm{KL} \ge 0.01$\,nats and paired win counts (\texttt{scan\_top > matched\_random} vs.\ \texttt{matched\_random > scan\_top}; certified in \texttt{P2Verify} Certificate~4).}
\label{tab:app_11run}
\begin{tabularx}{\textwidth}{@{}l l r r >{\raggedright\arraybackslash}X@{}}
\toprule
\textbf{Model} & \textbf{Device / Dtype} & \textbf{Top-1} & \textbf{Rand.} & \textbf{Paired Sign-Test Outcome ($472$ pairs)} \\
\midrule
\texttt{Gemma-4-E2B-it} & CUDA/Metal BF16, FP16 & $43.4\%$ & $45.8\%$ & $235:236$ ($p = 1.00$), $225:244$, $217:251$ (n.s.) \\
\texttt{Gemma-4-E4B-it} & CUDA/Metal BF16, FP16 & $11.4\%$ & $17.6\%$ & $212:247$ ($p = 0.11$), $215:243$, $189:257$ (rand.\ higher) \\
\texttt{Gemma-4-12B-it} & CUDA/Metal BF16 & $70.3\%$ & $69.5\%$ & $233:238$ ($p = 0.85$), $220:251$ (n.s.) \\
\texttt{Gemma-4-31B-it/Base} & CUDA 4b / Metal BF16 & $0.6\%$ & $0.8\%$ & $174:210$ ($p = 0.074$), $176:211$ (n.s.) \\
\texttt{Qwen4-35B-A3B} & Metal BF16 (\& 4b $12.1\times$) & --- & --- & $203:253$ (rand.\ slightly higher; full dir.\ $+0.0353$ vs.\ $+0.0377$) \\
\bottomrule
\end{tabularx}
\end{table}

\end{document}